\documentclass[letterpaper]{article} 
\usepackage[preprint]{aaai2027}
\usepackage[hyphens]{url}  
\usepackage{graphicx} 
\usepackage{natbib}  
\usepackage{caption} 
\usepackage{algorithm}
\usepackage{algorithmic}

\usepackage{newfloat}
\usepackage{listings}
\DeclareCaptionStyle{ruled}{labelfont=normalfont,labelsep=colon,strut=off} 
\floatstyle{ruled}
\newfloat{listing}{tb}{lst}{}
\floatname{listing}{Listing}

\usepackage{booktabs}

\usepackage{array,multirow,tabularx}
\usepackage{amsmath}
\usepackage{amsfonts}
\usepackage{subcaption}

\title{QRFusion: Low-Intrusion QR Code Embedding into Existing Visual Designs}
\author{
    Bin Han, 
    Jinming Chen, 
    Songhua Liu\corresponding
}
\affiliations{
    Shanghai Jiao Tong University\\
    liusonghua@sjtu.edu.cn
}

\begin{document}

\maketitle

\begin{abstract}
QR codes provide a ubiquitous scan-to-access interface, yet their high-contrast module patterns often disrupt existing visual designs when inserted as standalone overlays.
Existing aesthetic QR methods mainly generate QR-centric images rather than integrate codes into existing visual designs.
We therefore formulate low-intrusion QR code embedding: given an image with a standard QR code pasted in a user-specified region, the goal is to preserve its decodability while integrating it into the local visual context with minimal disruption.
To this end, we present QRFusion, a diffusion-based image editing framework.
QRFusion follows a two-stage adaptation strategy: it first learns to reconstruct coherent local content in regions covered by pasted QR codes, and then learns to fuse a QR structure carrying the target payload into the scene.
We further introduce a scanner-validated gated QR module loss that reduces structural constraints once the generated code becomes decodable, leaving greater flexibility for visual integration.
To improve generalization, we construct diverse training pairs spanning varied image layouts, QR payloads and specifications, and embedding locations.
Experiments show that QRFusion better preserves host-image appearance and reduces visual disruption while maintaining reliable direct decoding with off-the-shelf QR scanners.
\end{abstract}

\begin{links}
    \link{Code}{https://github.com/hanbin92381/QRFusion}
\end{links}

\begin{figure}[!h]
  \centering
  \begin{subfigure}[t]{\columnwidth}
    \centering
    \includegraphics[width=\linewidth]{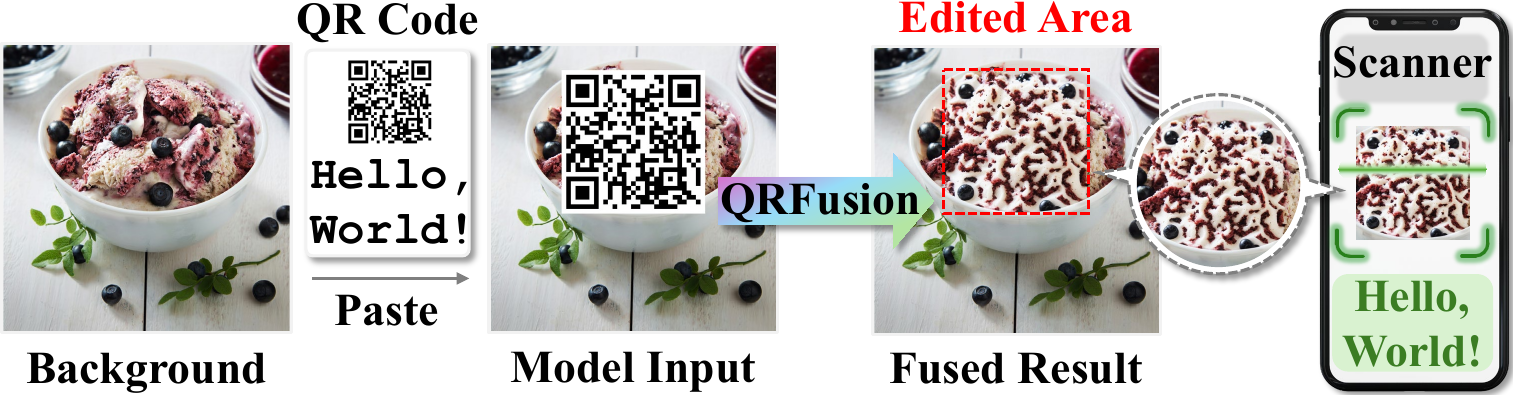}
    \caption{Overview of QRFusion.}
    \label{fig:overview}
  \end{subfigure}
  \hfill
  \begin{subfigure}[t]{\columnwidth}
    \centering
    \includegraphics[width=\linewidth]{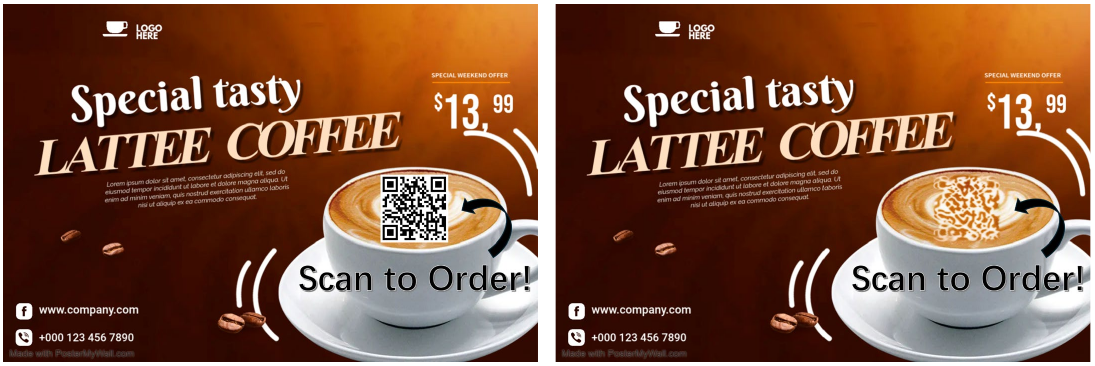}
    \caption{A scan-to-order coffee poster with a conventional QR overlay (left) and the QRFusion-integrated result (right).}
    \label{fig:coffee-ad}
  \end{subfigure}
  \hfill
  \begin{subfigure}[t]{\columnwidth}
    \centering
    \includegraphics[width=\linewidth]{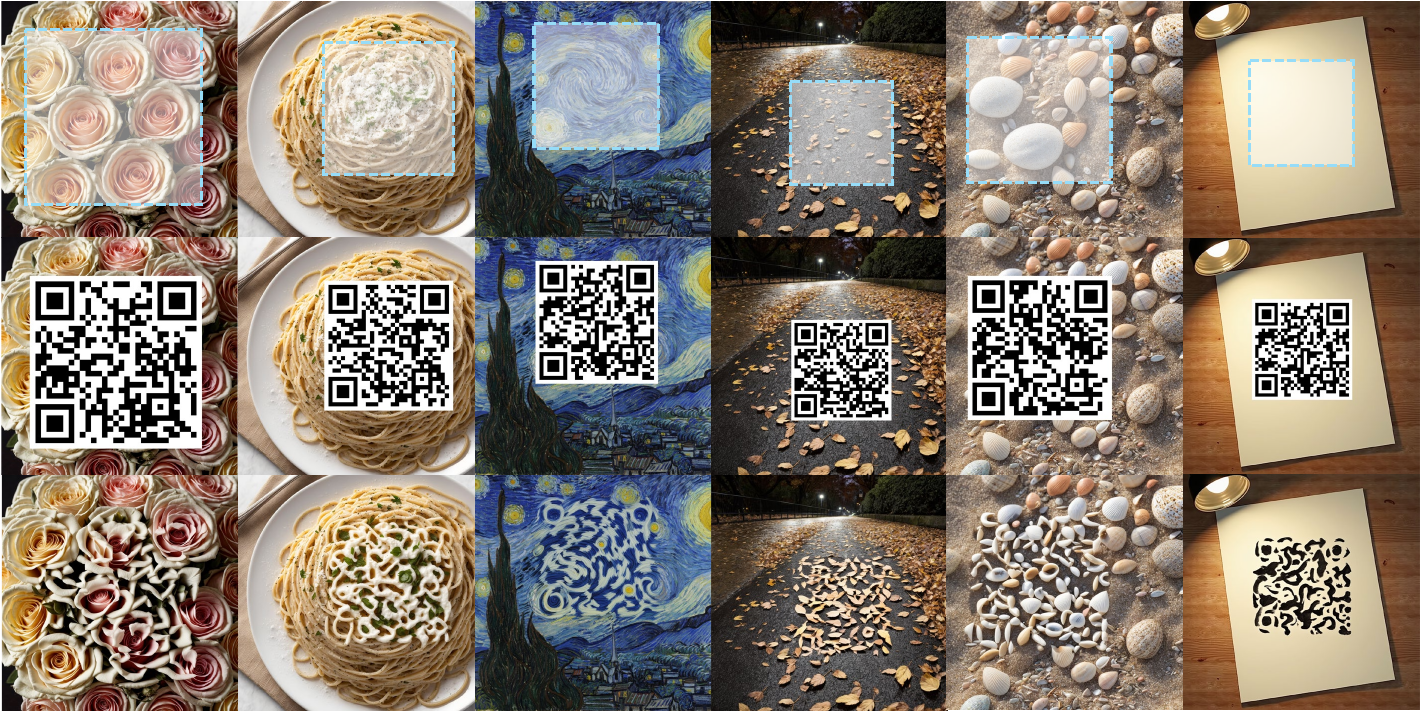}
    \caption{Diverse QR placements and fusion results. Zoom in for better visual effect and scannability.}
    \label{fig:visual-examples}
  \end{subfigure}
  \caption{
  (a) Given an image with a standard QR code pasted in a user-specified region, QRFusion reconstructs the QR-overlaid area so that the code is expressed through local visual content while remaining decodable by ordinary scanners.
  (b) In a coffee poster with an explicit scan cue, a conventional QR overlay disrupts the visual design, whereas QRFusion integrates the code into the coffee surface.
  (c) More visual examples of QRFusion.
  }
  \label{fig:teaser}
\end{figure}

\section{Introduction}
\label{sec:intro}

Quick Response (QR) codes~\cite{ISOIEC18004_2000} provide a simple interface between physical media and digital services.
Their low deployment cost, convenient camera-based access, and robust encoding have made them widely used in posters, menus, advertisements, and social-media.
In practical design workflows, a visual asset is often completed first, with a QR code later added at a designated interaction point, commonly alongside cues such as ``Scan to Order'' or ``Scan for Details.''
However, the high-contrast module grid and finder patterns of a conventional QR code are designed primarily for reliable machine decoding rather than visual coherence.
When pasted as a standalone overlay, the code can interrupt the original composition and appear as a detached technical element.

This visual mismatch has motivated extensive research on aesthetic QR codes.
Early approaches exploit the redundancy and error-correction capability of QR encoding to rearrange modules, embed images, or adjust local appearance while retaining compatibility with standard scanners~\cite{cox2012qart,chu2013half,lin2015efficient,visualead}.
Learning-based stylization and diffusion models have further enabled more diverse, semantically rich, and personalized QR images~\cite{xu2021artup,su2021artcoder,qrdiffusion,qrcodeaiartgenerator,qrcodemonster,qrbtf,wu2024text2qr,cui2024face2qr,xie2024gladcoder,liao2025diffqrcoder}.
However, Text-to-QR methods mainly generate standalone QR-centric artworks, while image-based stylization methods transfer visual characteristics, such as colors, textures, styles, and shape, from a reference image, rather than embed a code into a chosen region of an already finished design.
General-purpose image editors provide strong semantic editing and local content generation, but lack explicit control over QR-specific structures and therefore cannot reliably preserve decodability.
What remains missing is a localized editing method that preserves the original visual design while integrating a functional QR code into its surrounding content.

We formulate \emph{low-intrusion QR code embedding in existing visual designs}.
Given an image with a standard QR code pasted in a user-specified region, the goal is to integrate the QR into the surrounding visual content while preserving direct decoding by off-the-shelf QR scanners.
Rather than retaining a black-and-white appearance, its functional structure can be expressed through local semantics, textures, and illumination.
To this end, we propose QRFusion, a diffusion-based image editing framework tailored to this task.
QRFusion follows a two-stage adaptation strategy.
In Stage~1, \emph{QR-driven inpainting}, the model learns to reconstruct coherent local content in QR-covered regions, establishing a prior for restoring these regions without an explicit mask.
In Stage~2, \emph{QR-driven fusing}, the model learns from paired examples to integrate a QR structure carrying the target payload into the restored content.
We further introduce a scanner-validated gated QR module loss that reduces structural constraints once the generated code becomes decodable, leaving greater flexibility for visual integration.
To improve generalization, we construct training pairs with diverse image layouts, QR specifications, and embedding parameters.
Experiments show that QRFusion better preserves host-image appearance and reduces visual disruption while maintaining reliable direct decoding with off-the-shelf QR scanners.

Our contributions are summarized as follows:
\begin{itemize}
\item We formulate low-intrusion QR code embedding, an image editing task that integrates functional QR codes into user-provided visual designs while preserving the host image as the primary visual content.
\item We propose QRFusion, a two-stage diffusion adaptation framework that first learns mask-free restoration of QR-covered regions and then learns visually integrated and decodable QR fusion.
\item We introduce a scanner-validated gated QR module loss and a diverse paired-data construction pipeline, enabling reliable QR decoding with reduced visual intrusion across varied image layouts and QR configurations.
\item Extensive experiments demonstrate that QRFusion better preserves the original visual design and achieves more natural QR integration while maintaining reliable decoding with off-the-shelf scanners.
\end{itemize}

\section{Related Work}
\label{sec:related-work}

\subsection{Generative Image Editing}

Image editing has advanced rapidly with deep learning, especially diffusion models~\cite{ho2020denoising,song2021denoising,rombach2020high}.
Palette unified image-to-image tasks such as inpainting and colorization within a conditional diffusion framework~\cite{saharia2022palette}.
Text-driven and reference-guided paradigms broadened how users specify desired changes: text prompts guide semantic edits while preserving relevant scene structure~\cite{avrahami2022blended,hertz2023prompt,couairon2023diffedit,kawar2023imagic,mokady2023nulltext,brooks2023instruct,nichol2022glide}, and exemplar images condition the model to transplant content or style with localized consistency~\cite{yang2023paint}.
Complementing these approaches, controllable adapters introduce lightweight conditioning through structural cues and reference images to enhance structure preservation and local control during sampling~\cite{zhang2023adding,mou2024t2iadapter,ye2023ipadapter}.

Alongside these advances in conditioning, generative models have adopted Transformer backbones~\cite{peebles2023scalable} and flow-based formulations~\cite{lipman2023flow,liu2023flow}.
Recent methods extend flow-based modeling to image editing, reporting higher-quality and more stable edits~\cite{wang2025taming,kulikov2025flowedit,chadebec2025lbm}.
Meanwhile, large unified editors that combine multimodal understanding with generative editing, such as FLUX.1 Kontext~\cite{labs2025flux}, Qwen-Image-Edit~\cite{wu2025qwen}, and Nano Banana~\cite{nanobanana2_blog,gemini31flashimagepreview}, show strong generality, edit quality, and instruction following.
Despite these capabilities, general-purpose editors are not designed to preserve machine-readable QR structures. For example, a subtle change in local contrast can cause a scanner to misread a module. In low-intrusion QR embedding, visual plausibility alone is insufficient, since module polarity, finder patterns, and exact payload recovery must also be maintained.

\begin{figure*}[t]
    \centering
    \includegraphics[width=\textwidth]{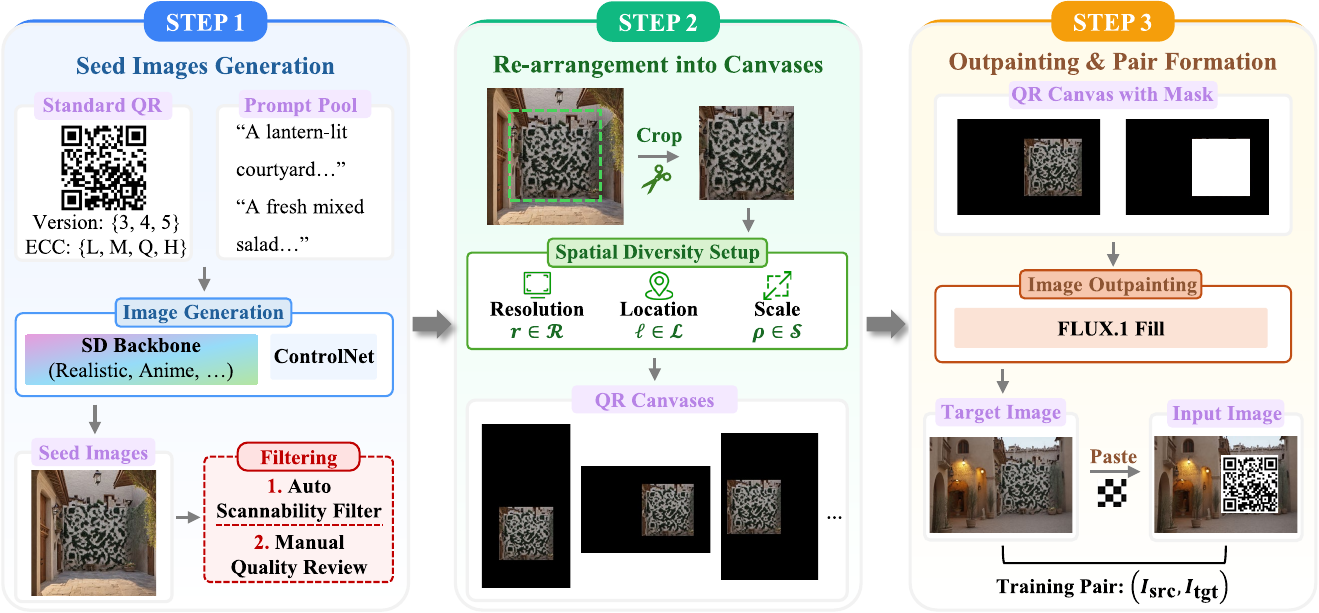}
    \caption{
        Layout-diverse paired data construction.
        We first generate scanner-verified aesthetic QR seeds, crop the QR region, and re-arrange it onto canvases with sampled resolutions, locations, and scales. 
        A pretrained outpainting model completes the surrounding content to form the fused target $I_{\mathrm{tgt}}$. 
        The standard QR code is pasted back to form the QR-overlaid input $I_{\mathrm{src}}$.
    }
    \label{fig:dataset_pipeline}
\end{figure*}

\begin{figure*}[t]
  \centering

  \begin{subfigure}[t]{0.49\textwidth}
    \centering
    \includegraphics[width=\linewidth]{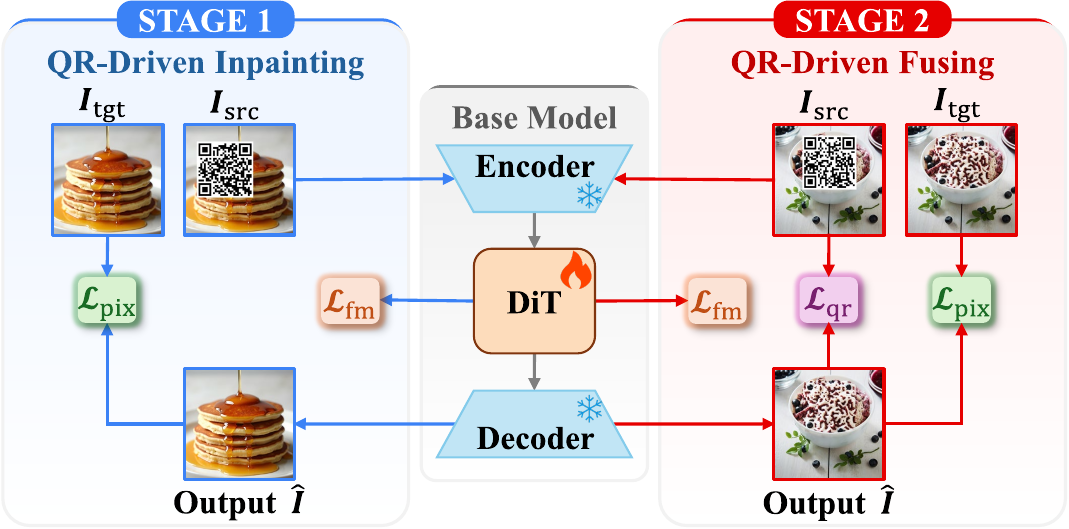}
    \caption{Two-stage adaptation.}
    \label{fig:training}
  \end{subfigure}
  \hfill
  \begin{subfigure}[t]{0.49\textwidth}
    \centering
    \includegraphics[width=\linewidth]{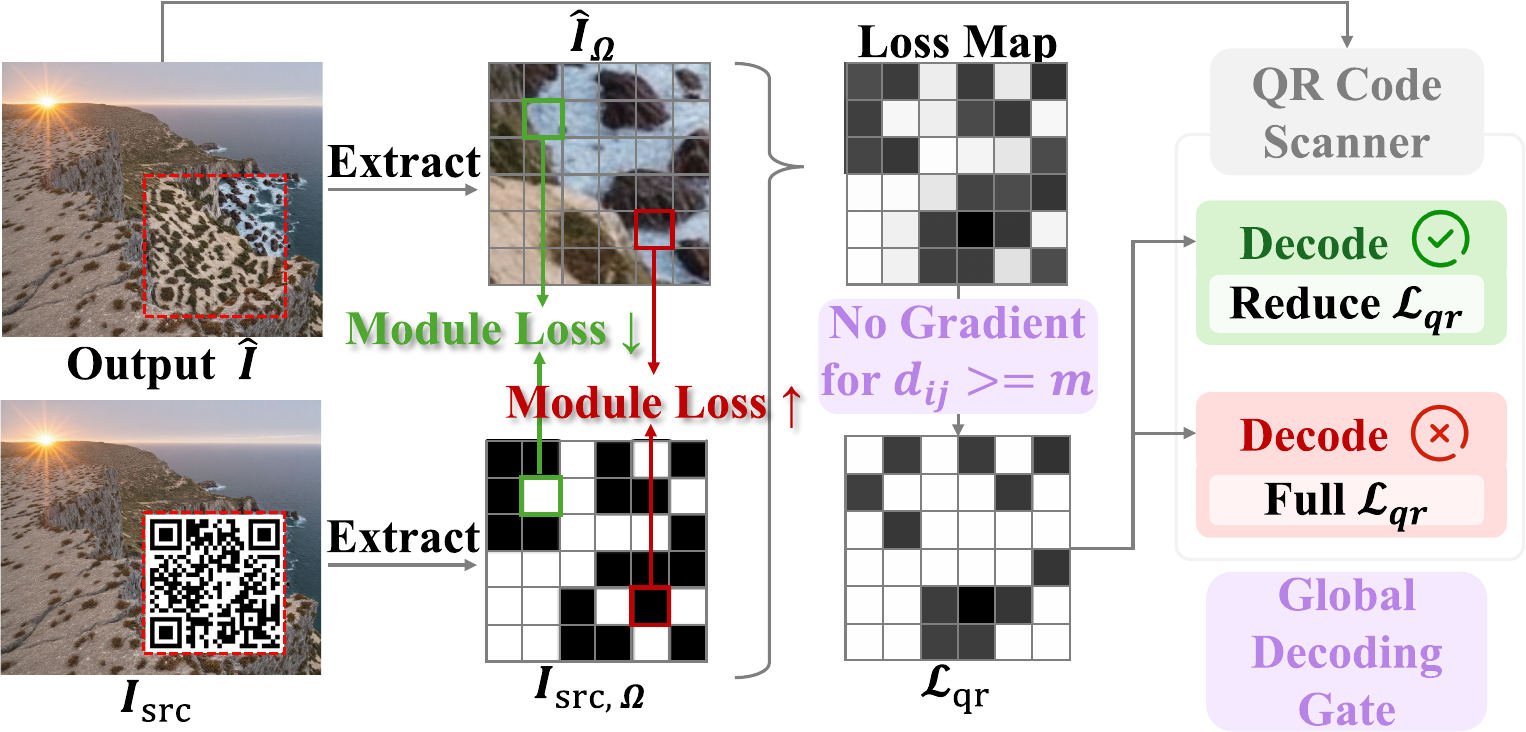}
    \caption{Gated QR module loss.}
    \label{fig:gated-qr-loss}
  \end{subfigure}

  \caption{
  Two-stage adaptation with gated QR supervision.
  (a) Stage~1 learns a repainting prior by recovering clean images from QR-overlaid inputs.
  Stage~2 trains on paired fusion data to produce visually integrated and scanner-decodable QR images.
  (b) The QR region is discretized into modules to compute a module-wise loss.
  Safe modules receive no gradient, and an off-the-shelf scanner provides a global decodability signal.
  The QR loss is down-weighted once decoding is reliable, allowing optimization to prioritize visual integration.
  }
  \label{fig:training-and-qrloss}
\end{figure*}

\subsection{Aesthetic and Design-Integrated QR Codes}

Early approaches to aesthetic QR codes relied on module reshuffling and image processing, exploiting error correction and handcrafted heuristics to reshape or stylize modules while preserving decodability.
Representative works include QArt Codes~\cite{cox2012qart} and Halftone QR Codes~\cite{chu2013half}, followed by algorithmic beautification with constrained optimization~\cite{lin2015efficient} and practical rule-based pipelines~\cite{xu2021artup}.
These approaches demonstrated feasibility but offered limited artistry and style diversity.
To broaden the range of visual styles, Stylized Aesthetic QR Code~\cite{xu2019stylized} introduced neural style transfer under QR constraints, while subsequent works improved robustness and alignment between artwork and the QR lattice, notably Q-Art Code~\cite{su2021qart} and ArtCoder~\cite{su2021artcoder}.

The emergence of text-to-image diffusion models enabled prompt-driven aesthetic QR synthesis without training task-specific generators.
In practice, Stable Diffusion~\cite{rombach2020high} with ControlNet~\cite{zhang2023adding}, such as QR Code Monster~\cite{qrcodemonster}, has powered many popular tools, including Hugging Face QR Code AI Art Generator~\cite{qrcodeaiartgenerator}, QR Diffusion~\cite{qrdiffusion}, and QRBTF~\cite{qrbtf}.
To improve scanning robustness, Text2QR~\cite{wu2024text2qr} uses blueprint conditioning and latent refinement, GladCoder~\cite{xie2024gladcoder} uses luminance- and contrast-aware denoising, and DiffQRCoder~\cite{liao2025diffqrcoder} combines scanning-robust guidance with post-optimization.
These methods are effective for QR-centric artwork synthesis, but they mainly generate new images from prompts and QR conditions rather than embedding a code into a user-provided design.

Another line of work incorporates existing image content into QR codes. For example, image-based stylization methods transfer colors, tones, or textures to the QR lattice, and Face2QR~\cite{cui2024face2qr} focuses on fusing identity images with aesthetic QR codes with high fidelity.
However, these methods often keep the QR lattice or functional patterns visually explicit, especially finder markers that are critical for scanning.
In contrast, QRFusion studies low-intrusion QR embedding in existing visual designs. It aims to integrate a standard QR code into a designer-selected image region, allowing both data modules and functional patterns to be expressed through local visual content while preserving direct decodability by ordinary scanners.

\section{Method}
\label{sec:method}

Given a host image $I_{\mathrm{bg}}$, a user-specified region $\Omega$, and a standard QR code $q$, our goal is to generate a fused image $\hat I$ in which the code is visually integrated into the local content while remaining decodable as the same payload. 
We first paste $q$ onto $\Omega$ to form a QR-overlaid input $I_{\mathrm{src}}$. 
QRFusion then repaints the target region using the surrounding visual context, so that the QR structure is expressed through local semantics, materials, textures, and illumination rather than a conventional high-contrast overlay.

We adapt a pretrained diffusion-based image editor with three components. 
First, we construct layout-diverse paired data for QR fusion across varied image contents, aspect ratios, QR versions, code sizes, and placements.
Second, we train the model in two stages: QR-driven inpainting learns to recover clean image content from QR-overlaid inputs, and QR-driven fusing learns to convert QR-overlaid inputs into scannable low-intrusion embeddings. 
Third, we introduce a scanner-validated gated QR module loss to preserve module-level readability while avoiding unnecessary QR visual salience once the payload is already decodable.

\subsection{Layout-Diverse Paired Data Construction}
\label{sec:method:dataset}

Stage~1 uses automatically constructed training pairs.
Given a clean image $I_{\mathrm{clean}}$, we paste a standard QR code $q$ onto a randomly sampled region to obtain $I_{\mathrm{paste}}$, and use $(I_{\mathrm{paste}}, I_{\mathrm{clean}})$ as the training pair.

Stage~2 requires paired examples where a QR-overlaid input is mapped to a visually integrated yet decodable target. 
Since existing aesthetic-QR generators (e.g., ControlNet-based models) mainly produce centered QR artworks or standalone compositions (lacking background context), they do not directly provide the layout diversity needed for user-specified embedding. 
We therefore construct paired fusion data with a three-step pipeline, as illustrated in Figure~\ref{fig:dataset_pipeline}.

First, we generate scanner-verified aesthetic QR seed images using Stable Diffusion with ControlNet conditioned on standard QR codes. 
Prompts are sampled from a subject-diverse pool, and undecodable or low-quality samples are filtered out. 
Second, we crop the QR region from each seed image and re-arrange it onto canvases with sampled resolution $r \in \mathcal{R}$, location $\ell \in \mathcal{L}$, and relative scale $\rho \in \mathcal{S}$. 
This produces QR canvases $C(r,\ell,\rho)$ and masks $M(r,\ell,\rho)$ covering varied positions, scales, and aspect ratios. 
Third, we use a pretrained outpainting model to complete the surrounding canvas, producing a fused target image $I_{\mathrm{tgt}}$. 
We then paste the corresponding standard QR code back at the same location and scale to obtain the model input $I_{\mathrm{src}}$.

The resulting pairs $(I_{\mathrm{src}}, I_{\mathrm{tgt}})$ provide scanner-validated QR targets with diverse content, resolutions, placements, and code sizes, supporting low-intrusion QR embedding beyond centered standalone QR compositions.
Appendix~\ref{supp:dataset-details} provides further details on dataset construction.

\subsection{Two-Stage Adaptation}
\label{sec:method:training}

Figure~\ref{fig:training} overviews our two-stage adaptation procedure: (i) QR-driven inpainting and (ii) QR-driven fusing.
Both stages share the same editing backbone and training pipeline, and only differ in their supervision signals.

\paragraph{Common setup.}
Given a paired sample $(I_{\mathrm{src}}, I_{\mathrm{tgt}})$, we encode both images into latent space using the VAE encoder $\mathcal{E}_\phi$~\cite{kingma2022vae}:
$z_s=\mathcal{E}_\phi(I_{\mathrm{src}})$ and $z_t=\mathcal{E}_\phi(I_{\mathrm{tgt}})$.
The source latent $z_s$ is used as the editing condition.
Following a conditional flow formulation, we sample noise $\epsilon \sim \mathcal{N}(0,I)$ and a timestep $\tau \sim \mathcal{U}[0,1]$, and form the noisy target latent
\begin{equation}
\bar z(\tau) = (1-\tau) z_t + \tau \epsilon .
\end{equation}
The model predicts the velocity $u_\theta$ from $\bar z(\tau)$ conditioned on $z_s$, and is optimized with
\begin{equation}
\mathcal{L}_{\mathrm{fm}}
=
\mathbb{E}_{\tau,\epsilon}
\left[
\bigl\|
u_\theta(\bar z(\tau), \tau \mid z_s)
-
(\epsilon - z_t)
\bigr\|_2^2
\right].
\end{equation}

To stabilize scene-wide appearance and suppress background drift, we add a full-image pixel reconstruction loss.
We obtain $\hat I$ by decoding $\hat z_0=\bar z(\tau)-\tau u_\theta$ after undoing the VAE scaling and shift, and compute:
\begin{equation}
\mathcal{L}_{\mathrm{pix}}
\;=\;
\bigl\|\hat I - I_{\mathrm{tgt}}\bigr\|_1 .
\end{equation}

\paragraph{Stage~1: QR-Driven Inpainting.}
Stage~1 learns a repainting prior from ordinary clean images. 
Given a clean image $I_{\mathrm{clean}}$, we paste a standard QR code onto a sampled region to obtain $I_{\mathrm{paste}}$, and set $(I_{\mathrm{src}}, I_{\mathrm{tgt}}) = (I_{\mathrm{paste}}, I_{\mathrm{clean}})$.
The objective is
\begin{equation}
\mathcal{L}^{(1)}
\;=\;
\mathcal{L}_{\mathrm{fm}}
\;+\;
\beta\,\mathcal{L}_{\mathrm{pix}}.
\end{equation}
This stage teaches the model to reliably treat the pasted-QR region as editable while preserving global content, and establishes a strong inpainting prior that enables diverse yet coherent content completion in the QR region, providing a robust initialization for the subsequent fusion stage.

\paragraph{Stage~2: QR-Driven Fusing.}
Stage~2 uses the paired fusion data constructed in Sec.~\ref{sec:method:dataset}. 
Here, $I_{\mathrm{src}}$ is obtained by pasting a standard QR code onto the target region, and $I_{\mathrm{tgt}}$ is the corresponding fused QR image.
The model is trained to convert the QR-overlaid input into a visually integrated yet decodable result.
With the gated QR module loss ${\mathcal{L}}_{\mathrm{qr}}$ defined in Sec.~\ref{sec:method:qr-loss}, the objective becomes
\begin{equation}
\mathcal{L}^{(2)}
\;=\;
\mathcal{L}_{\mathrm{fm}}
\;+\;
\beta\,\mathcal{L}_{\mathrm{pix}}
\;+\;
\gamma\,\mathcal{L}_{\mathrm{qr}}.
\end{equation}

\subsection{Gated QR Module Loss}
\label{sec:method:qr-loss}

QR supervision is necessary for maintaining scannability during QR fusion.
Prior works often enforce uniform module-wise QR constraints throughout training~\cite{su2021artcoder,qrdiffusion}, even after the code is already decodable.
However, due to error correction, a QR code can remain decodable with a limited fraction of imperfect modules.
Over-constraining all modules can therefore unnecessarily increase QR visual salience and compromise visual integration.
We thus adopt a gated QR module loss: once the QR code is reliably scannable, QR gradients are down-weighted so that optimization can prioritize visual integration while tolerating harmless module imperfections.

\paragraph{QR region extraction and discretization.}
Given the QR-overlaid input $I_{\mathrm{src}}$ and the prediction $\hat I$, we extract the QR region $\Omega$ from both images, obtaining $I_{\mathrm{src},\Omega}$ and $\hat I_{\Omega}$.
We then discretize $\Omega$ into a $K\times K$ grid of modules $\{\mathcal{G}_{ij}\}_{i,j=1}^{K}$, where $K$ is determined by the QR version (e.g., $K{=}29$ for Version~3).
Since $I_{\mathrm{src},\Omega}$ contains a standard QR patch, its binary module labels $y_{ij}\in\{0,1\}$ are directly available, where $y_{ij}=1$ denotes a dark module.
For the prediction $\hat I_{\Omega}$, we compute the mean intensity of each module:
\begin{equation}
\bar g_{ij} \;=\; \frac{1}{|\mathcal{G}_{ij}|}\sum_{(u,v)\in \mathcal{G}_{ij}} \hat I_\Omega(u,v)\, .
\end{equation}
To reduce sensitivity to global brightness shifts, we estimate an adaptive threshold $\eta$ from $\{\bar g_{ij}\}$ using Otsu's method, and detach it during backpropagation.

\paragraph{Margin-based module loss.}
We define a signed margin score:
\begin{equation}
d_{ij}
=
(2y_{ij}-1)(\eta-\bar g_{ij}).
\end{equation}
A positive $d_{ij}$ indicates that the predicted module lies on the correct side of the threshold, and a larger value indicates a safer separation.
We enforce a margin $m>0$ with a hinge loss:
\begin{equation}
\ell_{ij}
=
\max(0, m-d_{ij}).
\end{equation}
The raw module loss is averaged over margin-violating modules:
\begin{equation}
\mathcal{L}_{\mathrm{mod}}
=
\frac{
\sum_{i,j} \ell_{ij}
}{
\sum_{i,j} \mathbf{1}\{d_{ij}<m\} + \varepsilon
}.
\end{equation}
Thus, modules with sufficient margin have $\ell_{ij}=0$ and receive no QR-loss gradient.

\paragraph{Scanner-validated global gate.}
Module-level correctness does not directly indicate whether the full QR code is decodable, because real scanners use global detection, alignment, and error correction.
We therefore use an off-the-shelf QR scanner $\mathrm{Dec}(\cdot)$ as a global decodability signal.
If the prediction can be decoded successfully, we down-weight the module loss to reduce unnecessary QR visual salience.
Otherwise, we apply the full module loss:
\begin{equation}
\mathcal{L}_{\mathrm{qr}}
=
\begin{cases}
\lambda \mathcal{L}_{\mathrm{mod}}, & \mathrm{Dec}(\hat I)=1, \\
\mathcal{L}_{\mathrm{mod}}, & \mathrm{Dec}(\hat I)=0 .
\end{cases}
\end{equation}
The scanner is used only for validation and does not receive gradients.
In practice, decoding is performed every $N$ steps, and the loss is down-weighted only after $k$ consecutive successful scans to avoid unstable switching.

\section{Experiments}
\label{sec:exp}

\subsection{Implementation}
\label{sec:exp:impl}

We implement our pipeline in Python with PyTorch and conduct all experiments on NVIDIA A100 GPUs. 
We fine-tune the backbone of FLUX.1 Kontext~\cite{labs2025flux} via LoRA~\cite{hu2021lora} while keeping the VAE unchanged.
We use Adam with a learning rate of $1\times10^{-4}$ and train for 5{,}000 steps in each stage, with $\beta=\gamma=1$.
Our standard QR codes include Versions~3/4/5 (with $29\times29$, $33\times33$, and $37\times37$ modules, respectively) and cover all standard error-correction levels (L/M/Q/H).
We use an open-sourced implementation of WeChat scanner~\cite{wechat-scanner} as the black-box validator in data generation and the global decoding gate.
To synthesize training data, we adopt three SD community checkpoints to produce diverse styles, including DreamShaper~\cite{lykon_dreamshaper}, Realistic Vision~\cite{sg161222_realisticvision}, and PrimeMix~\cite{civitai_primemix}, coupled with the use of the ControlNet model QR Code Monster~\cite{qrcodemonster}.
Images are generated with multiple canvas configurations centered around $1024\times1024$, spanning various aspect ratios.
Stage~1 uses 10K Internet images with random QR overlays.
Stage~2 uses 10K generated pairs screened for decodability and manually checked for visual quality and integration.
For evaluation, we overlay standard QR codes with varied payload types, lengths, and QR settings on 100 held-out host images, about 80\% independently generated and 20\% existing photographs, designs, or artworks.

\subsection{Qualitative Evaluation}

\begin{figure}[t]
  \centering
  \includegraphics[width=\columnwidth]{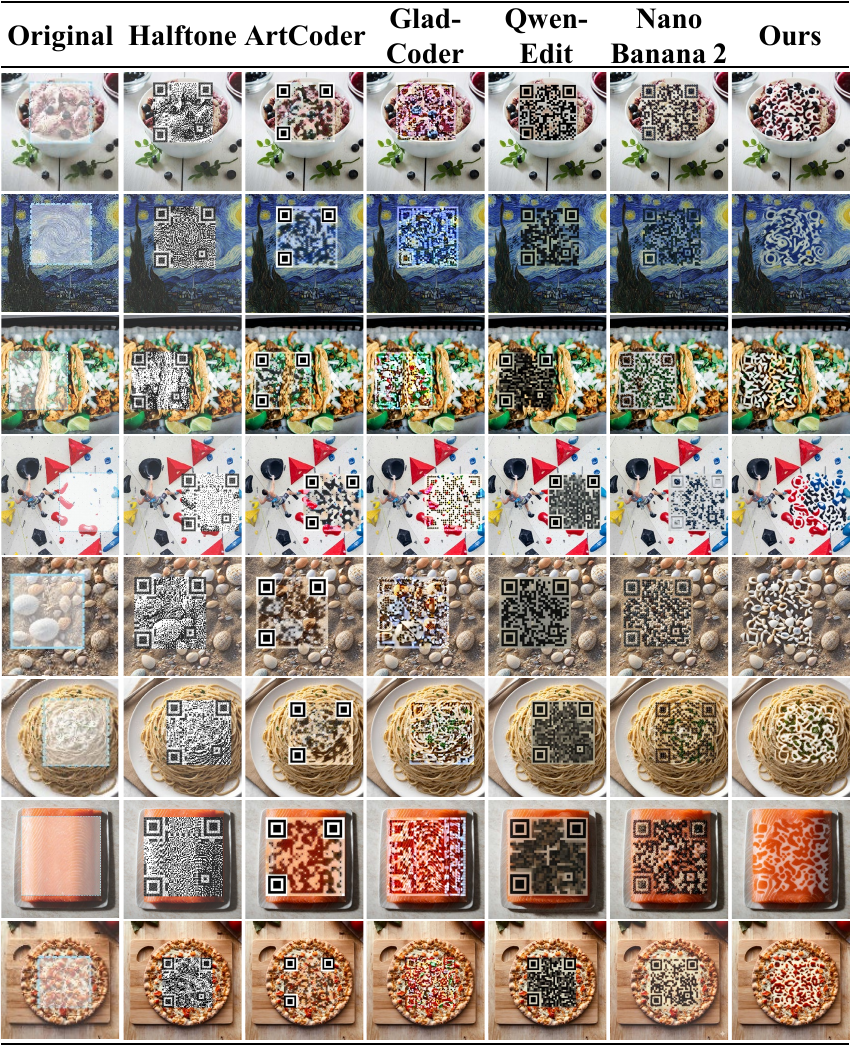}
  \caption{Qualitative comparison across different methods.
  QRFusion better integrates QR structures into the host image while preserving scannability.
  }
  \label{fig:qualitative-results}
\end{figure}

We compare QRFusion with closely related image-driven aesthetic QR synthesis baselines, including Halftone~\cite{chu2013half}, ArtCoder~\cite{su2021artcoder}, and GladCoder~\cite{xie2024gladcoder}. 
To align them with our setting, we adapt these methods with a consistent patch-based protocol.
Specifically, we feed the cropped target region as content input and use the full image as style reference when required, then paste the generated patch back for visualization.
We also include general image editors, including Qwen-Image-Edit~\cite{wu2025qwen} and Nano Banana~2~\cite{gemini31flashimagepreview,nanobanana2_blog}.

The results are shown in Figure~\ref{fig:qualitative-results}.
We mainly assess the visual quality of the fused QR images and the overall harmony between the edited region and its surrounding context.
Halftone and Qwen-Image-Edit often leave a black-and-white block, disrupting image harmony.
ArtCoder yields a more pleasing fusion but retains explicit finder markers, making the QR pattern salient.
GladCoder blends finder markers better, though its visual quality is occasionally lower than QRFusion.
Nano Banana~2 may reuse local scene materials in the QR region, yet the QR pattern remains noticeable, limiting fusion quality.
In contrast, QRFusion reconstructs QR modules from local scene materials, achieving stronger contextual coherence while preserving decodability.

\subsection{Quantitative Evaluation}

\begin{table*}[t]
  \centering
  \setlength{\tabcolsep}{0.55mm}
  \begin{tabular*}{\textwidth}{@{\extracolsep{\fill}}lccccccccc@{}}
    \toprule
    Method & PSNR$\uparrow$ & LPIPS$\downarrow$ & $\Delta$MUSIQ$\downarrow$
      & CLIP-IQA$\uparrow$ & HPS-v2$\uparrow$ & QR-PSNR$\uparrow$ & QR-LPIPS$\downarrow$
      & Digital SSR$\uparrow$ & Physical SSR$\uparrow$ \\
    \midrule
    Halftone & 12.95 & 0.354 & 6.286 & 0.481 & 0.189
      & 7.850 & 0.875 & \underline{96.00\%} & \underline{94.00\%} \\
    ArtCoder & \underline{15.11} & 0.214 & 2.204 & 0.518 & 0.196
      & 8.672 & 0.667 & \textbf{96.33\%} & \textbf{95.00\%} \\
    GladCoder & 14.75 & \underline{0.205} & \underline{1.618} & 0.528 & \underline{0.215}
      & 8.311 & \underline{0.645} & 70.33\% & 68.00\% \\
    Qwen-Image-Edit & 14.40 & 0.316 & 4.633 & 0.539 & 0.196
      & 8.479 & 0.859 & 22.67\% & 19.00\% \\
    Nano Banana 2 & 14.83 & 0.266 & 1.648 & \underline{0.576} & 0.193
      & \underline{8.893} & 0.740 & 34.00\% & 32.00\% \\
    \textbf{QRFusion} & \textbf{16.29} & \textbf{0.193} & \textbf{1.439} & \textbf{0.625} & \textbf{0.227}
      & \textbf{10.241} & \textbf{0.617} & 94.67\% & 93.00\% \\
    \bottomrule
  \end{tabular*}
  \caption{Quantitative comparison on 100 evaluation samples.
  Best and second-best scores are in bold and underlined, respectively.}
  \label{tab:main-comparison}
\end{table*}

\paragraph{Quantitative Comparison.}
We assess full-image preservation with PSNR and LPIPS, and compare corresponding crops from original and edited images with QR-PSNR and QR-LPIPS.
$\Delta$MUSIQ measures the absolute MUSIQ~\cite{ke2021musiq} gap between the QR region and its context.
We report CLIP-IQA~\cite{wang2023exploring} and HPS-v2~\cite{wu2023human} for perceptual quality.
Digital and physical scanning success rates (SSR) use three WeChat scans and one native iPhone scan per output, respectively.
QRFusion achieves the best visual scores in Table~\ref{tab:main-comparison} with high digital and physical SSRs of 94.67\% and 93\%, respectively.

\paragraph{Scanning Robustness.}

\begin{table}[t]
  \centering
  {\small
    \setlength{\tabcolsep}{1mm}
    \begin{tabular*}{\columnwidth}{@{\extracolsep{\fill}}llcccccc@{}}
      \toprule
      \multirow{2}{*}{Phone} &
      \multirow{2}{*}{App} &
      \multicolumn{2}{c}{$(3\,\mathrm{cm})^2$} &
      \multicolumn{2}{c}{$(5\,\mathrm{cm})^2$} &
      \multicolumn{2}{c}{$(7\,\mathrm{cm})^2$} \\
      \cmidrule(lr){3-4}
      \cmidrule(lr){5-6}
      \cmidrule(lr){7-8}
      & &
      $45^\circ$ & $90^\circ$ &
      $45^\circ$ & $90^\circ$ &
      $45^\circ$ & $90^\circ$ \\
      \midrule
      \multirow{3}{*}{Apple}
        & Scanner & 95.33 & 95.67 & 98.33 & 100 & 100 & 100 \\
        & TikTok  & 100   & 100   & 100   & 100 & 100 & 100 \\
        & WeChat  & 100   & 100   & 100   & 100 & 100 & 100 \\
      \midrule
      \multirow{3}{*}{Huawei}
        & Scanner & 100   & 100   & 100   & 100 & 100 & 100 \\
        & TikTok  & 94.33 & 100   & 94.67 & 100 & 97.33 & 100 \\
        & WeChat  & 96.00  & 98.67 & 97.67 & 100 & 97.67 & 100 \\
      \bottomrule
    \end{tabular*}
  }
  \caption{SSR (\%) across devices, apps, QR sizes, and viewing angles.
  ``Scanner'' denotes the native system scanner.}
  \label{tab:scan-accuracy}
\end{table}

We further assess the scannability of 30 QRFusion outputs across mobile devices and scanning apps, varying the physical QR size and viewing angle.
For each configuration, we perform 10 trials per image and count a trial as successful if the payload is decoded within 5 seconds.
As shown in Table~\ref{tab:scan-accuracy}, scanning success rates exceed 94\% in all tested configurations.

\begin{figure}[t]
  \centering
  \includegraphics[width=\linewidth]{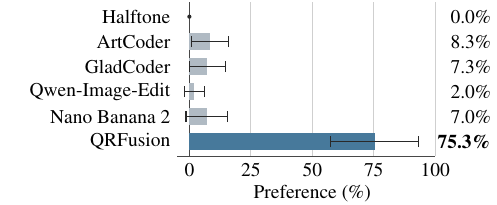}
  \caption{User preference. Error bars show one sample SD above and below the mean selection rate.}
  \label{fig:user-study}
\end{figure}

\paragraph{User Study.}
We conduct a user preference study as a complementary evaluation of visual integration.
The study includes 100 test cases and 30 participants, each evaluating 10 cases, resulting in 300 votes in total.
Each case presents six anonymized method outputs generated from the same input, and the outputs are shown in random order to reduce ordering bias.
Participants are asked to select the most preferred result, considering both host-image preservation and QR integration.
No demographic or sensitive personal information is collected.
As shown in Figure~\ref{fig:user-study}, QRFusion receives 226 of 300 votes (75.33\%), with a standard deviation of 17.76 percentage points across participants' selection rates.

\subsection{Ablation Study}
\label{sec:exp:ablation}

\begin{table}[t]
  \centering
  {\small
    \setlength{\tabcolsep}{0.55mm}
    \begin{tabular}{@{}lcccccc@{}}
      \toprule
      Setting & PSNR$\uparrow$ & LPIPS$\downarrow$ & \shortstack{$\Delta$\\MUSIQ$\downarrow$}
        & \shortstack{CLIP-\\IQA$\uparrow$} & \shortstack{HPS-\\v2$\uparrow$} & \shortstack{Digital\\SSR$\uparrow$} \\
      \midrule
      \multicolumn{7}{@{}l}{\textbf{Training}} \\
      Kontext (base) & 11.34 & 0.328 & 5.792 & 0.438 & 0.186 & 40.67\% \\
      Kontext FT & 15.56 & 0.199 & 1.712 & 0.618 & 0.214 & 23.33\% \\
      w/o Stage~1 & 16.22 & 0.199 & 1.660 & 0.597 & 0.201 & 93.33\% \\
      \midrule
      \multicolumn{7}{@{}l}{\textbf{QR supervision}} \\
      w/o QR loss & \textbf{17.03} & \textbf{0.189} & 1.473 & \textbf{0.636} & \textbf{0.228} & 51.00\% \\
      Ungated $0.3\times$ & 16.26 & \underline{0.193} & \underline{1.471} & 0.620 & 0.214 & 69.33\% \\
      Ungated $0.5\times$ & 16.11 & 0.195 & 1.516 & 0.607 & 0.211 & 83.00\% \\
      Ungated $0.7\times$ & 15.96 & 0.196 & 1.587 & 0.603 & 0.206 & 91.33\% \\
      Ungated $1.0\times$ & 15.88 & 0.200 & 1.634 & 0.593 & 0.211 & \textbf{96.67\%} \\
      Center-weighted & 16.18 & 0.196 & 1.512 & 0.611 & 0.216 & \underline{95.67\%} \\
      \midrule
      \textbf{QRFusion} & \underline{16.29} & \underline{0.193} & \textbf{1.439} & \underline{0.625} & \underline{0.227} & 94.67\% \\
      \bottomrule
    \end{tabular}
  }
  \caption{Training and QR supervision ablations. Best and second-best scores are in bold and underlined, respectively.}
  \label{tab:ablation-quantitative}
\end{table}

\paragraph{Impact of Two-Stage Training.}
In Table~\ref{tab:ablation-quantitative}, all fine-tuned variants share the backbone, LoRA setup, and 10K training steps.
Without Stage~1, our Stage~2 objective raises digital SSR from 23.33\% (Kontext FT, flow matching only) to 93.33\%, with unchanged LPIPS (0.199).
Stage~1 pretraining further improves preservation and decoding, reducing LPIPS to 0.193 and raising SSR to 94.67\%.

\begin{figure}[t]
  \centering
  \includegraphics[width=\columnwidth]{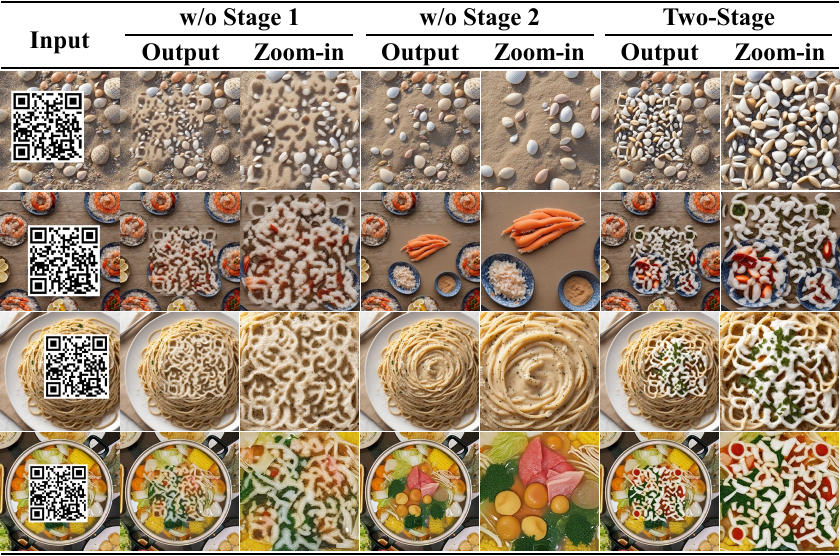}
  \caption{Ablation on two-stage training.
  Each variant shows the fused output and a QR-region zoom-in.}
  \label{fig:two-stage-ablation}
\end{figure}

Figure~\ref{fig:two-stage-ablation} illustrates the effects of each training stage. Without Stage~1, outputs may remain scannable and stylistically consistent, but often rely on texture-based shortcuts, reusing nearby dark--light patterns to imitate the QR grid.
In the top example, shadows on the sand form a coherent but content-poor QR pattern.
The full model instead uses diverse shell colors and shapes to form the QR structure, producing richer, more natural integration.
Without Stage~2, the model can plausibly complete the missing region with meaningful content, but fails to produce a scannable code.

\paragraph{Impact of Gated QR Module Loss.}
Under the same two-stage training schedule, we compare variants without QR loss, with ungated module-mean loss at fixed multipliers of $0.3\times$, $0.5\times$, $0.7\times$, and $1.0\times$, or with a center-weighted Gaussian module loss adapted from prior work~\cite{su2021artcoder,liao2025diffqrcoder}.

\begin{figure}[t]
  \centering
  \includegraphics[width=\columnwidth]{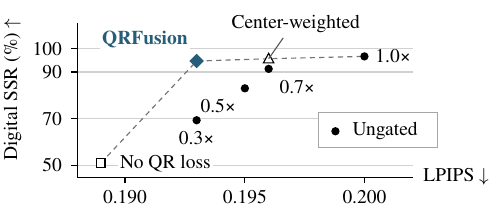}
  \caption{QR supervision trade-offs. The dashed line connects nondominated settings.}
  \label{fig:qr-pareto}
\end{figure}

Table~\ref{tab:ablation-quantitative} and Figure~\ref{fig:qr-pareto} show that removing the QR loss drops digital SSR to 51.00\%.
Increasing the ungated multiplier from $0.3\times$ to $1.0\times$ raises digital SSR from 69.33\% to 96.67\% and increases LPIPS from 0.193 to 0.200.
Gated supervision achieves 94.67\% digital SSR with LPIPS of 0.193 and the lowest $\Delta$MUSIQ, balancing preservation and decodability.

\begin{figure}[t]
  \centering
  \includegraphics[width=\columnwidth]{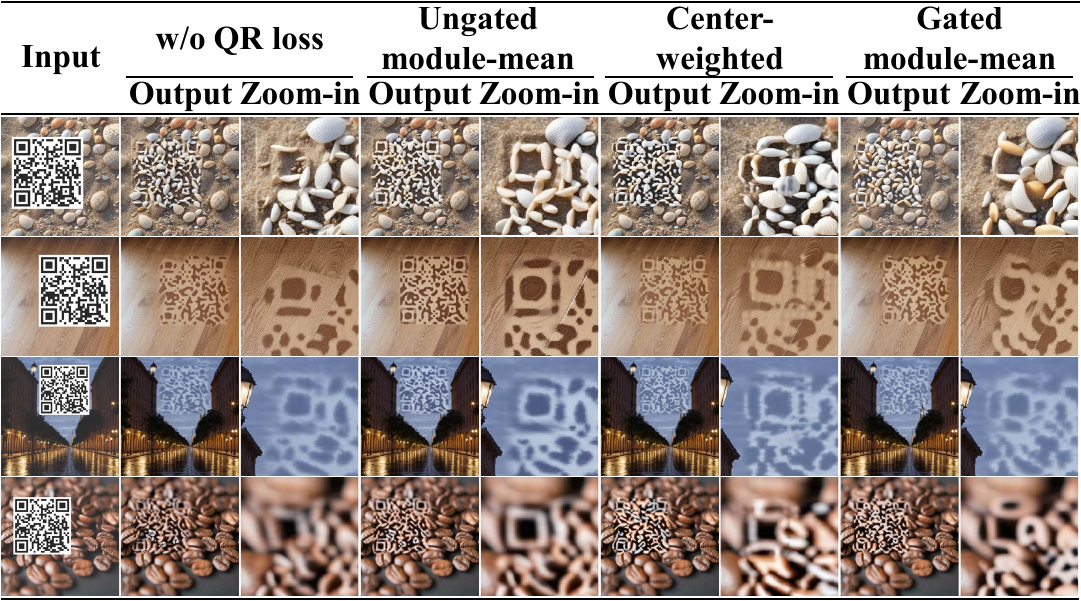}
  \caption{Ablation on gated QR supervision.
  Each variant shows the fused output and a QR-region zoom-in. The ungated loss uses a $1.0\times$ multiplier.}
  \label{fig:qr-loss-ablation}
\end{figure}

Figure~\ref{fig:qr-loss-ablation} illustrates the effects of QR supervision. Without QR loss, outputs appear visually plausible, but unstable QR structures can impair decodability.
Ungated supervision improves scannability, but its persistent constraints make the QR grid more visually prominent.
Center-weighted supervision can introduce center-spot artifacts that disrupt visual coherence.
Gated supervision yields more coherent local content while reducing the visibility of the QR structure.

\section{Conclusion and Limitations}
\label{sec:conclusion}

We presented QRFusion, a diffusion-based framework for low-intrusion QR embedding in existing visual designs.
QRFusion combines layout-diverse training pairs, two-stage adaptation, and scanner-validated gated QR loss to balance visual integration and decodability.
Experiments show that QRFusion improves host-image preservation and local visual integration while maintaining practical scannability.

Practical use requires text or layout cues to guide users to the scan target.
Fusion quality depends on local content: smooth, low-texture, or semantically constrained regions may require more visible QR structures or synthesized visual carriers.
Scannability can also become more challenging under very small physical sizes, long payloads, high QR versions, or reduced finder-pattern visibility.

\section*{Acknowledgments}
This work was supported by the National Natural Science Foundation of China (Grant No. 62606320).

\bibliography{aaai2027}

\clearpage
\appendix
\section{Dataset Construction Details}
\label{supp:dataset-details}

In this section, we provide additional details of the paired dataset construction pipeline for Stage~2, including the generation of base QR codes, the synthesis of aesthetic QR images, and the subsequent canvas configurations used for data diversification.

\subsection{Base QR Code Specifications}

Base QR codes are generated using Anthony's QR Toolkit~\cite{antfu_qrtoolkit}. 
To cover different structural complexities, we include three QR versions, namely Versions 3, 4, and 5, together with four error correction levels (L, M, Q, and H). 
To facilitate the subsequent synthesis of aesthetic QR images, each base QR code is rendered with an additional outer margin around the QR region, allowing the generation model to fill the surrounding background content and thus better blend the QR modules with the generated appearance. 
Here, the margin is measured in modules and includes the quiet zone. 
The detailed specifications are summarized in Table~\ref{tab:base_qr_config}.

\subsection{Aesthetic QR Synthesis}

We synthesize aesthetic QR images using Stable Diffusion together with ControlNet. 
To increase stylistic diversity, we employ three popular community checkpoints, namely DreamShaper~\cite{lykon_dreamshaper}, Realistic Vision~\cite{sg161222_realisticvision}, and PrimeMix~\cite{civitai_primemix}. 
These models provide complementary visual priors: DreamShaper offers strong overall generation quality across diverse content, Realistic Vision emphasizes photorealistic rendering, and PrimeMix focuses on anime-style appearances. 
As for ControlNet, we use QR Code Monster~\cite{qrcodemonster} to preserve the QR layout during generation.

We construct a prompt pool containing 1,185 prompts covering diverse subjects and scenes. 
Combining multiple prompts with multiple diffusion checkpoints allows the synthesized aesthetic QR codes to exhibit broad semantic and stylistic variation. 
For negative conditioning, we use a fixed negative prompt composed of learned negative embeddings and standard textual suppressors targeting low-quality details, blur, noise, compression artifacts, unrealistic lighting, text/logo contamination, checkerboard patterns, and barcode-like artifacts.

During synthesis, we vary the classifier-free guidance scale, the ControlNet conditioning scale, and the ControlNet guidance interval to improve diversity while maintaining QR readability. 
Specifically, the classifier-free guidance scale is chosen from $\{5, 6, 7\}$, the ControlNet conditioning scale is chosen from $\{1.7, 1.8, 1.9\}$, and the ControlNet guidance interval uses start values from $\{0.3, 0.4\}$ and end values from $\{0.7, 0.8\}$. 
We use 50 sampling steps and randomly sample the seed for each generation. 
We use the open-source WeChat scanner~\cite{wechat-scanner} to filter out undecodable QR images.
We also manually exclude low-quality images and those in which the QR pattern disrupts the surrounding scene.
The overall generation settings are summarized in Table~\ref{tab:generation_config}.

\begin{table}[t]
  \centering
  \caption{Base QR code specifications used for synthetic data generation.}
  \label{tab:base_qr_config}
  \footnotesize
  \renewcommand{\arraystretch}{1.12}
  \setlength{\tabcolsep}{2pt}
  \begin{tabularx}{\linewidth}{@{}@{}l*{3}{>{\centering\arraybackslash}X}@{}}
    \toprule
      \textbf{Attribute} & \multicolumn{3}{c@{}}{\textbf{Setting}} \\
    \midrule
      Version & 3 & 4 & 5 \\
      Error correction level & \multicolumn{3}{c@{}}{L, M, Q, H} \\
      Module size & $29{\times}29$ & $33{\times}33$ & $37{\times}37$ \\
      Margin (modules) & 4 & 6 & 8 \\
      Rendered resolution & $740{\times}740$ & $900{\times}900$ & $1060{\times}1060$ \\
      Payload construction & \multicolumn{3}{c@{}}{Unique ID + random alphanumeric string} \\
      Random seed & \multicolumn{3}{c@{}}{42} \\
    \bottomrule
  \end{tabularx}
\end{table}

\begin{table}[t]
  \centering
  \caption{Generation settings for scanner-verified QR seed synthesis.}
  \label{tab:generation_config}
  \footnotesize
  \renewcommand{\arraystretch}{1.12}
  \setlength{\tabcolsep}{4pt}
  \begin{tabularx}{\linewidth}{@{}
    >{\raggedright\arraybackslash}p{2.45cm}
    >{\raggedright\arraybackslash}X@{}
  }
    \toprule
    \textbf{Attribute} & \textbf{Setting} \\
    \midrule
    Base SD models &
    DreamShaper~\cite{lykon_dreamshaper},
    Realistic Vision~\cite{sg161222_realisticvision},
    PrimeMix~\cite{civitai_primemix} \\
    ControlNet &
    QR Code Monster~\cite{qrcodemonster} \\
    Prompt pool size &
    1,185 prompts \\
    Negative prompt embeddings &
    \texttt{easynegative},
    \texttt{bad-hands-5},
    \texttt{bad-picture-chill-75v} \\
    CFG scale &
    $\{5, 6, 7\}$ \\
    ControlNet conditioning scale &
    $\{1.7, 1.8, 1.9\}$ \\
    ControlNet guidance start &
    $\{0.3, 0.4\}$ \\
    ControlNet guidance end &
    $\{0.7, 0.8\}$ \\
    Sampling steps &
    50 \\
    Seed &
    Randomly sampled per generation \\
    Scannability validator &
    WeChat scanner~\cite{wechat-scanner} \\
    \bottomrule
  \end{tabularx}
\end{table}

\subsection{QR Canvas Configurations}

After aesthetic QR synthesis, we extract the central QR region and place it onto larger canvases using predefined layout configurations. 
Each configuration specifies the canvas resolution, the relative QR scale, and an anchor position that controls the QR placement. 
The available configuration options are summarized in Table~\ref{tab:canvas_config}. 
Afterward, we apply FLUX.1 Fill for outpainting to complete the surrounding content, although this step does not involve additional task-specific design choices.

\begin{table}[t]
  \centering
  \caption{QR canvas configuration options.}
  \label{tab:canvas_config}
  \footnotesize
  \renewcommand{\arraystretch}{1.12}
  \setlength{\tabcolsep}{4pt}
  \begin{tabularx}{\linewidth}{@{}
    >{\raggedright\arraybackslash}p{2.15cm}
    >{\raggedright\arraybackslash}X@{}
  }
    \toprule
    \textbf{Attribute} & \textbf{Setting} \\
    \midrule
    Canvas resolution &
    $1024{\times}1024$,
    $944{\times}1104$,
    $1104{\times}944$,
    $832{\times}1248$,
    $1248{\times}832$,
    \newline
    $800{\times}1328$,
    $1328{\times}800$,
    $752{\times}1392$,
    $1392{\times}752$ \\
    QR scale &
    0.55, 0.60, 0.65, 0.70, 0.75 \\
    Anchor position &
    Center, bottom-left corner, top-left, top-center, top-right,
    left-center, right-center, bottom-center, and bottom-right rule-of-thirds positions \\
    \bottomrule
  \end{tabularx}
\end{table}

\section{More Qualitative Results}
\label{supp:extra-results}

\begin{figure}[t]
  \centering
  \includegraphics[width=0.80\columnwidth]{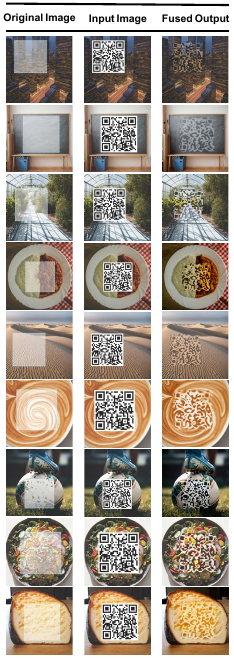}
  \caption{Additional qualitative results. Translucent squares in the left column mark the target QR regions.}
  \label{fig:extra-results}
\end{figure}

Figure~\ref{fig:extra-results} shows how QRFusion adapts QR patterns to different backgrounds and placements.
Each row shows the original image, the input with a standard QR code, and the fused output.
In textured regions, QRFusion uses existing patterns, such as ripples in the sand, to represent QR modules.
On smoother surfaces, it can introduce new details to carry the QR pattern. In the coffee example, the light and dark modules follow the swirls of foam, making the code less conspicuous.

\section{Additional Ablation Results}
\label{supp:extra-ablation}

\begin{figure*}[t]
  \centering
  \setlength{\tabcolsep}{0.5pt}
  \renewcommand{\arraystretch}{0.5}
  \begin{tabularx}{0.8\textwidth}{@{}*{7}{>{\centering\arraybackslash}X}@{}}
    \toprule
    \multirow{2}{*}{\small Input} &
    \multicolumn{2}{c}{\small w/o Stage 1} &
    \multicolumn{2}{c}{\small w/o Stage 2} &
    \multicolumn{2}{c}{\small Two-Stage} \\
    \cmidrule(lr){2-3}\cmidrule(lr){4-5}\cmidrule(lr){6-7}
    & \small Output & \small Zoom-in
    & \small Output & \small Zoom-in
    & \small Output & \small Zoom-in \\
    \midrule
    
    \includegraphics[width=\linewidth]{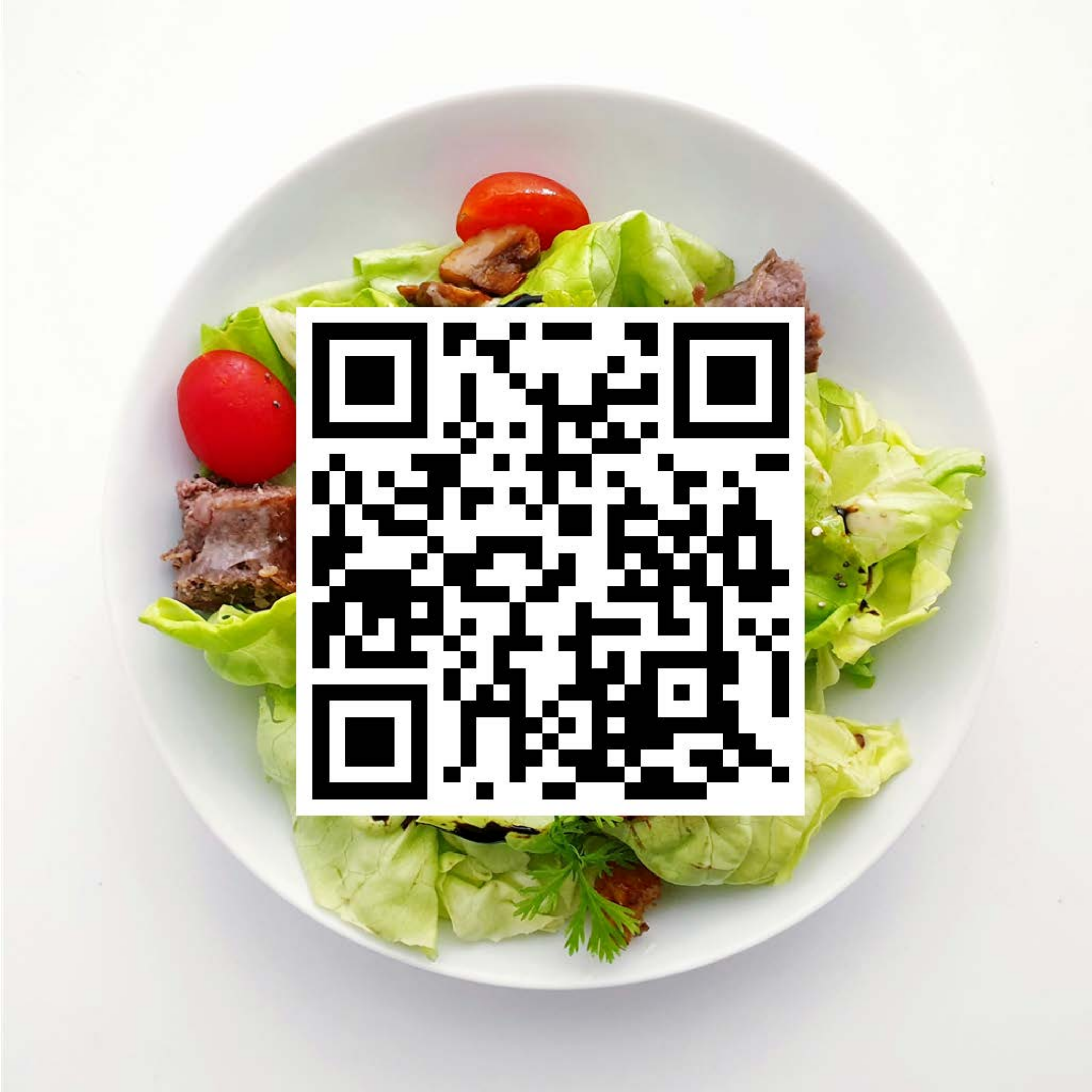} &
    \includegraphics[width=\linewidth]{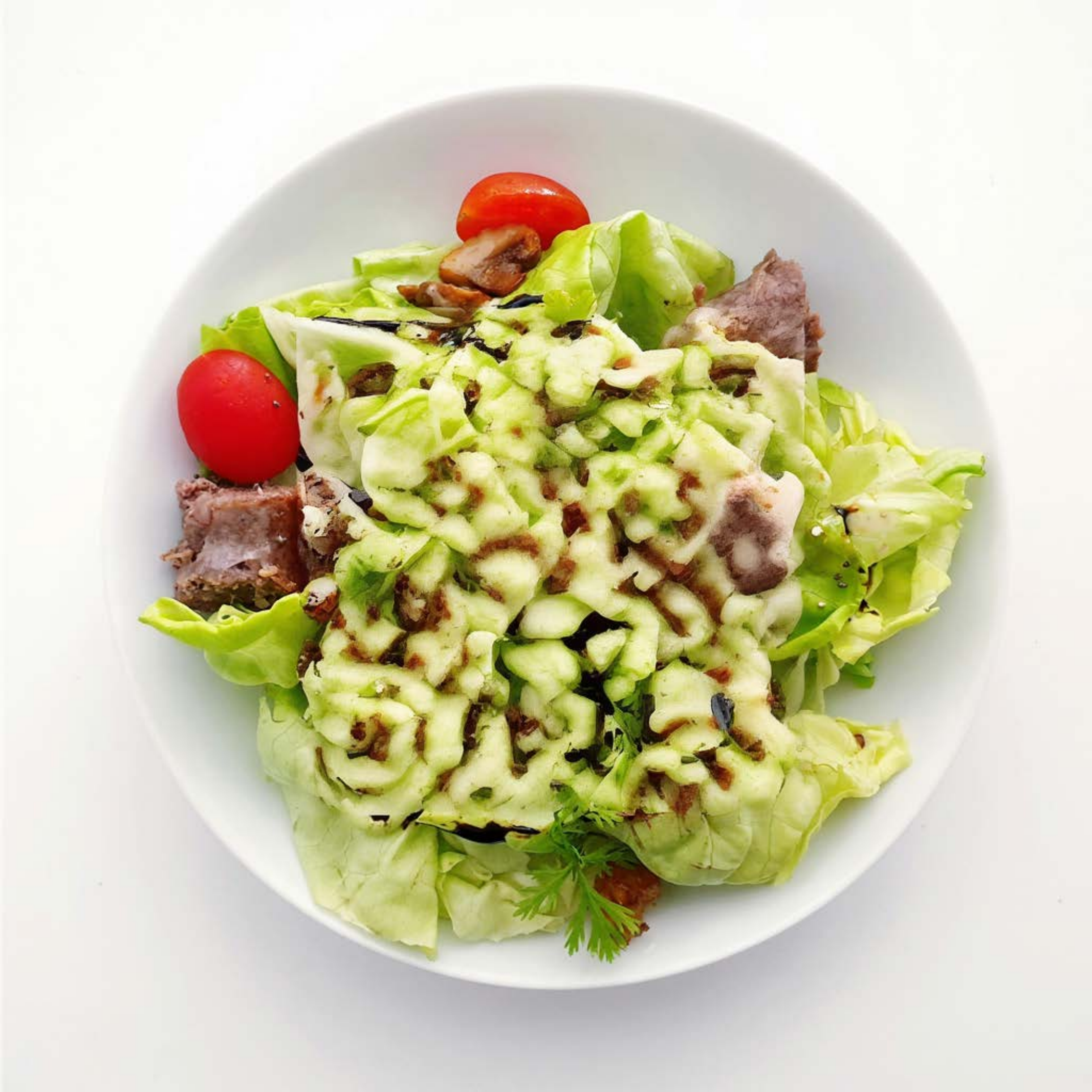} &
    \includegraphics[width=\linewidth]{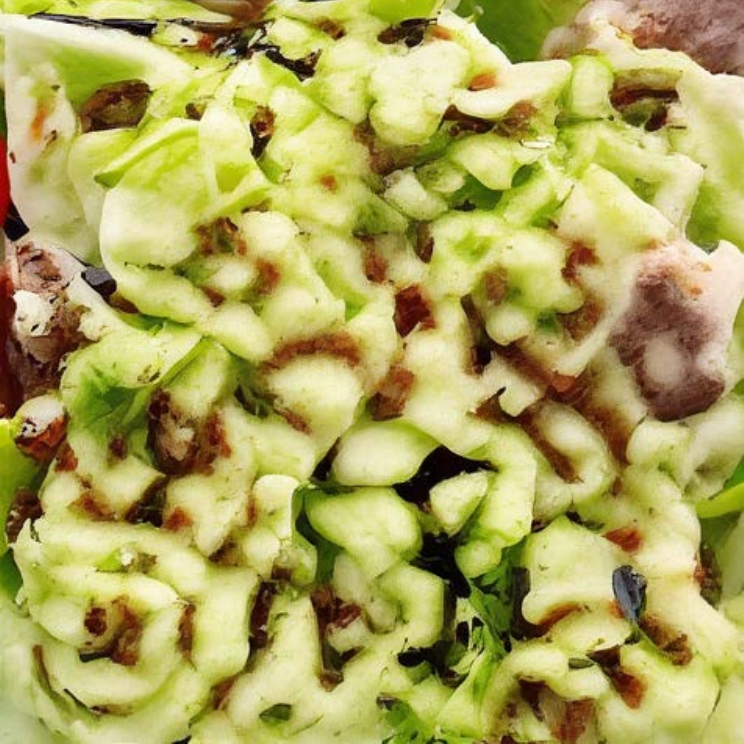} &
    \includegraphics[width=\linewidth]{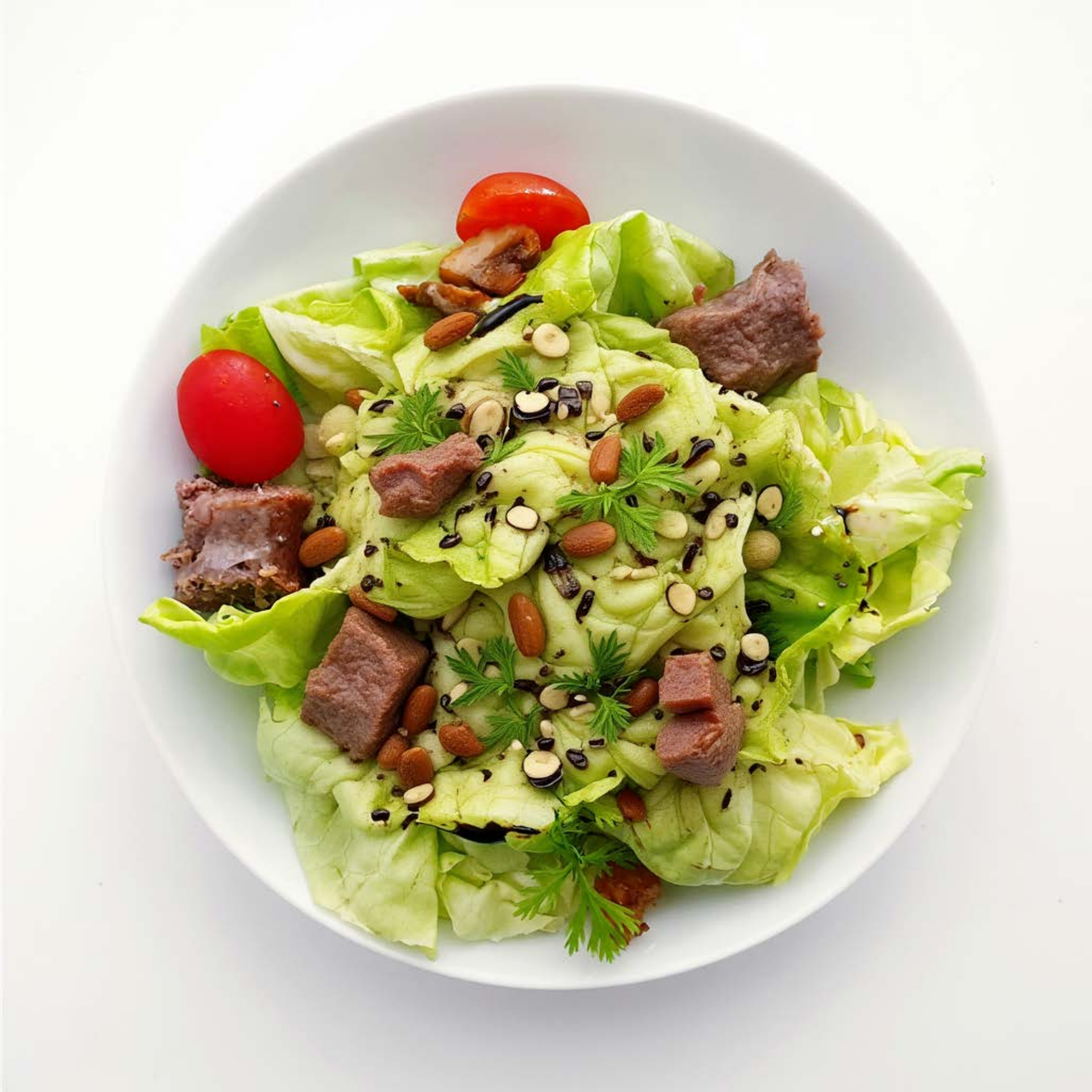} &
    \includegraphics[width=\linewidth]{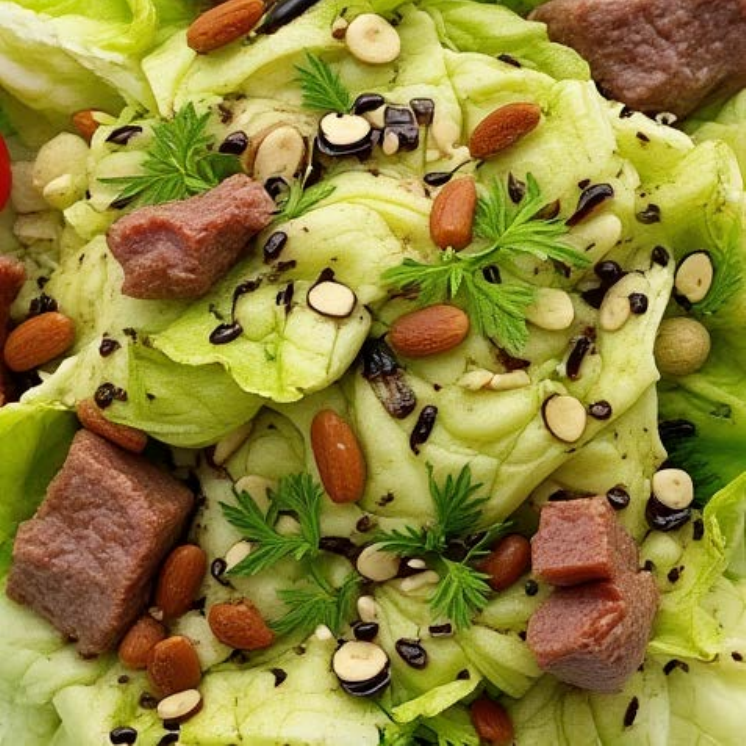} &
    \includegraphics[width=\linewidth]{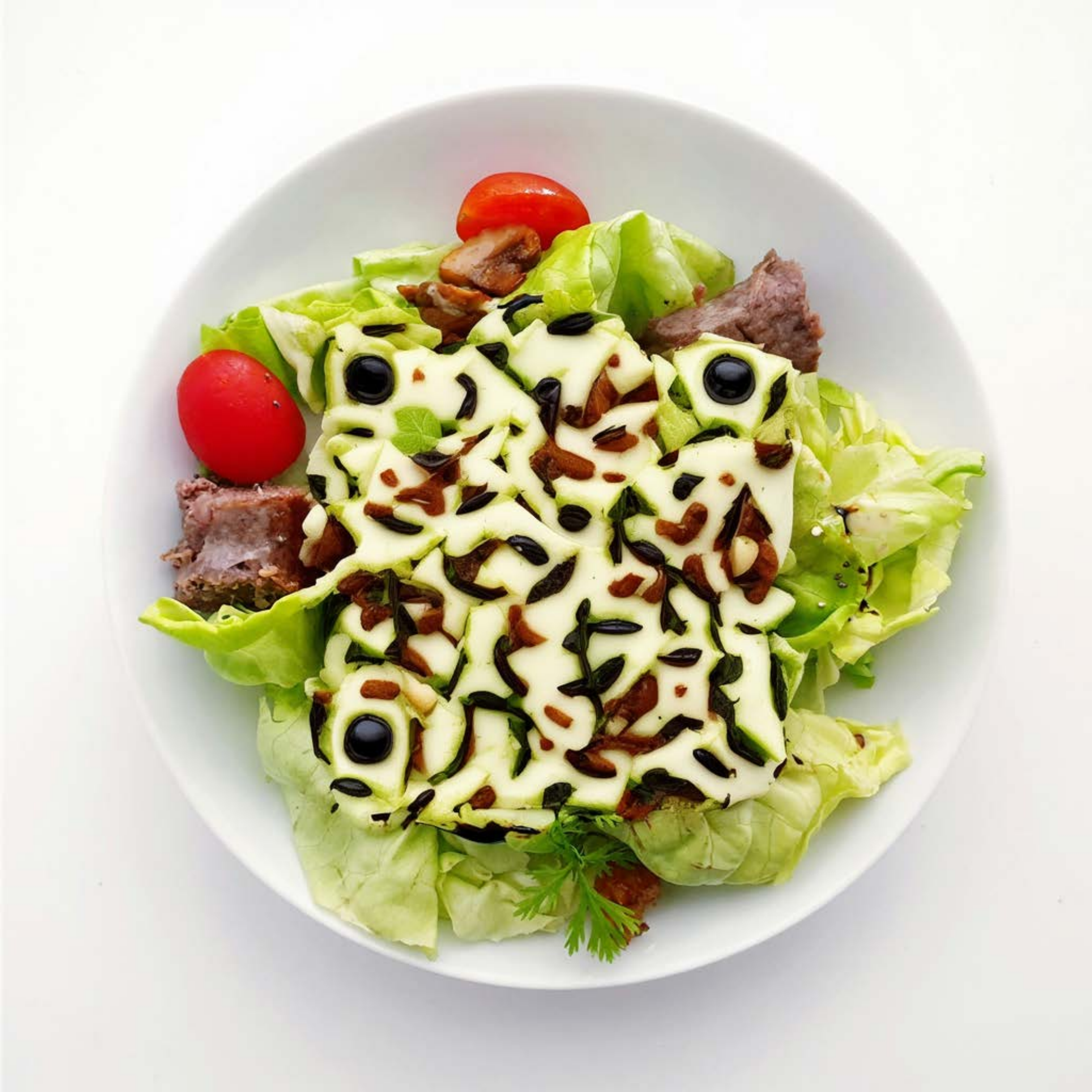} &
    \includegraphics[width=\linewidth]{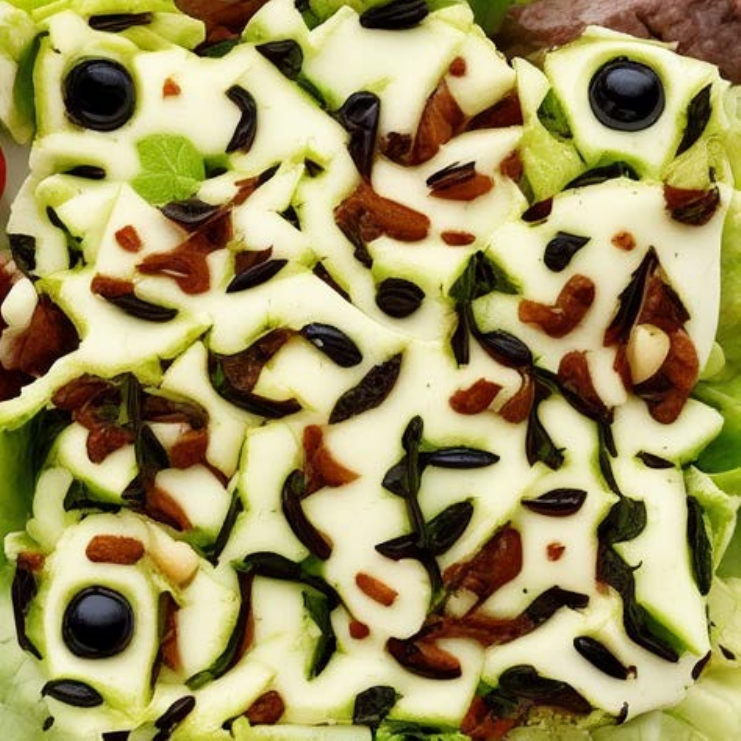} \\
    
    \includegraphics[width=\linewidth]{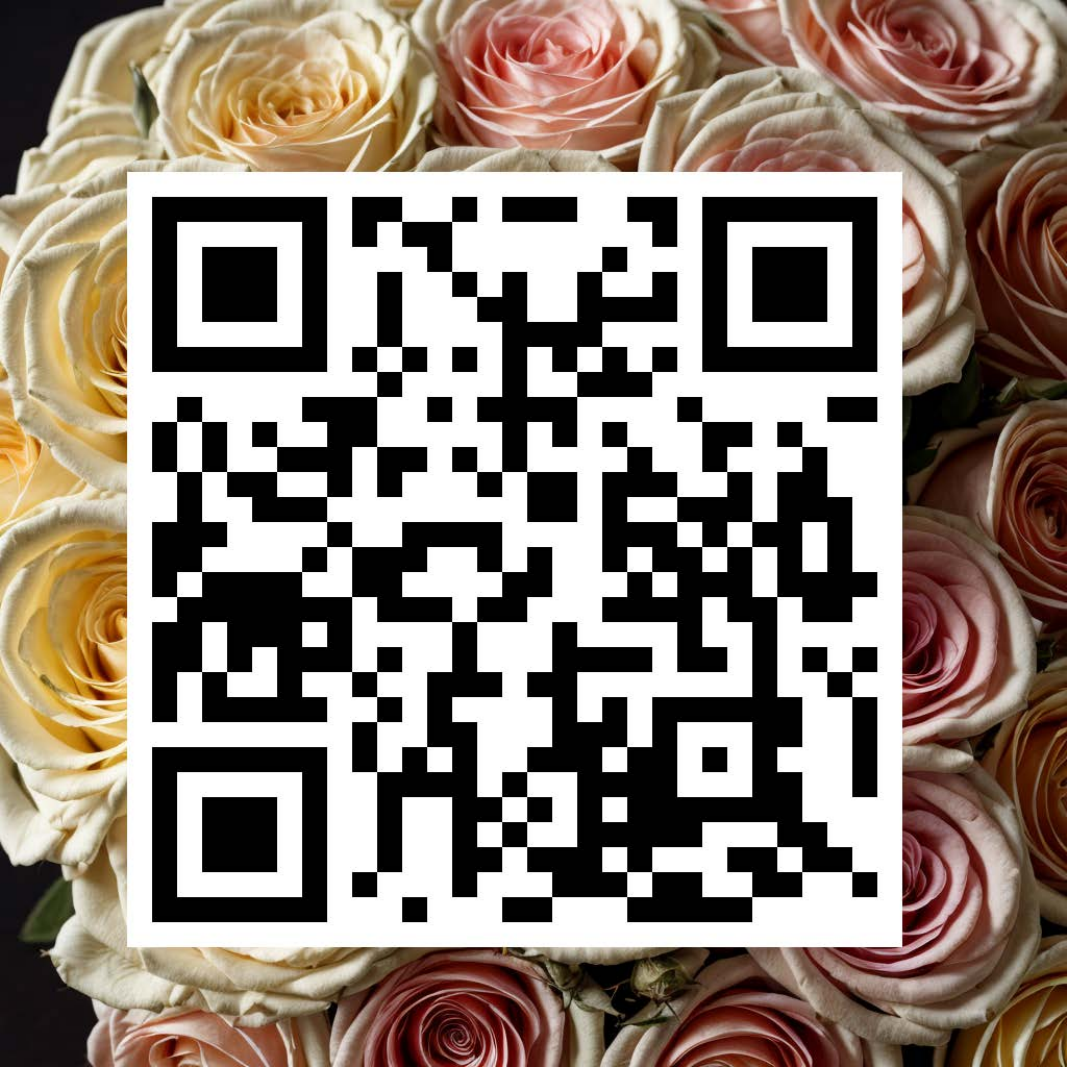} &
    \includegraphics[width=\linewidth]{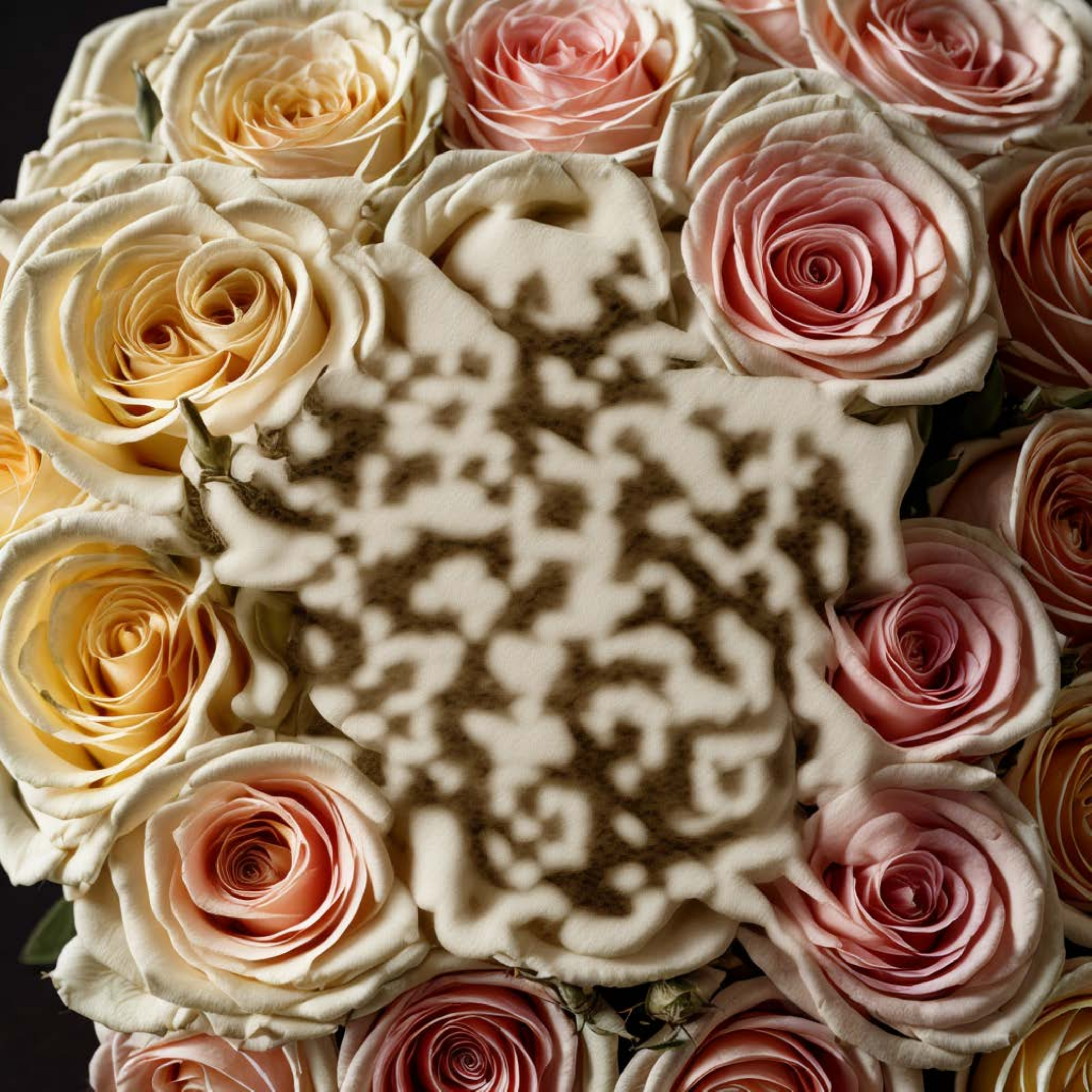} &
    \includegraphics[width=\linewidth]{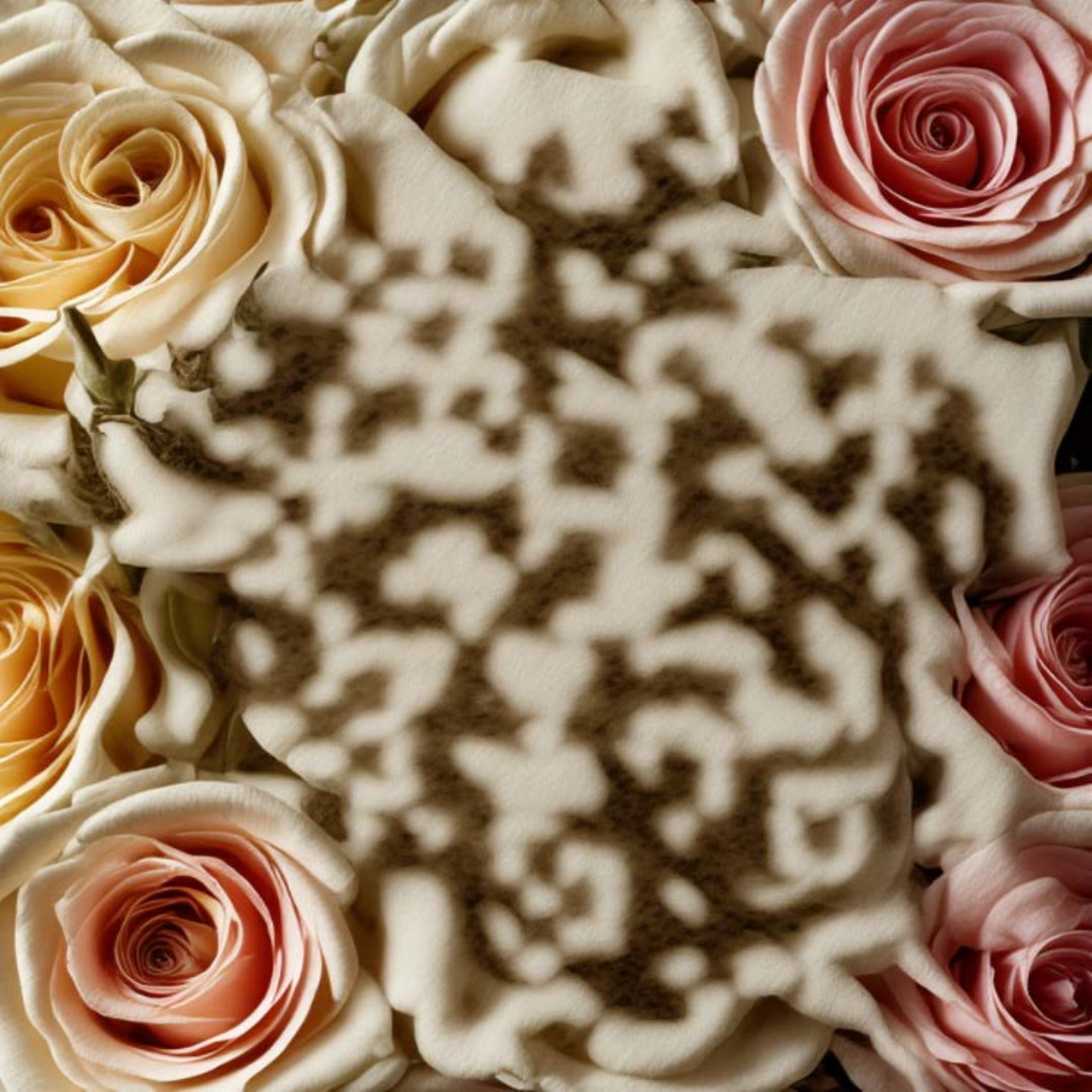} &
    \includegraphics[width=\linewidth]{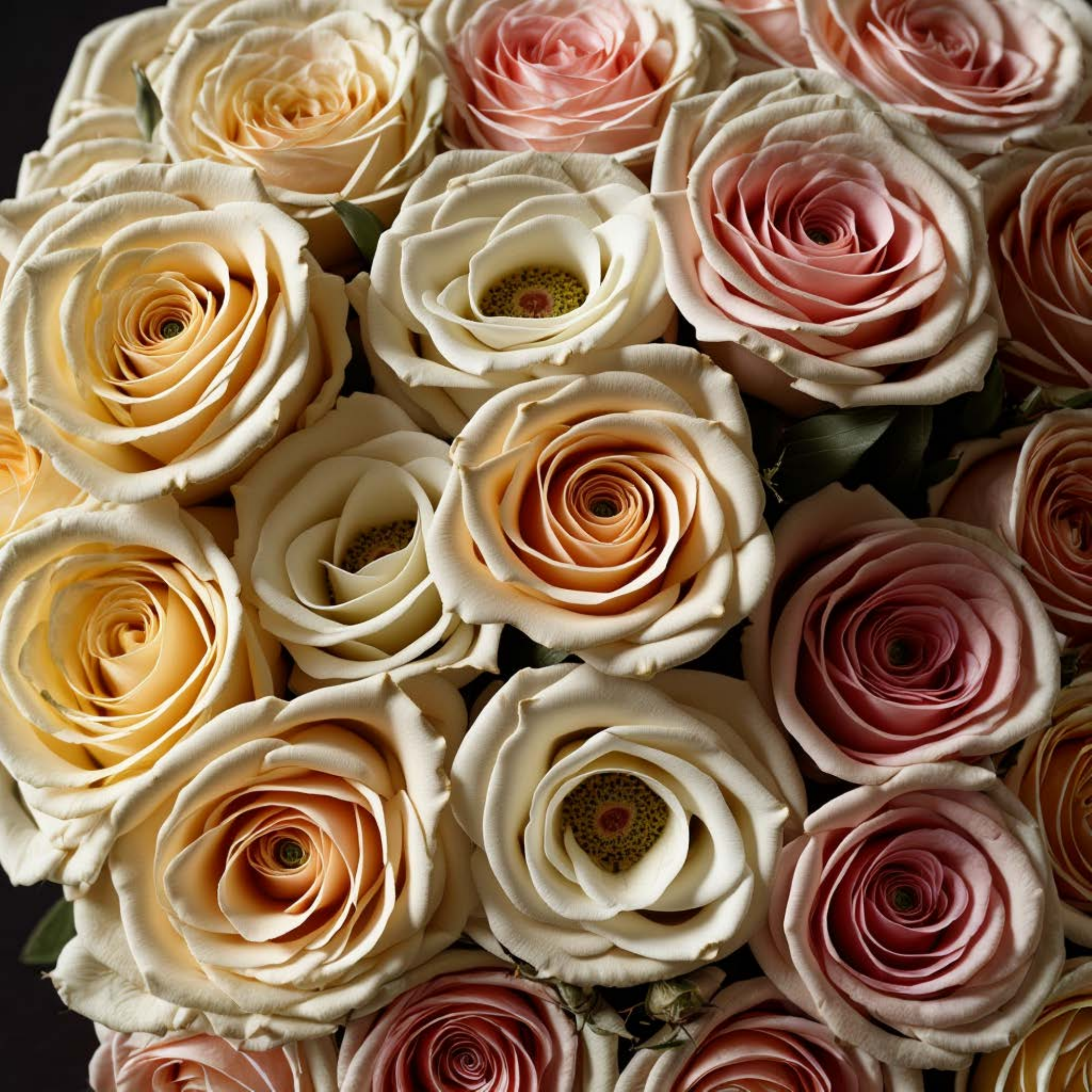} &
    \includegraphics[width=\linewidth]{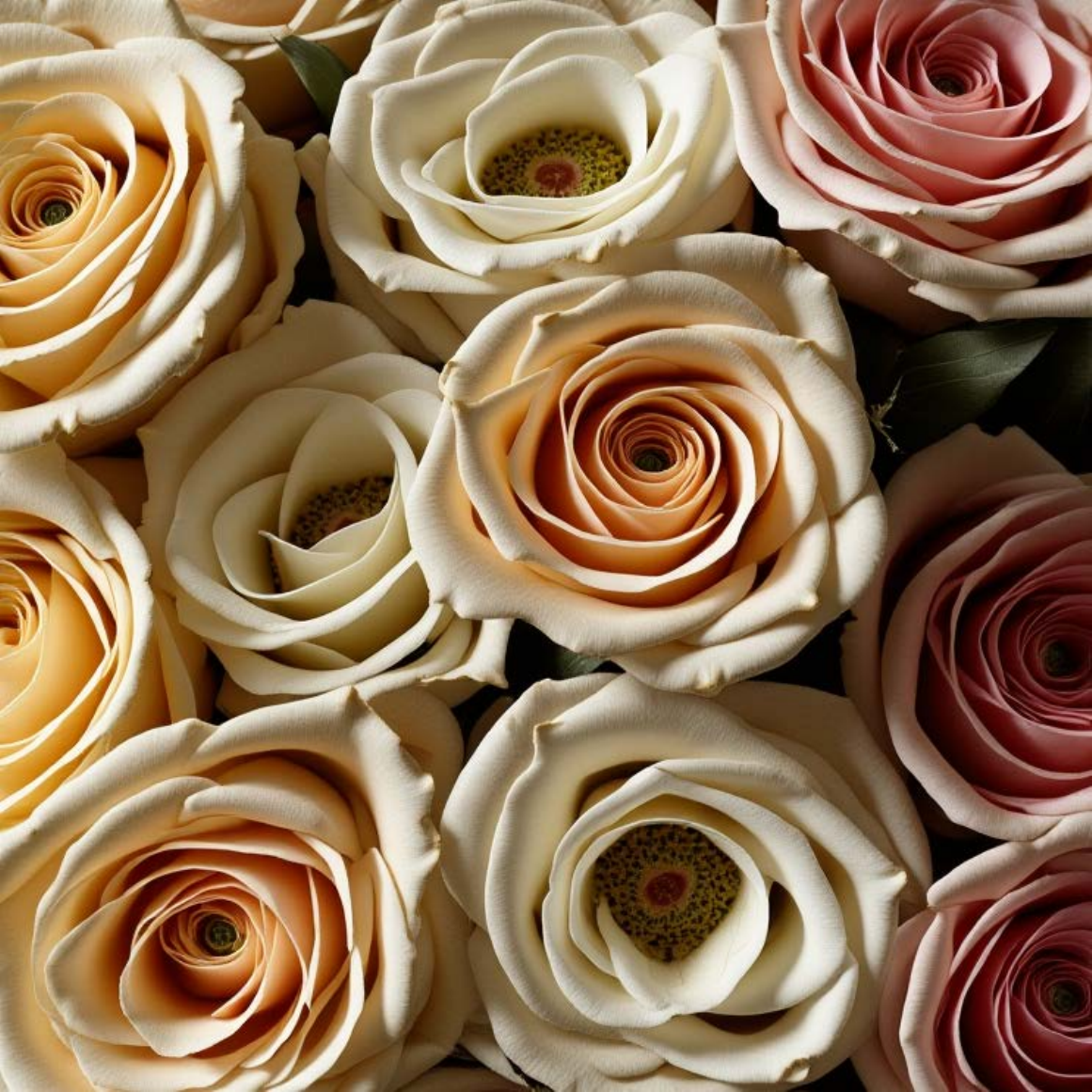} &
    \includegraphics[width=\linewidth]{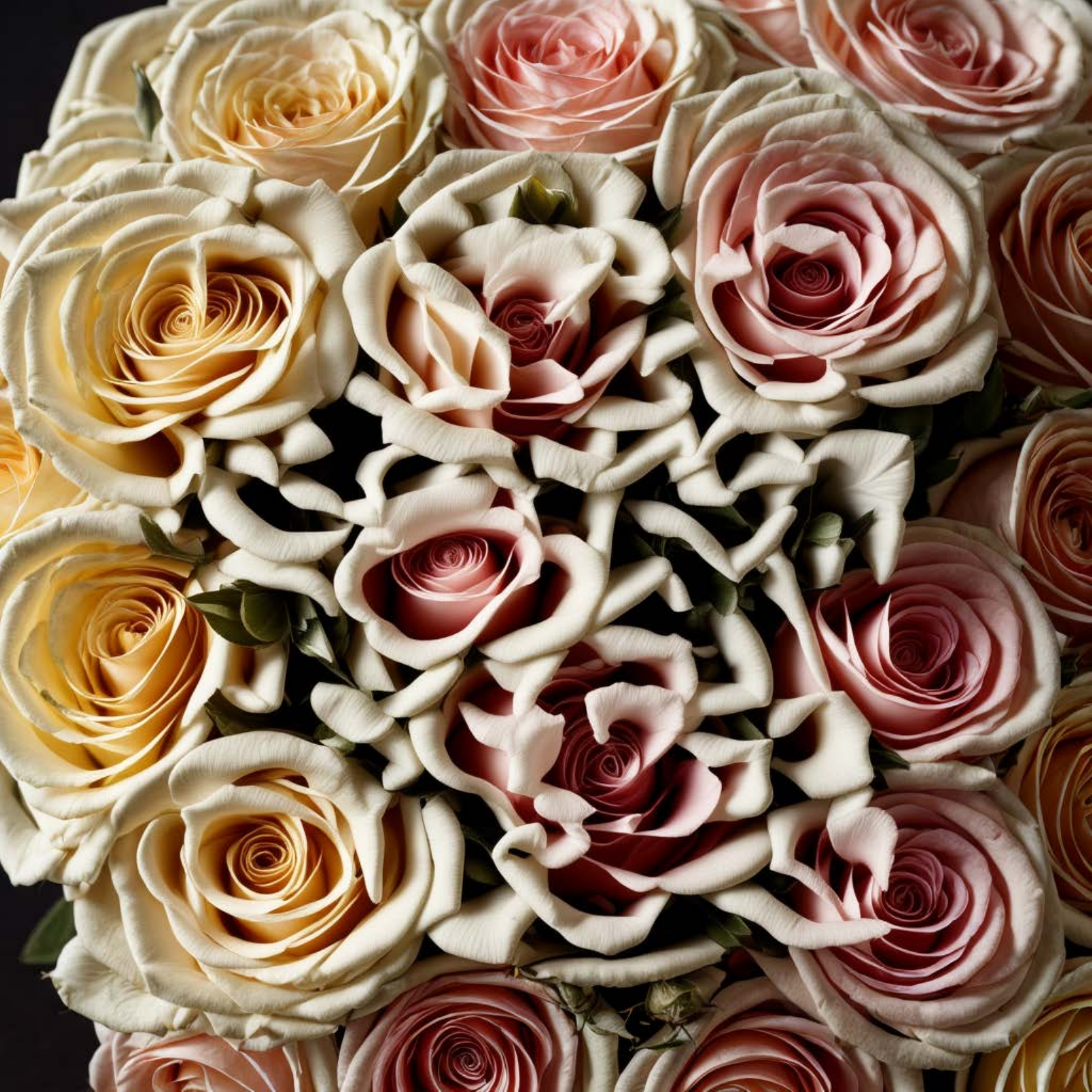} &
    \includegraphics[width=\linewidth]{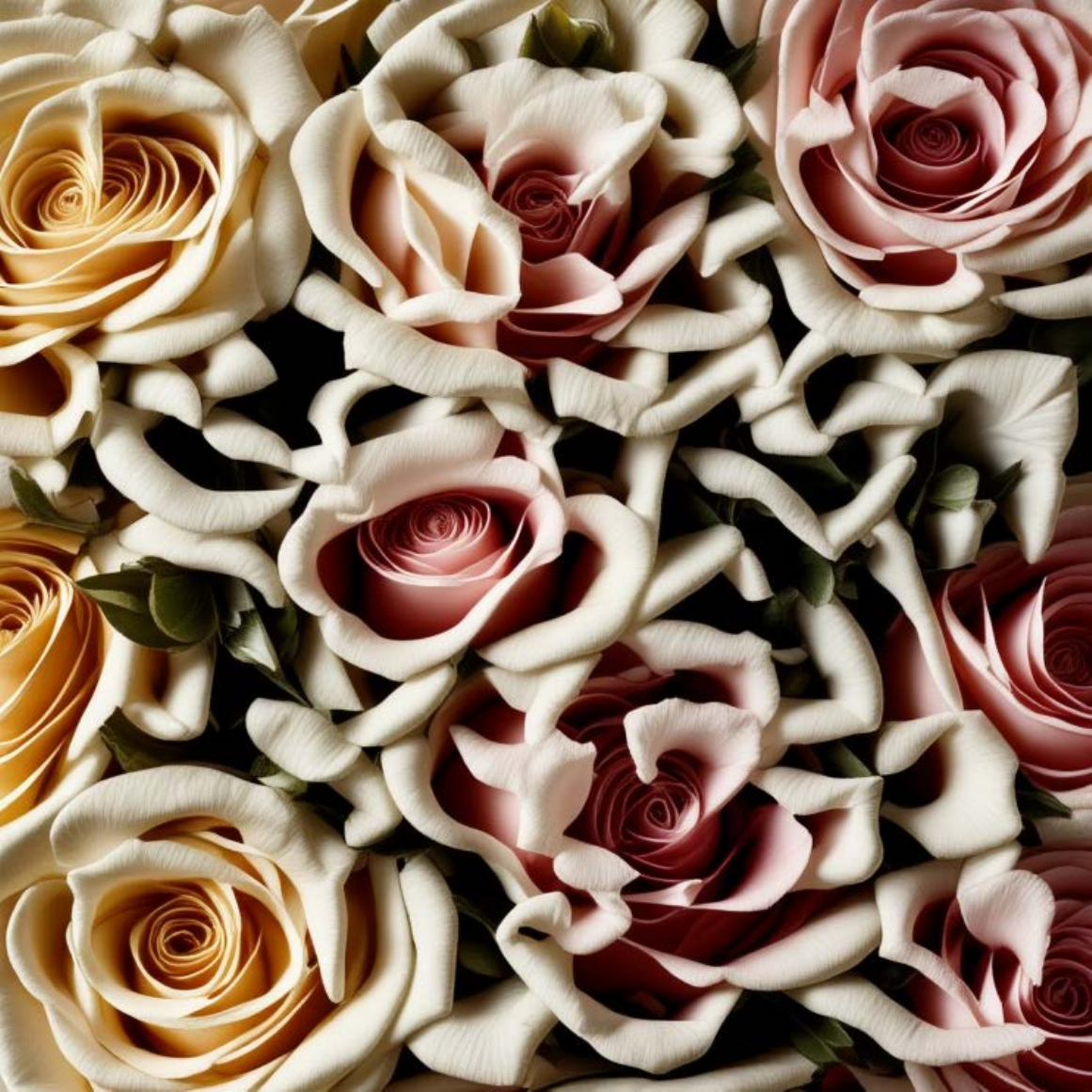} \\
    
    \includegraphics[width=\linewidth]{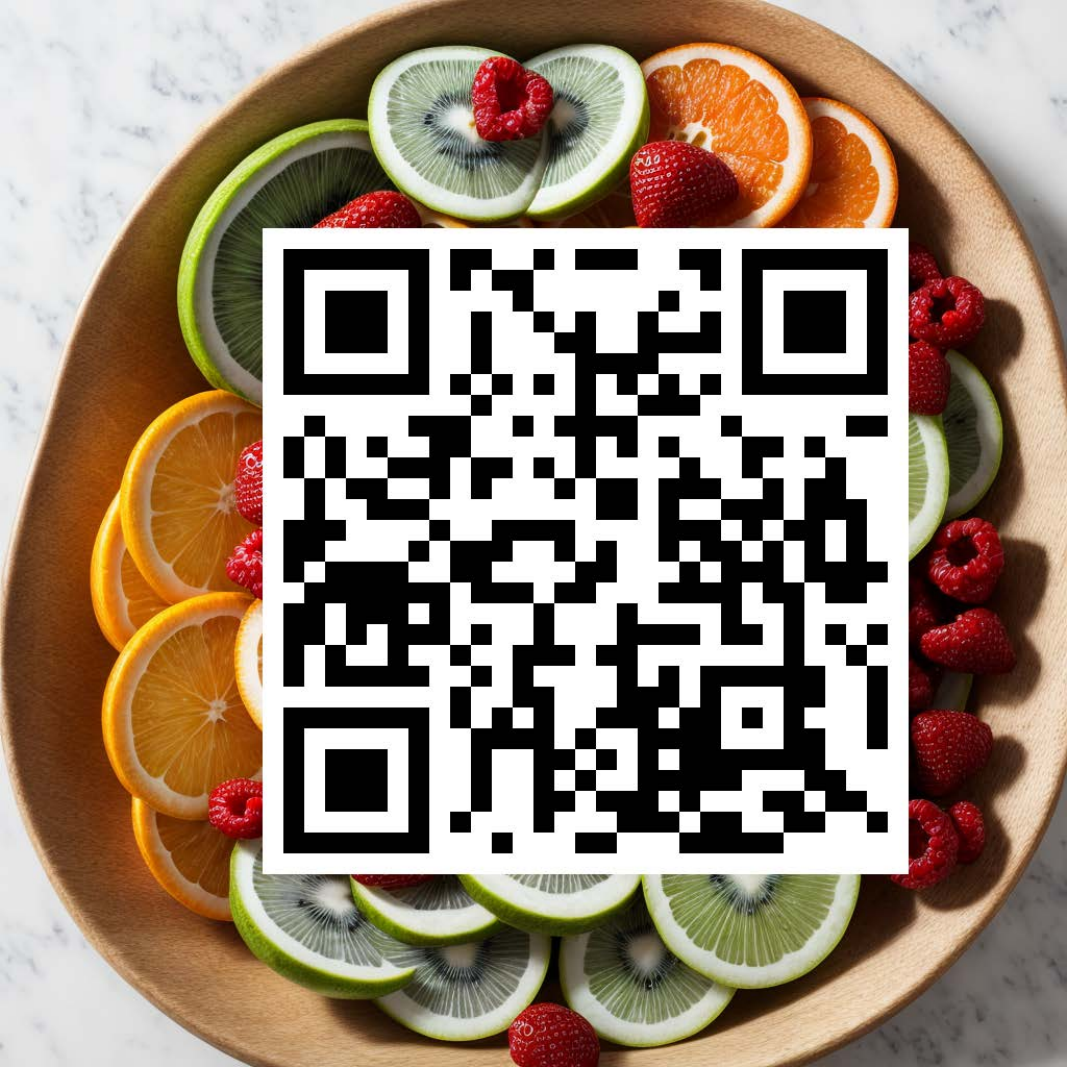} &
    \includegraphics[width=\linewidth]{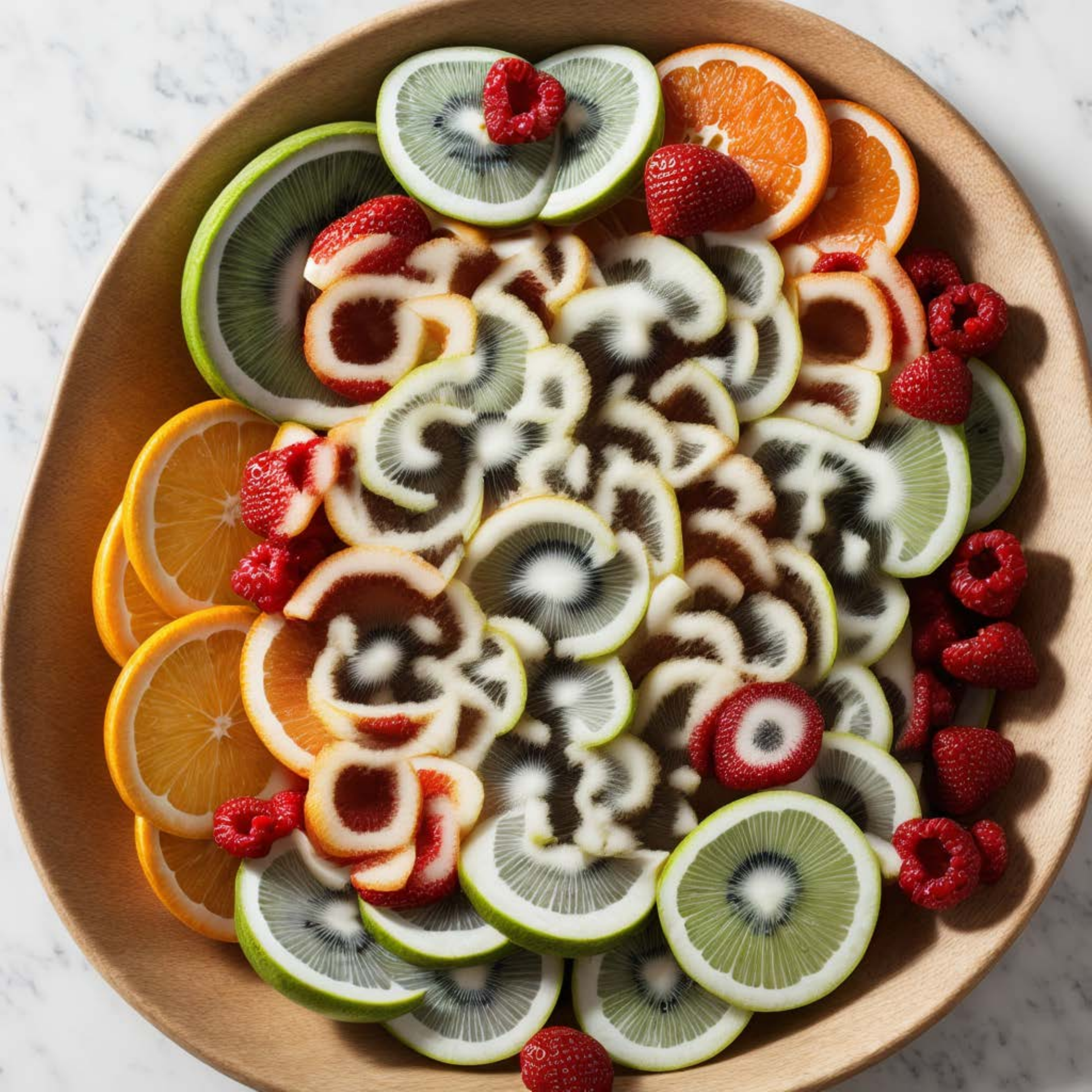} &
    \includegraphics[width=\linewidth]{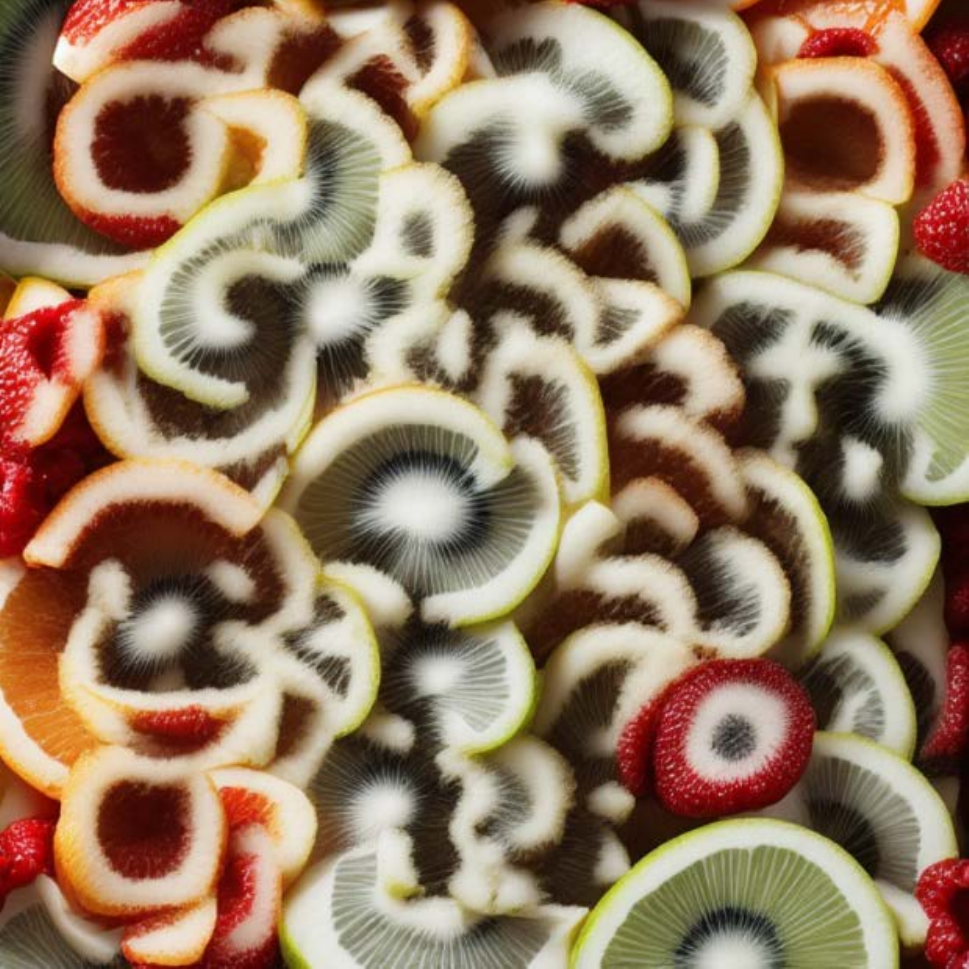} &
    \includegraphics[width=\linewidth]{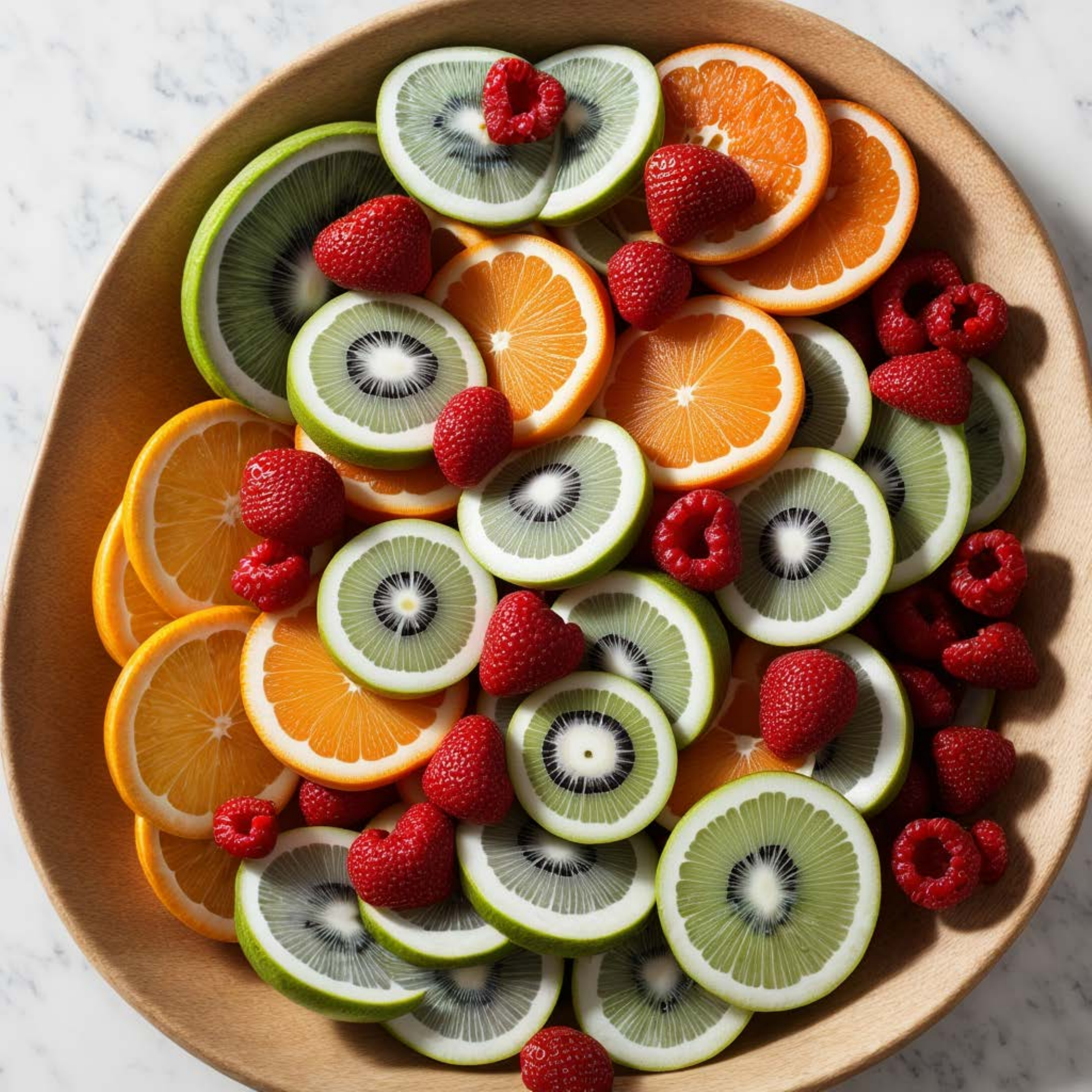} &
    \includegraphics[width=\linewidth]{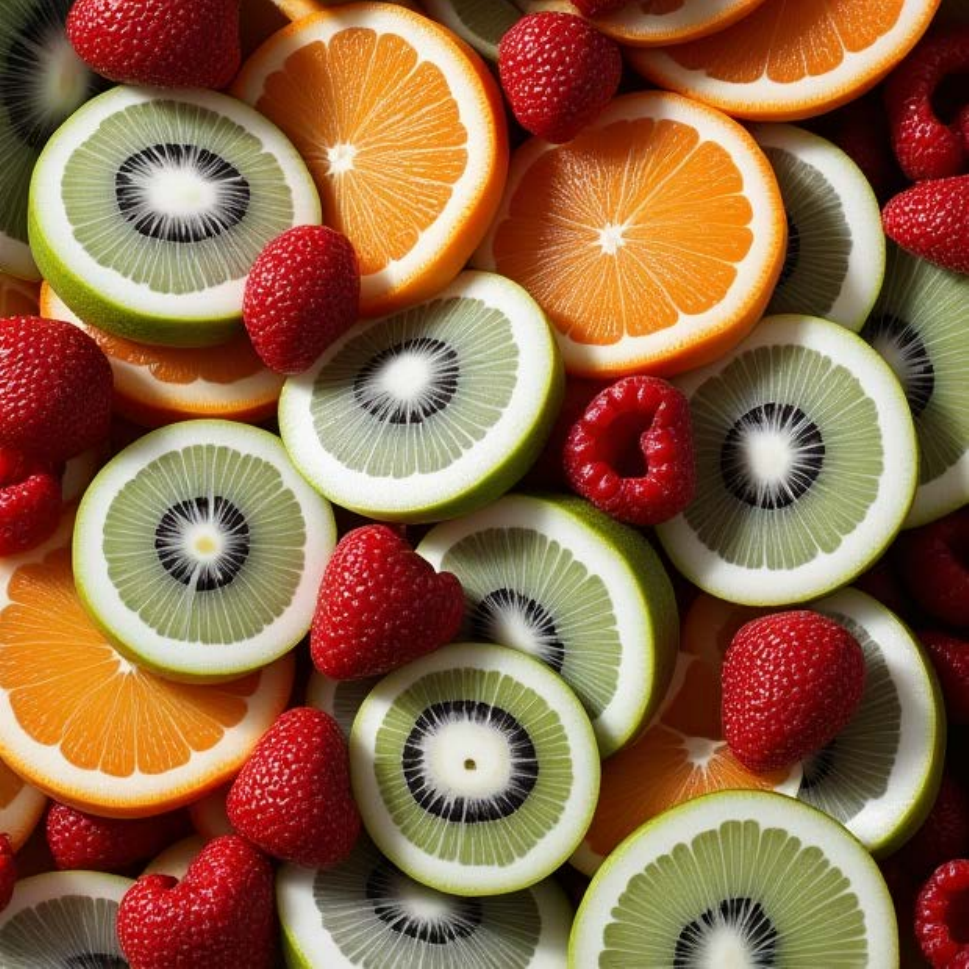} &
    \includegraphics[width=\linewidth]{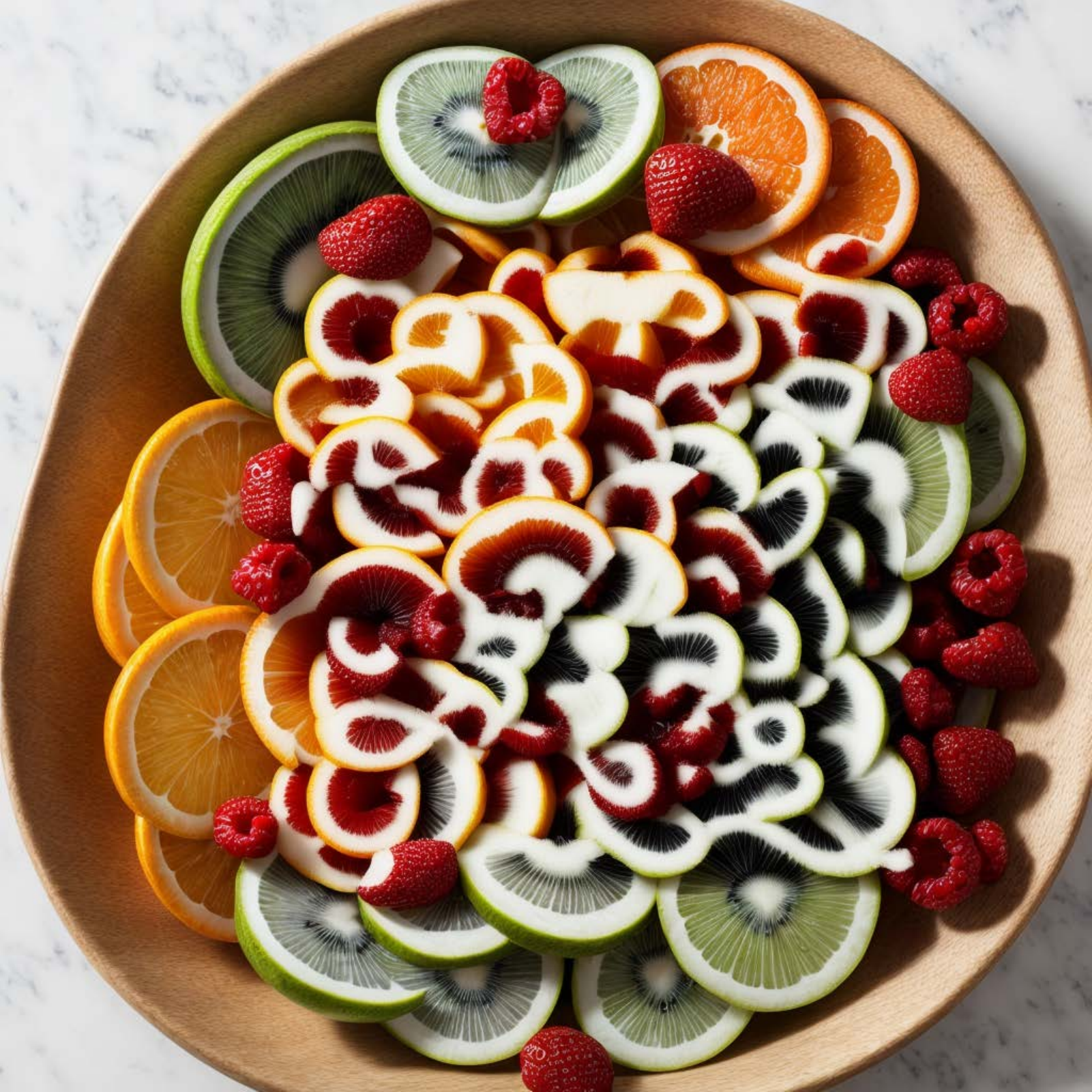} &
    \includegraphics[width=\linewidth]{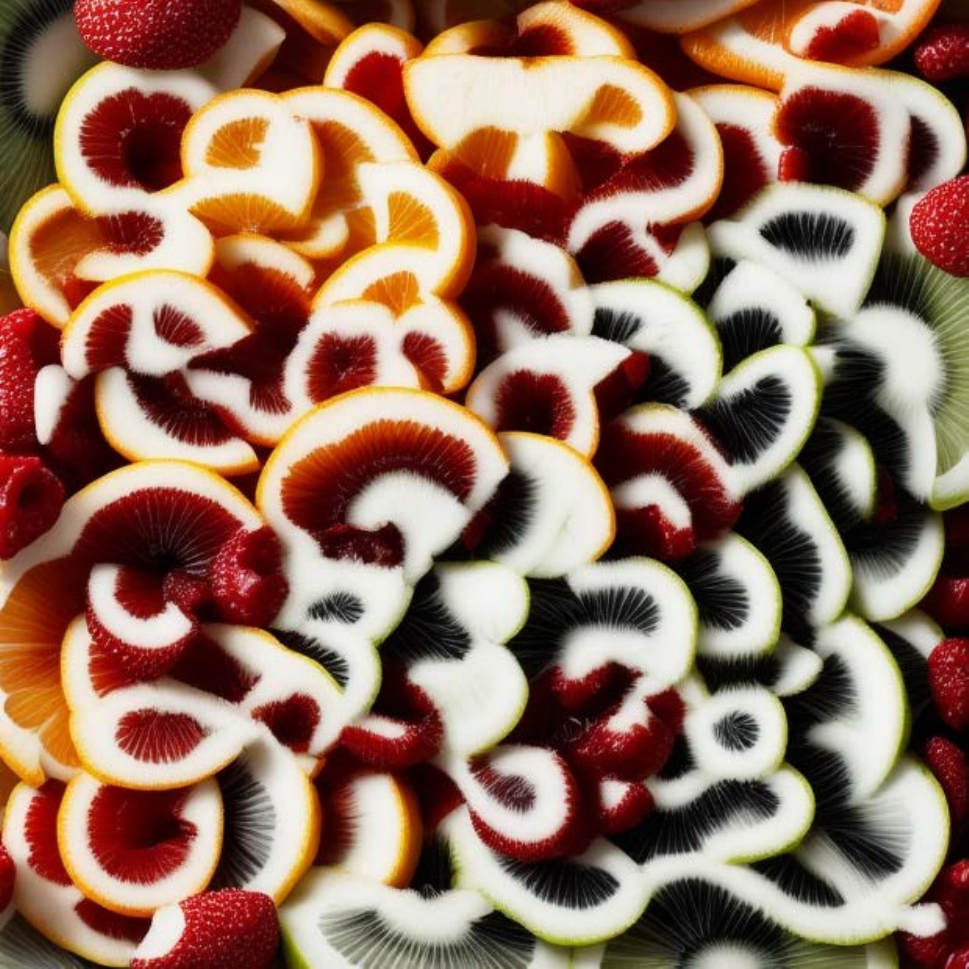} \\

    \includegraphics[width=\linewidth]{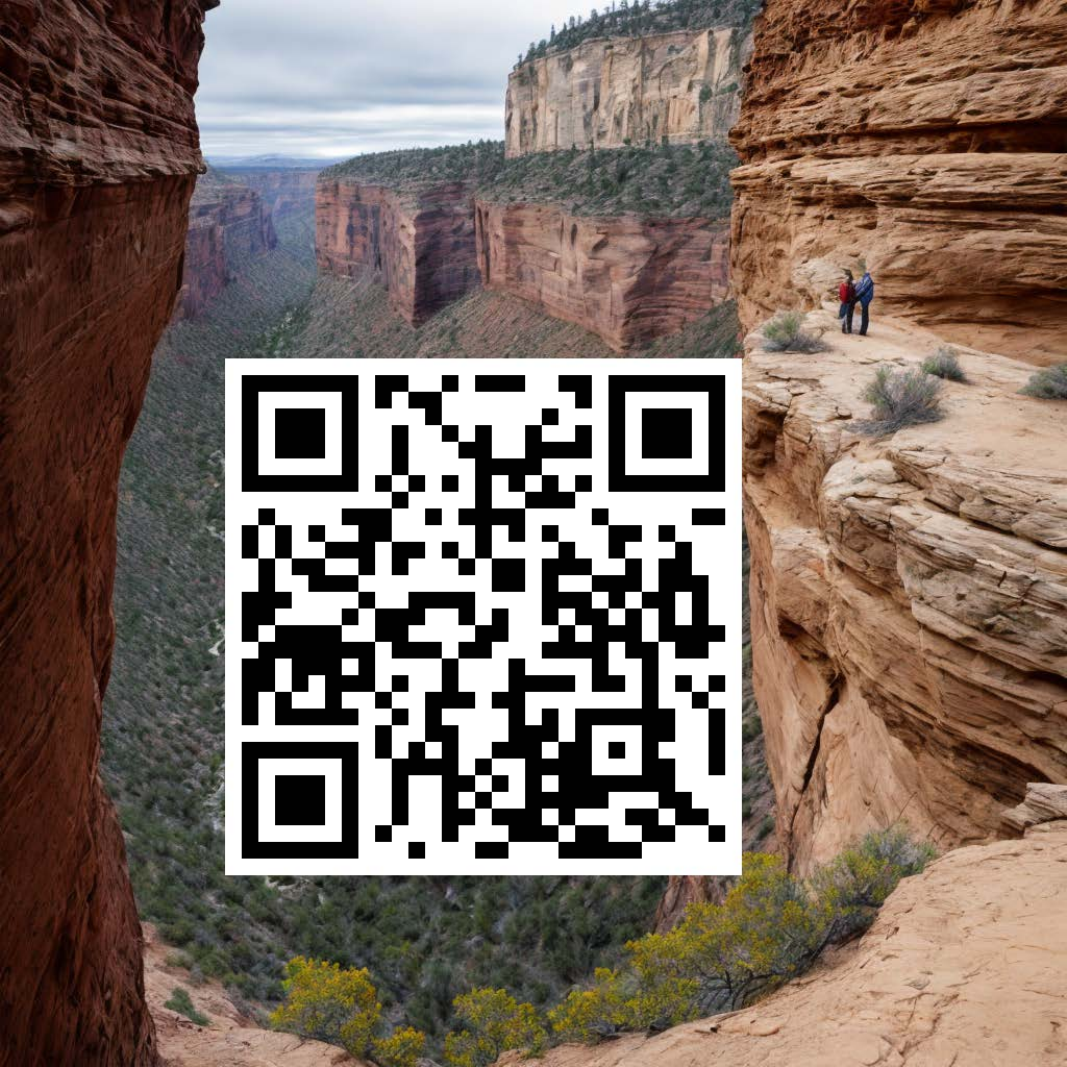} &
    \includegraphics[width=\linewidth]{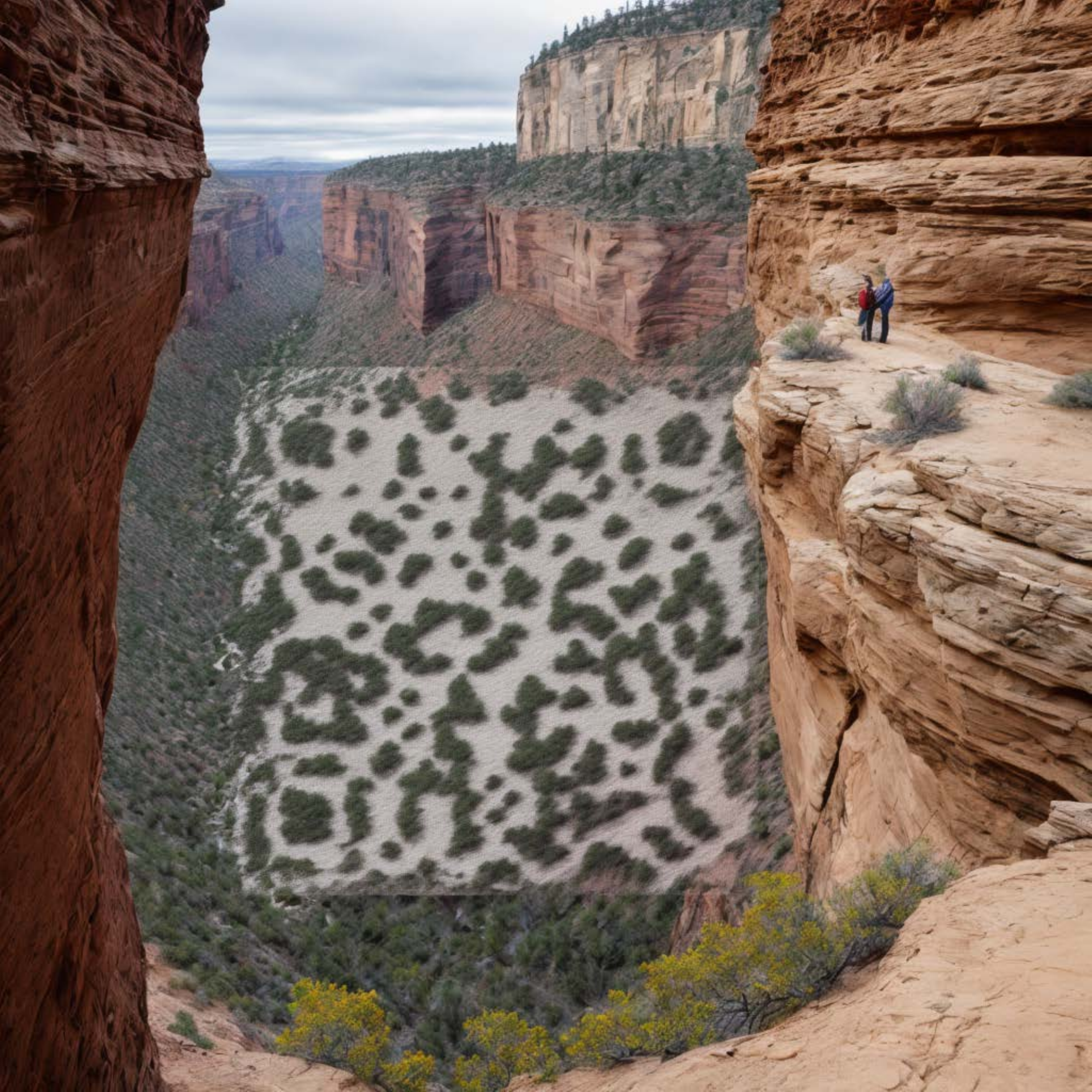} &
    \includegraphics[width=\linewidth]{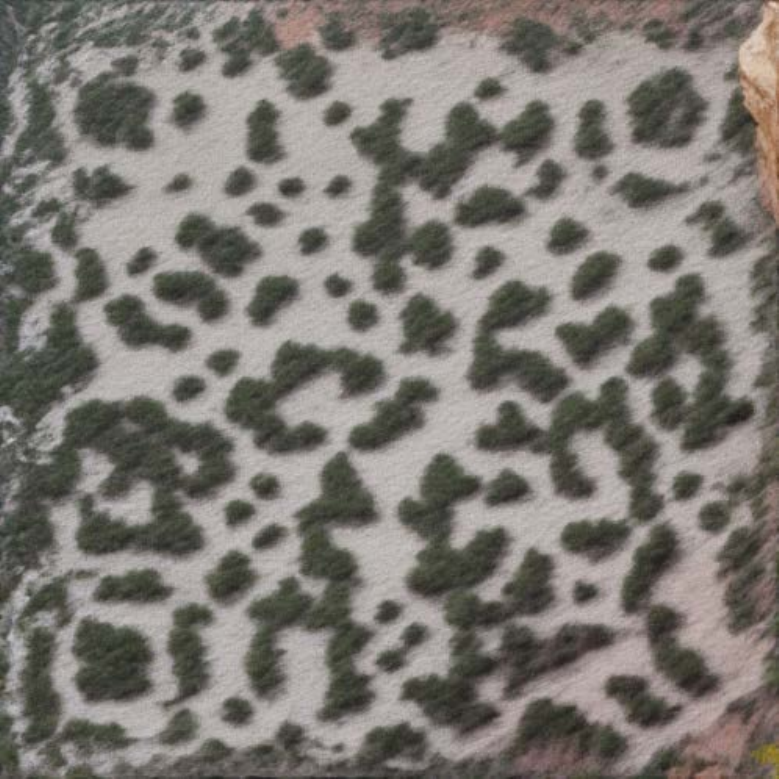} &
    \includegraphics[width=\linewidth]{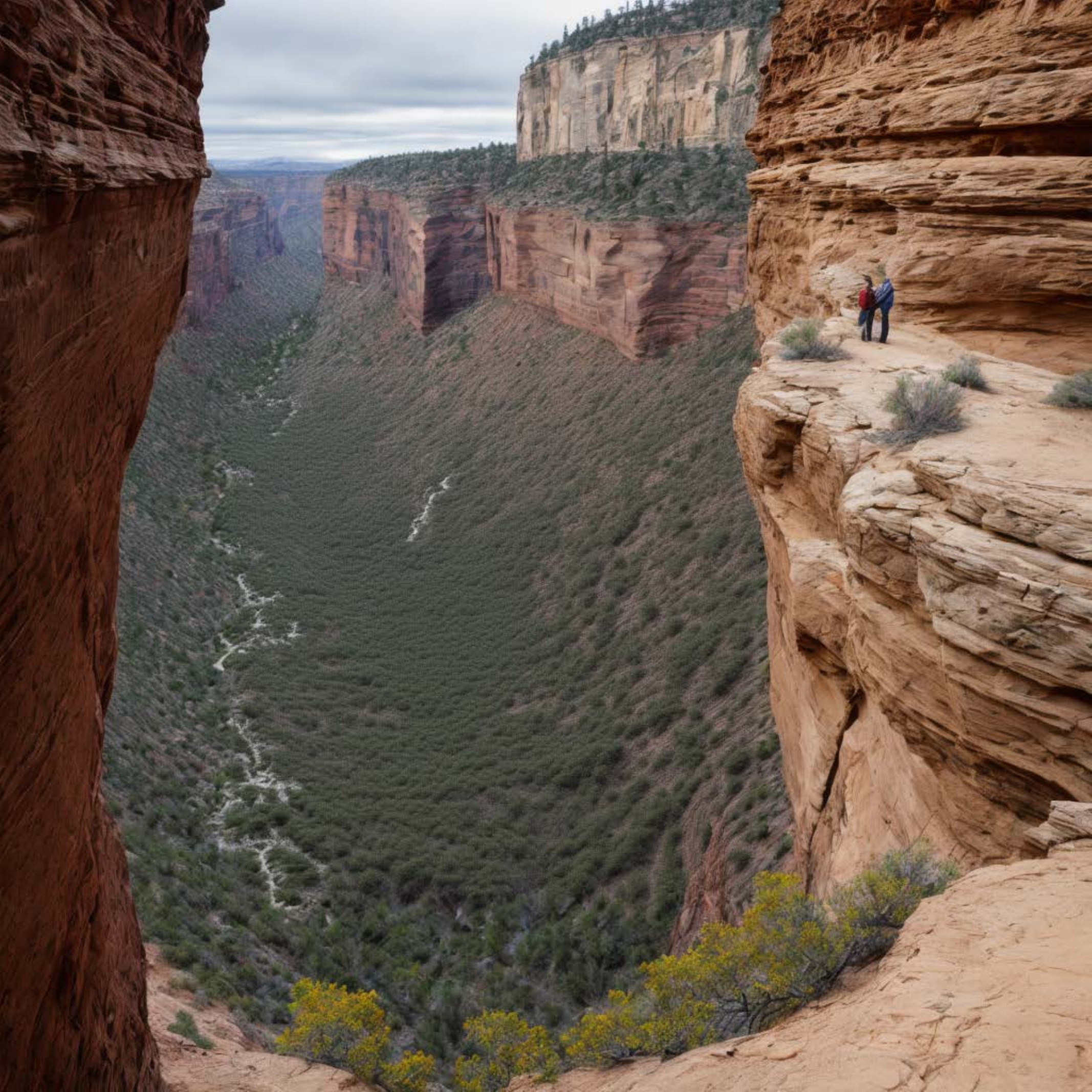} &
    \includegraphics[width=\linewidth]{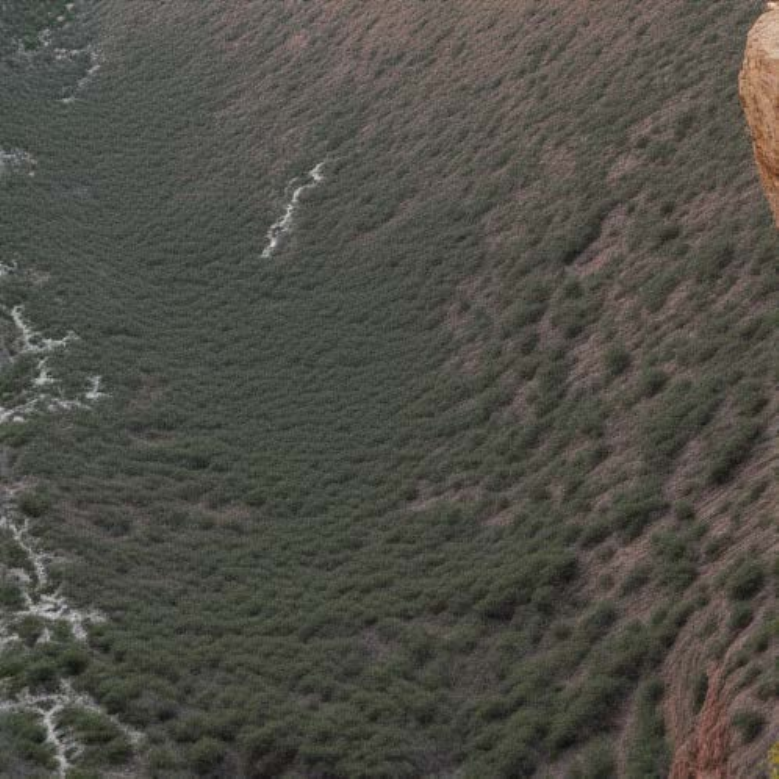} &
    \includegraphics[width=\linewidth]{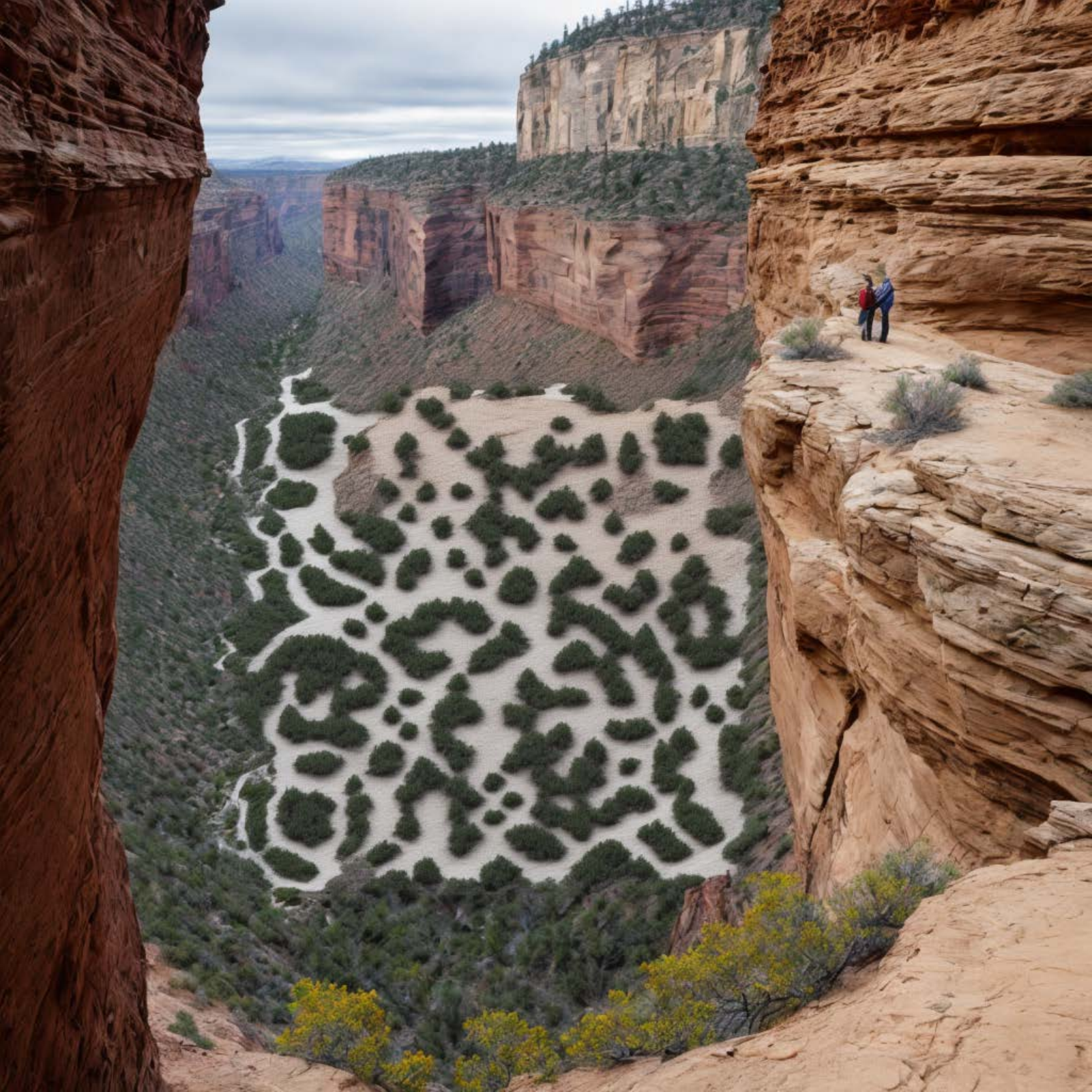} &
    \includegraphics[width=\linewidth]{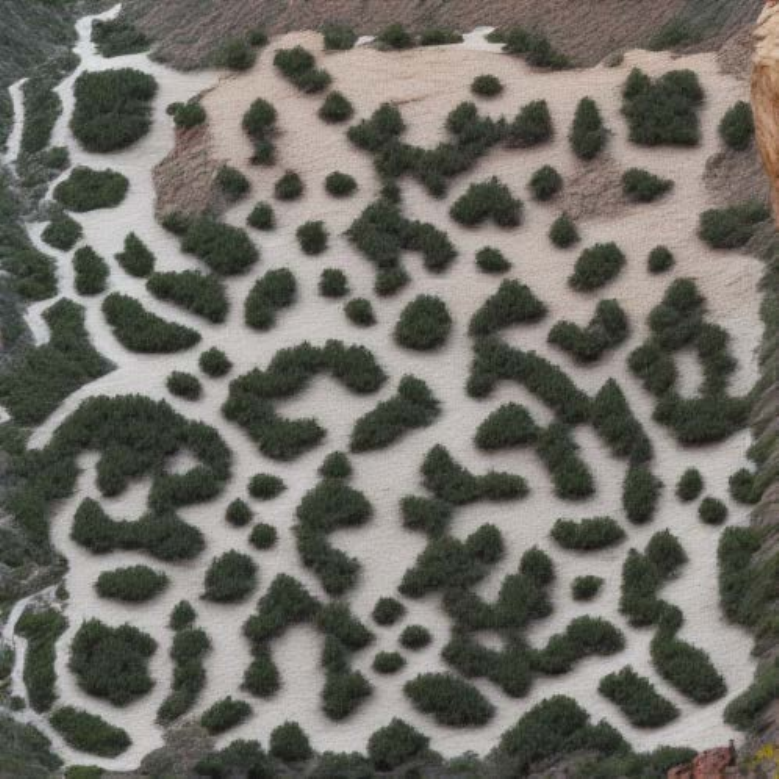} \\

    \bottomrule
  \end{tabularx}
  \caption{Additional ablation results on two-stage training.
    From left to right: the QR-overlaid input, results w/o Stage 1, results w/o Stage 2, and our full two-stage model. 
    For each setting, we show the fused output and a zoom-in of the QR region.
    }
  \label{fig:extra-two-stage-ablation}
\end{figure*}

\paragraph{Impact of Two-Stage Training.}
Additional qualitative results are shown in Figure~\ref{fig:extra-two-stage-ablation}. 
Without Stage~1, the model often matches local colors but relies on repetitive textures to form the QR pattern. 
Without Stage~2, it can repaint the QR region with plausible content but fails to form a valid QR pattern. 
Our full two-stage training achieves more coherent and scannable results.

\begin{figure*}[t]
  \centering
  \setlength{\tabcolsep}{0.5pt}
  \renewcommand{\arraystretch}{0.5}
  \begin{tabularx}{0.8\textwidth}{@{}*{7}{>{\centering\arraybackslash}X}@{}}
    \toprule
    \multirow{2}{*}{\small Input} &
    \multicolumn{2}{c}{\small w/o $\mathcal{L}_{\mathrm{qr}}$} &
    \multicolumn{2}{c}{\small Ungated $\mathcal{L}_{\mathrm{qr}}$} &
    \multicolumn{2}{c}{\small Gated $\mathcal{L}_{\mathrm{qr}}$} \\
    \cmidrule(lr){2-3}\cmidrule(lr){4-5}\cmidrule(lr){6-7}
    & \small Output & \small Zoom-in
    & \small Output & \small Zoom-in
    & \small Output & \small Zoom-in \\
    \midrule
    
    \includegraphics[width=\linewidth]{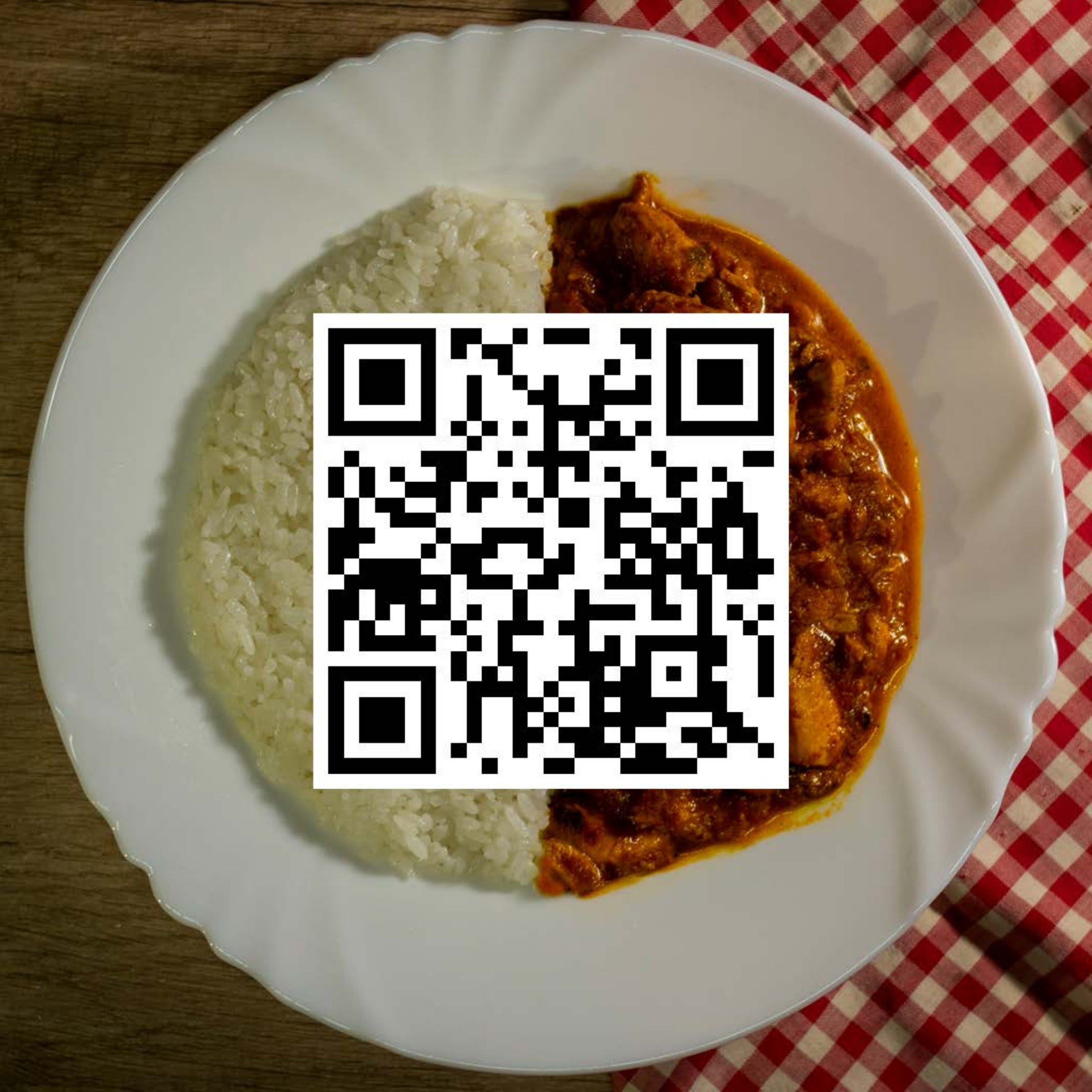} &
    \includegraphics[width=\linewidth]{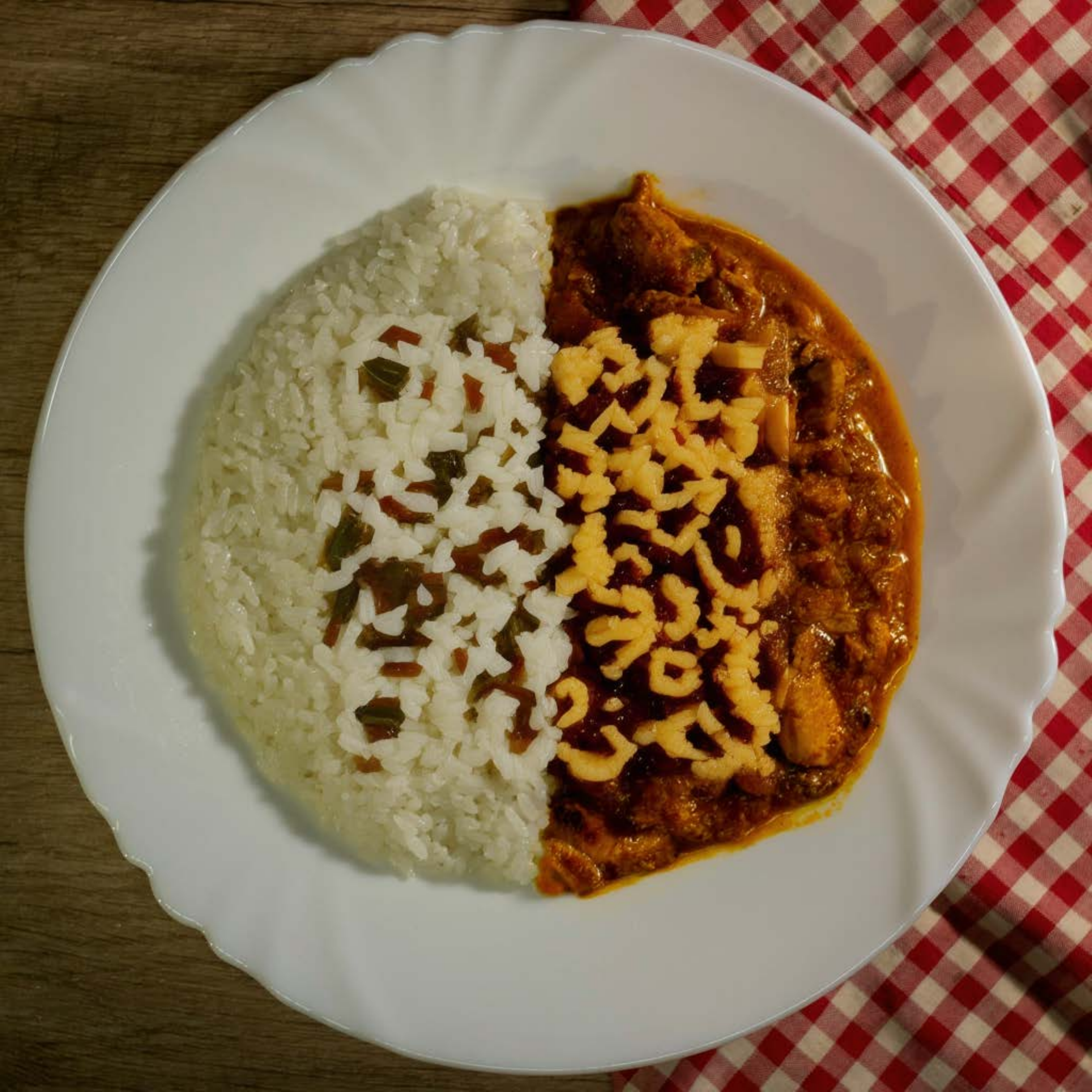} &
    \includegraphics[width=\linewidth]{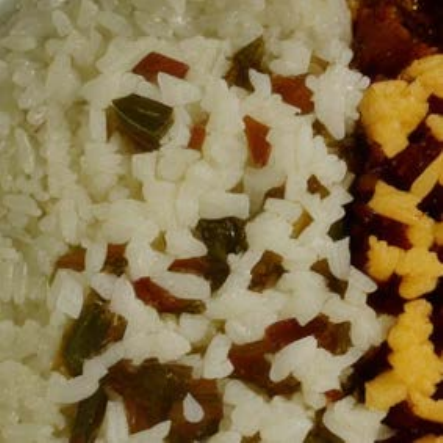} &
    \includegraphics[width=\linewidth]{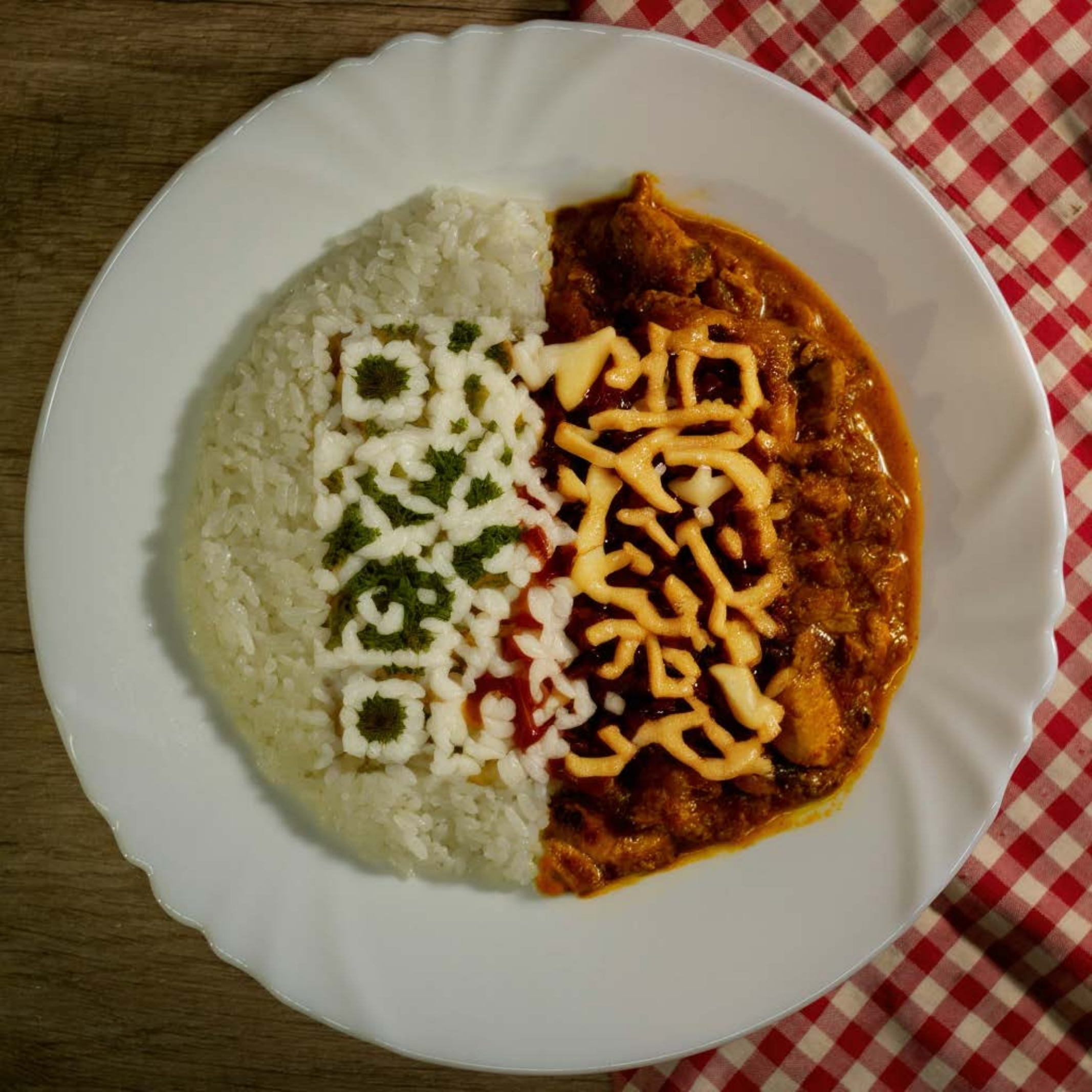} &
    \includegraphics[width=\linewidth]{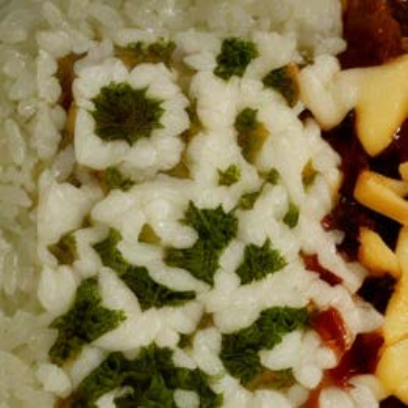} &
    \includegraphics[width=\linewidth]{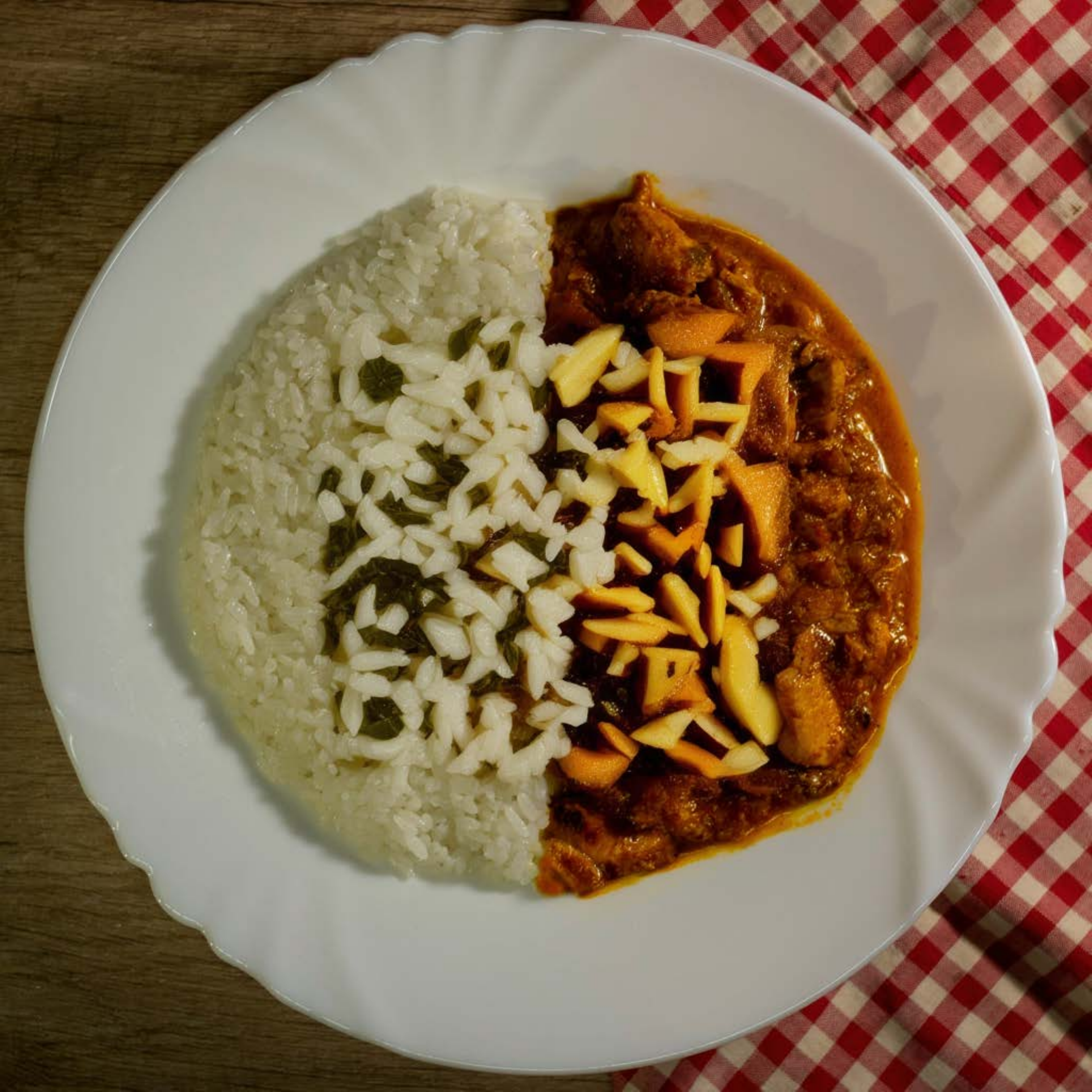} &
    \includegraphics[width=\linewidth]{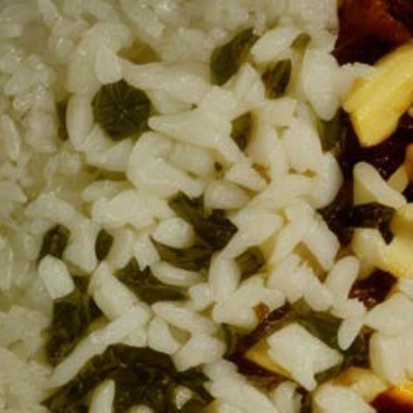} \\
    
    \includegraphics[width=\linewidth]{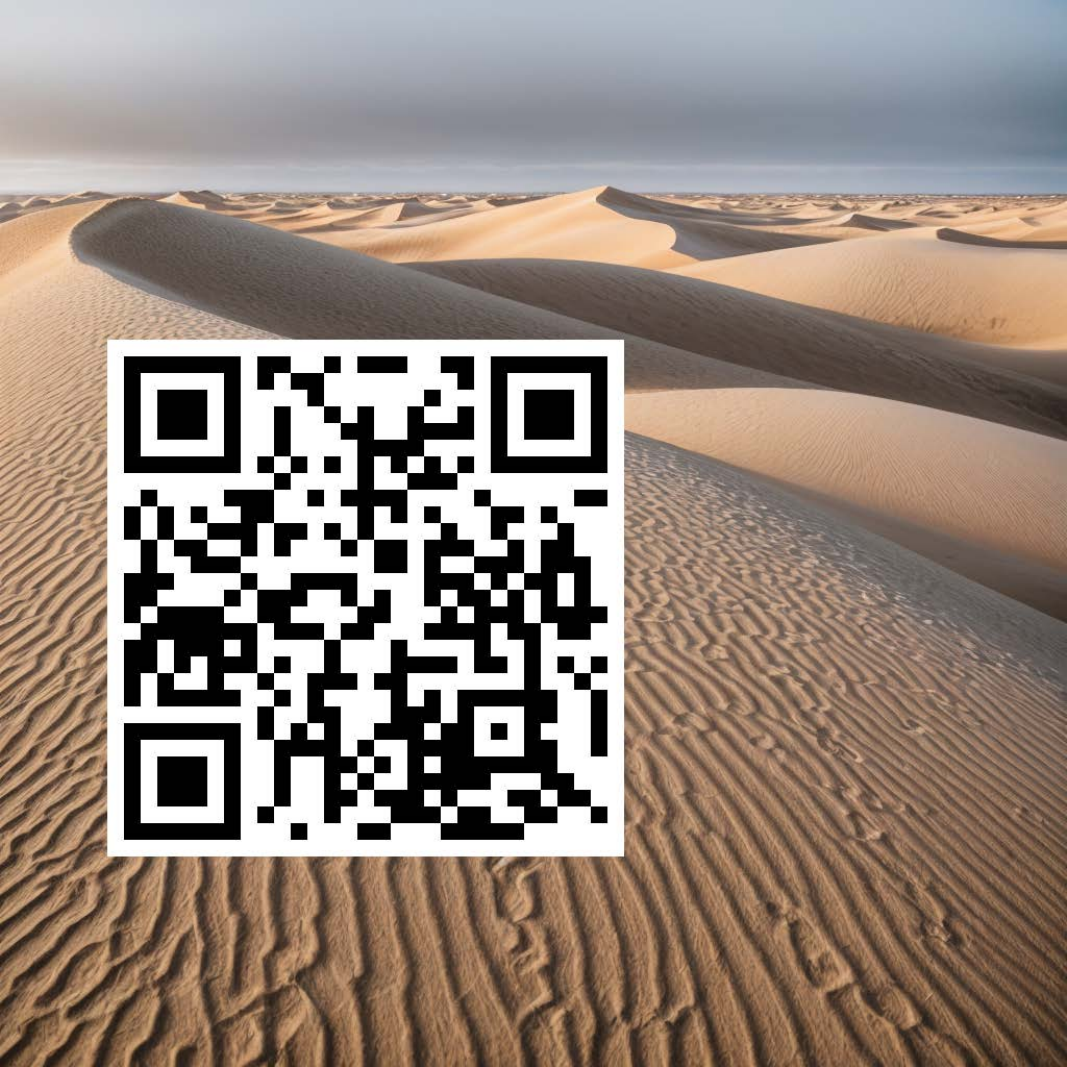} &
    \includegraphics[width=\linewidth]{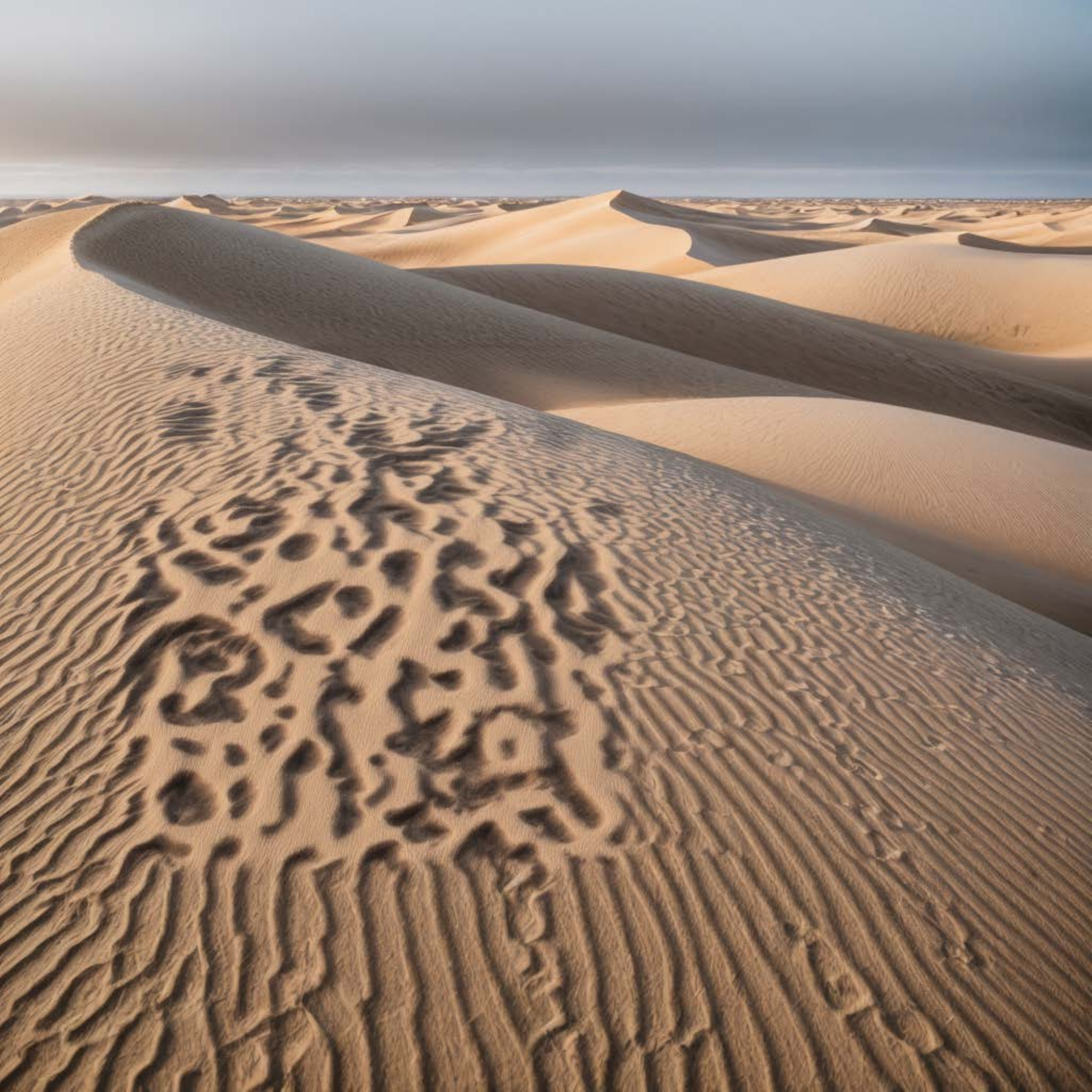} &
    \includegraphics[width=\linewidth]{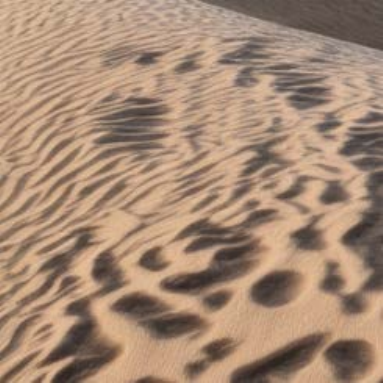} &
    \includegraphics[width=\linewidth]{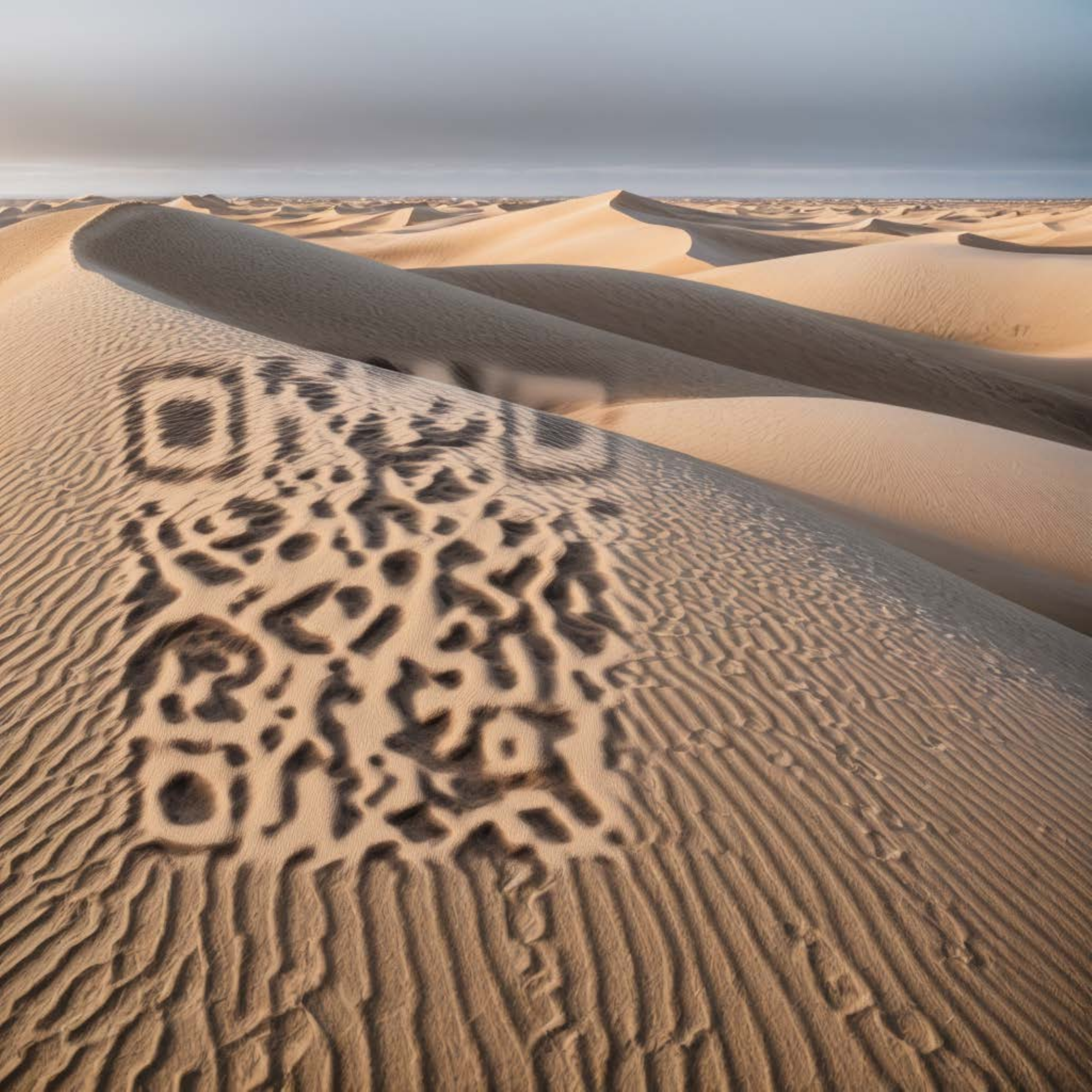} &
    \includegraphics[width=\linewidth]{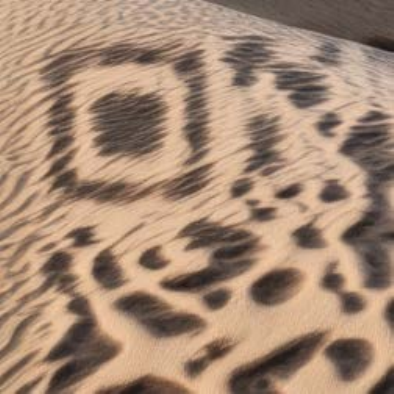} &
    \includegraphics[width=\linewidth]{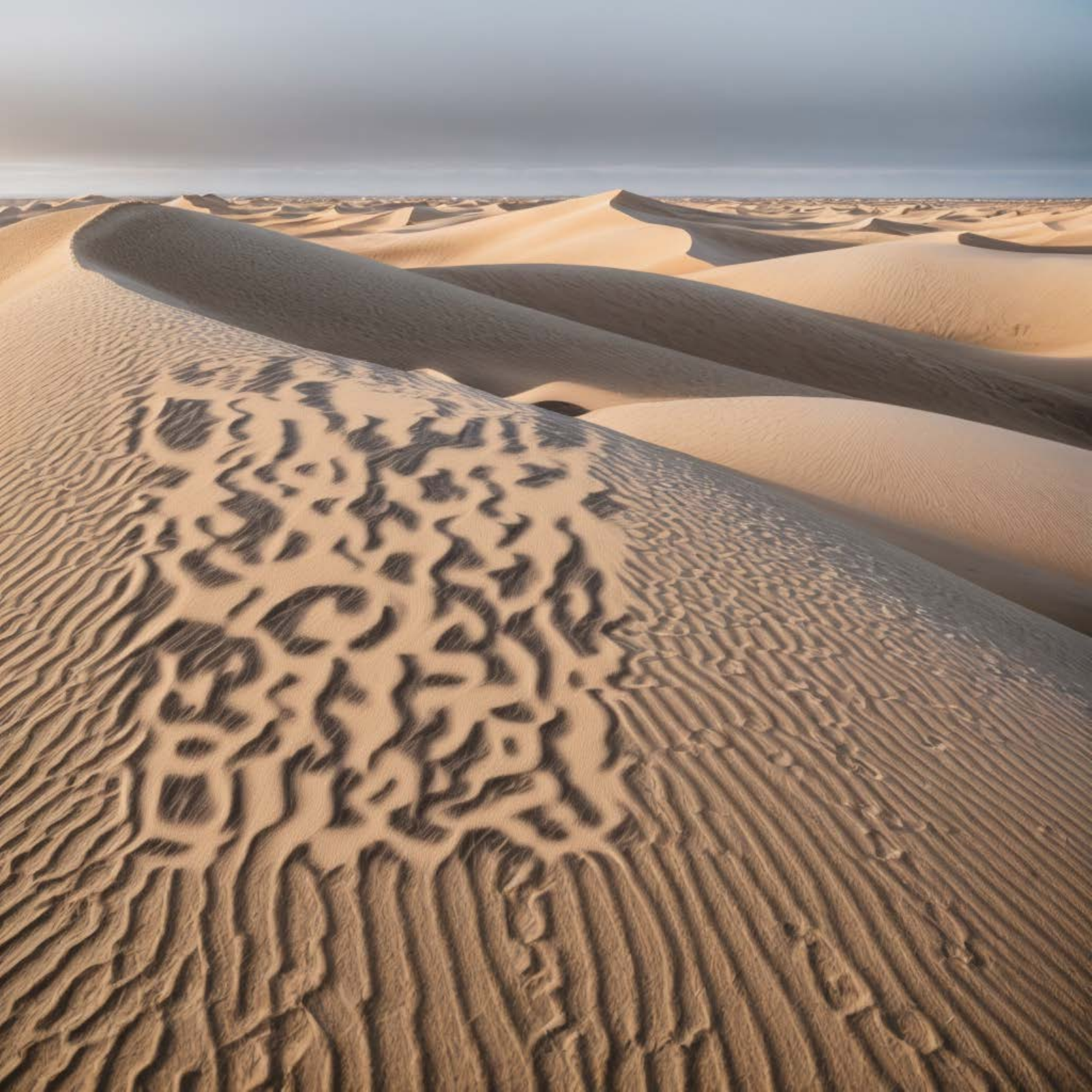} &
    \includegraphics[width=\linewidth]{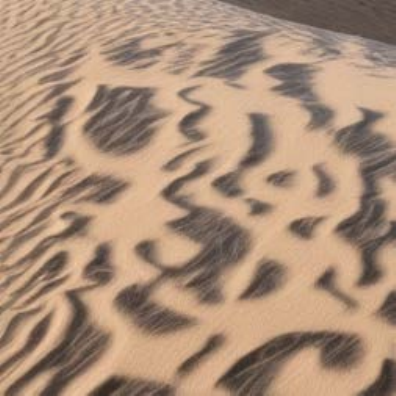} \\
    
    \includegraphics[width=\linewidth]{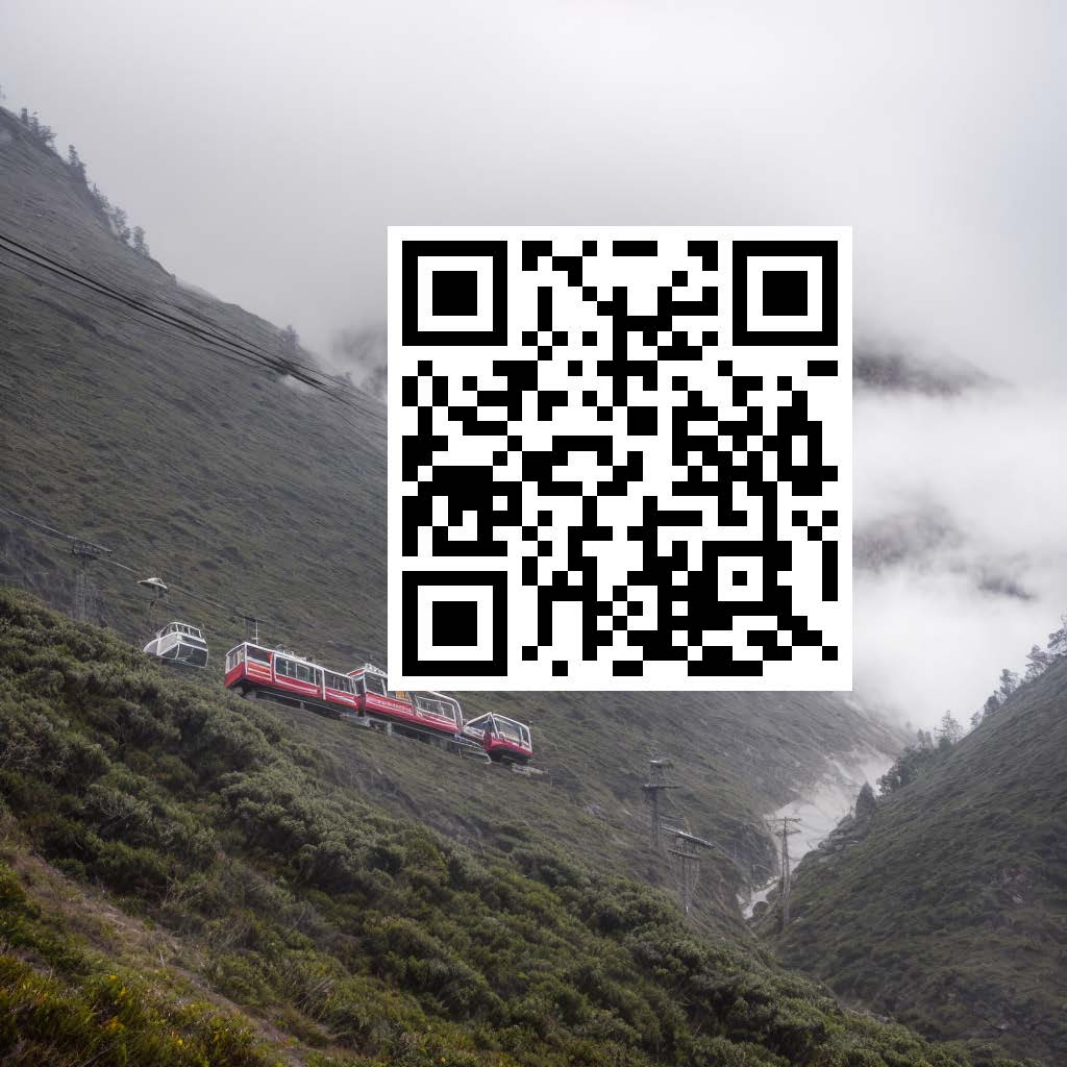} &
    \includegraphics[width=\linewidth]{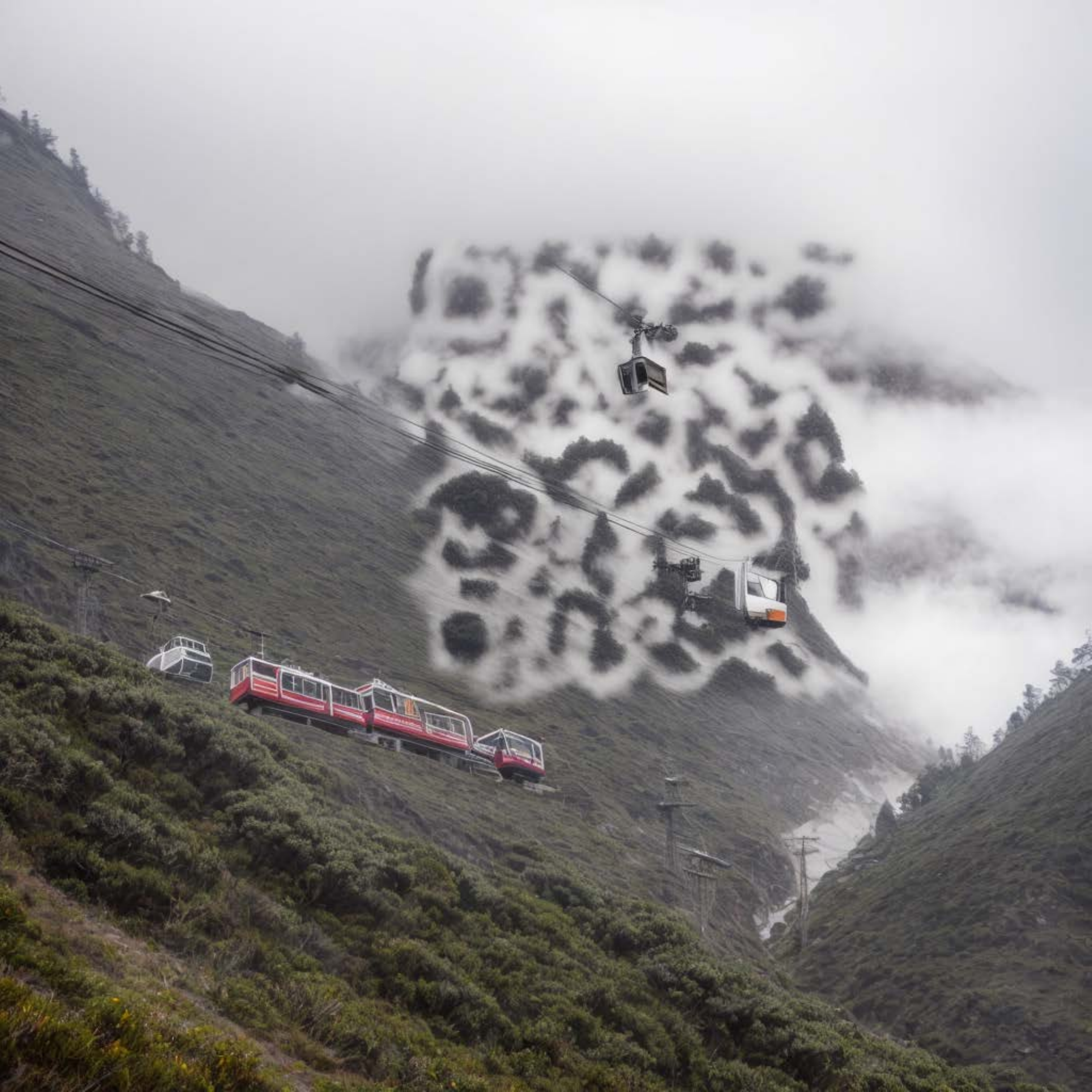} &
    \includegraphics[width=\linewidth]{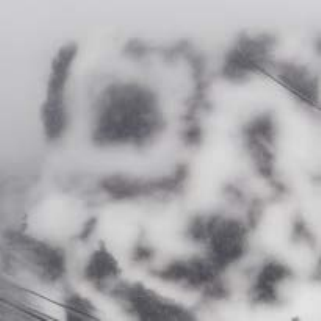} &
    \includegraphics[width=\linewidth]{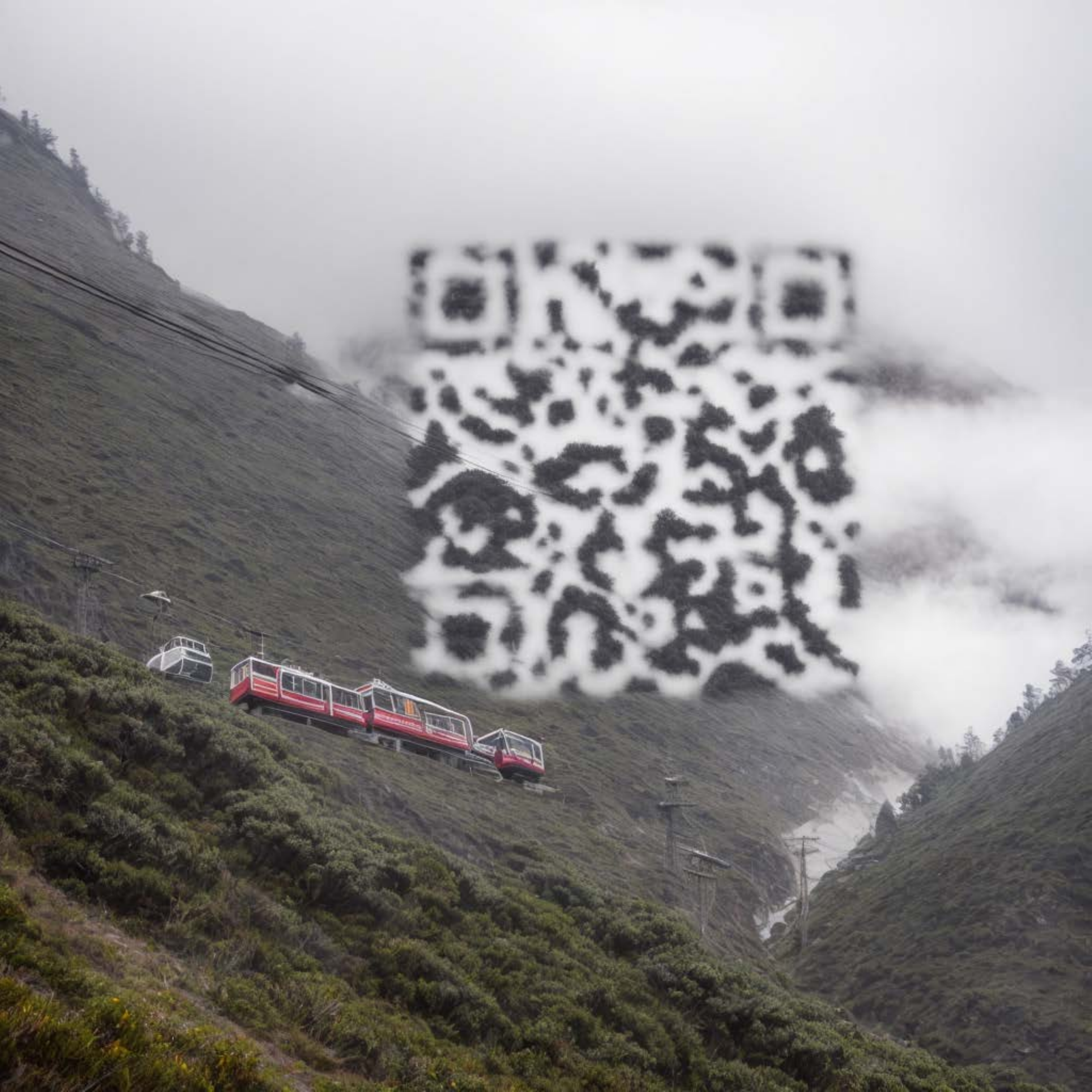} &
    \includegraphics[width=\linewidth]{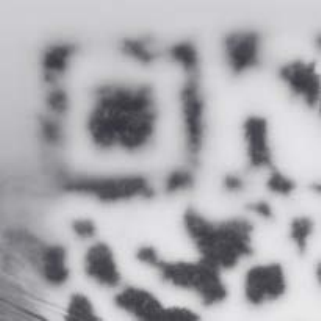} &
    \includegraphics[width=\linewidth]{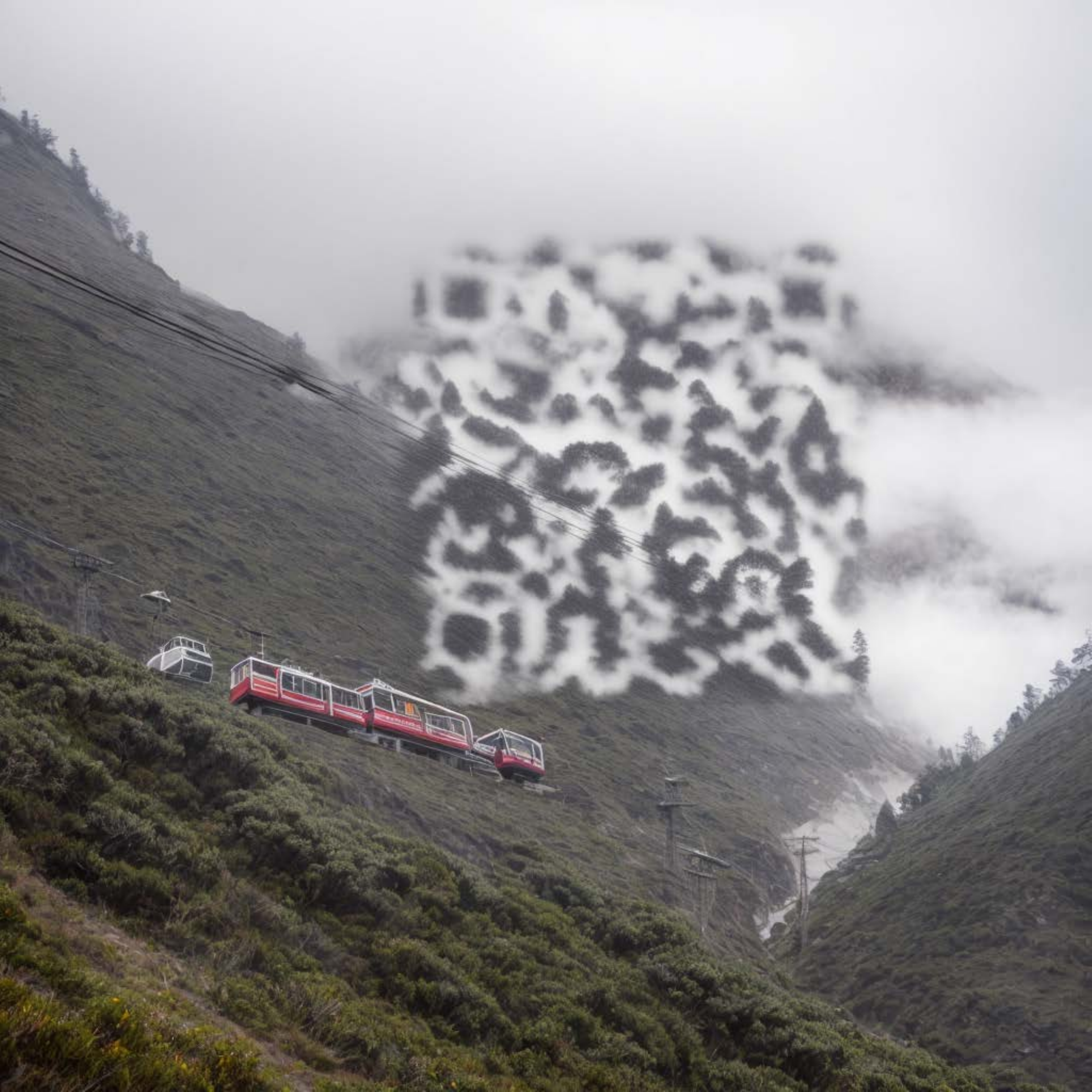} &
    \includegraphics[width=\linewidth]{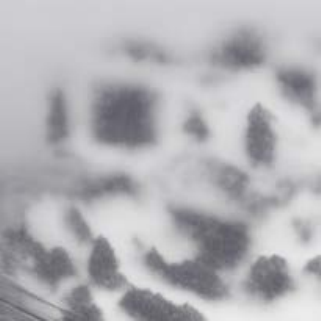} \\

    \includegraphics[width=\linewidth]{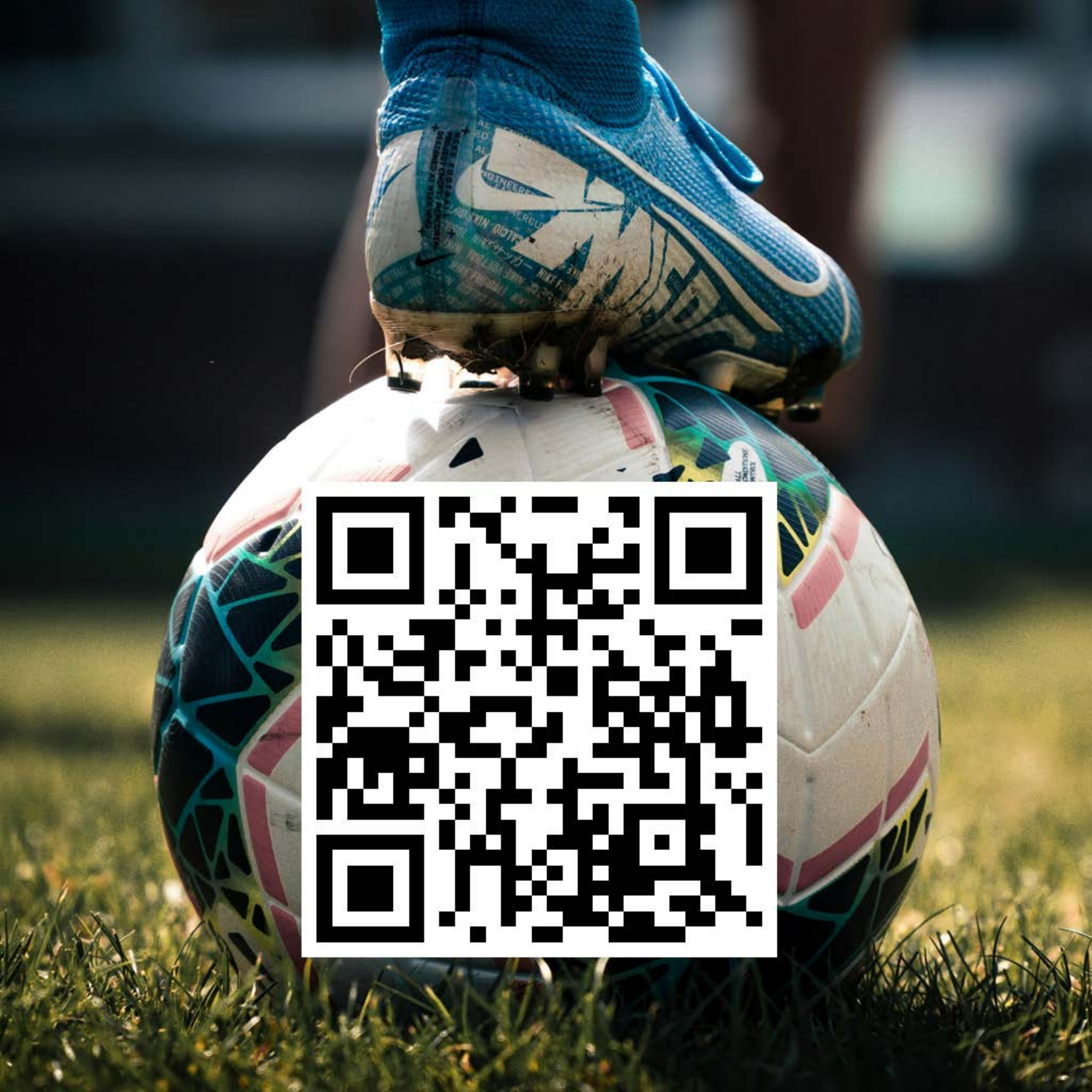} &
    \includegraphics[width=\linewidth]{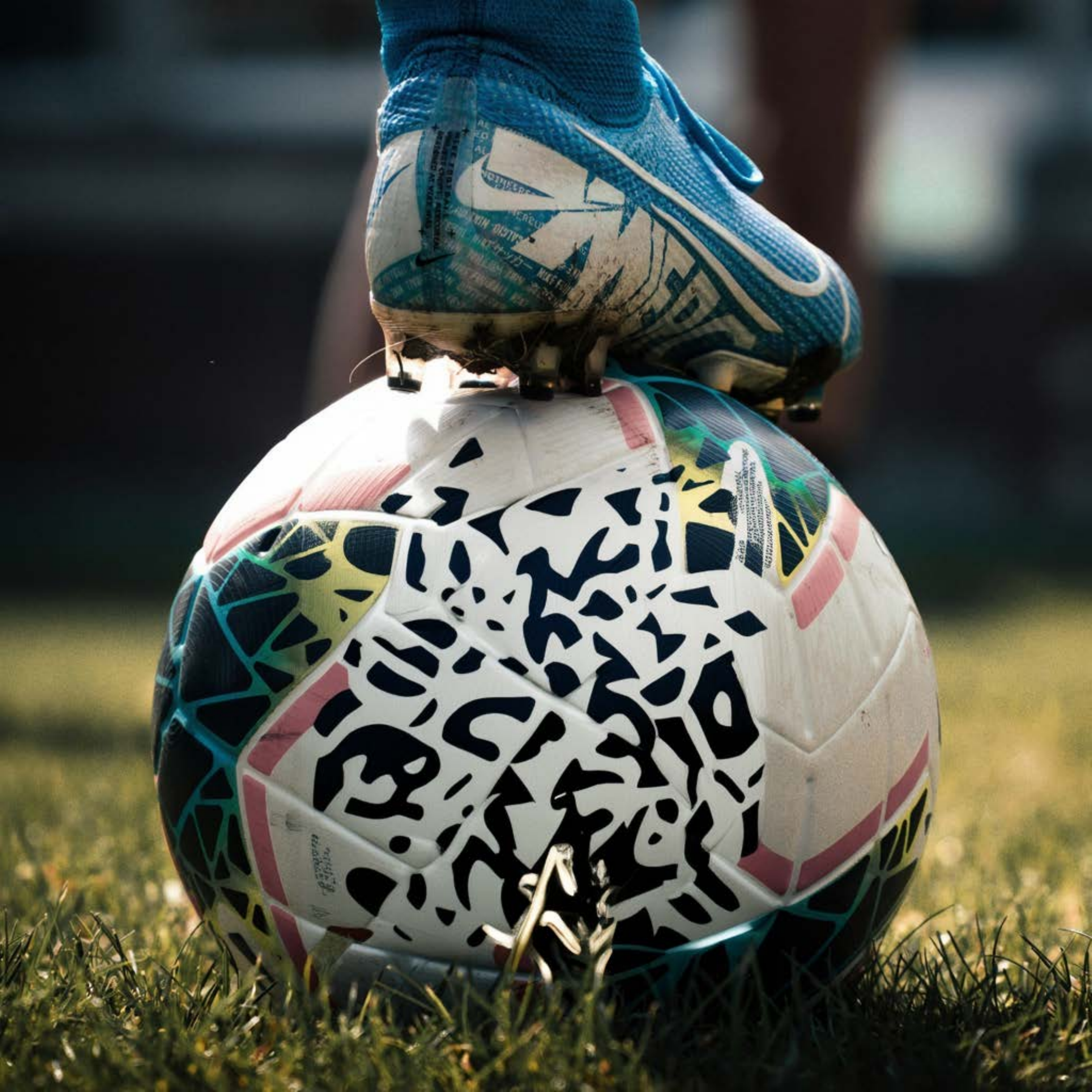} &
    \includegraphics[width=\linewidth]{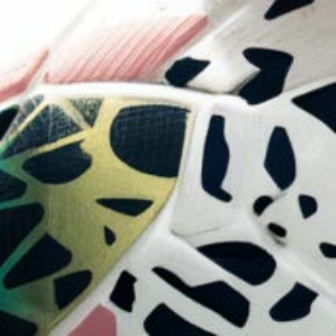} &
    \includegraphics[width=\linewidth]{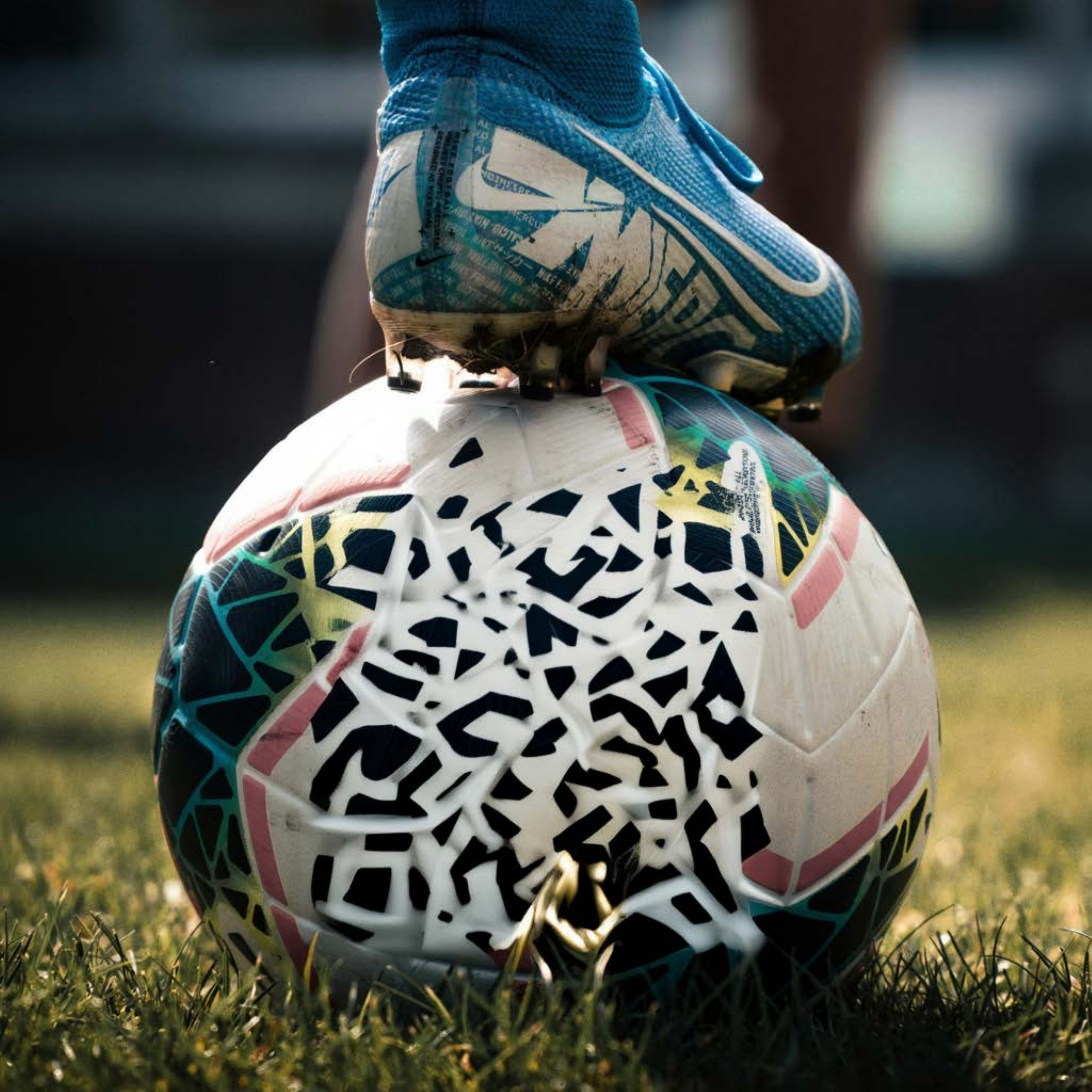} &
    \includegraphics[width=\linewidth]{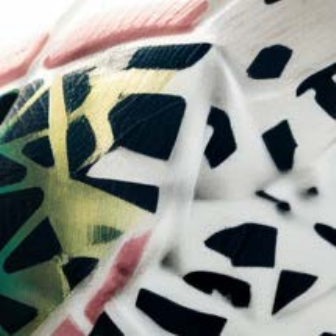} &
    \includegraphics[width=\linewidth]{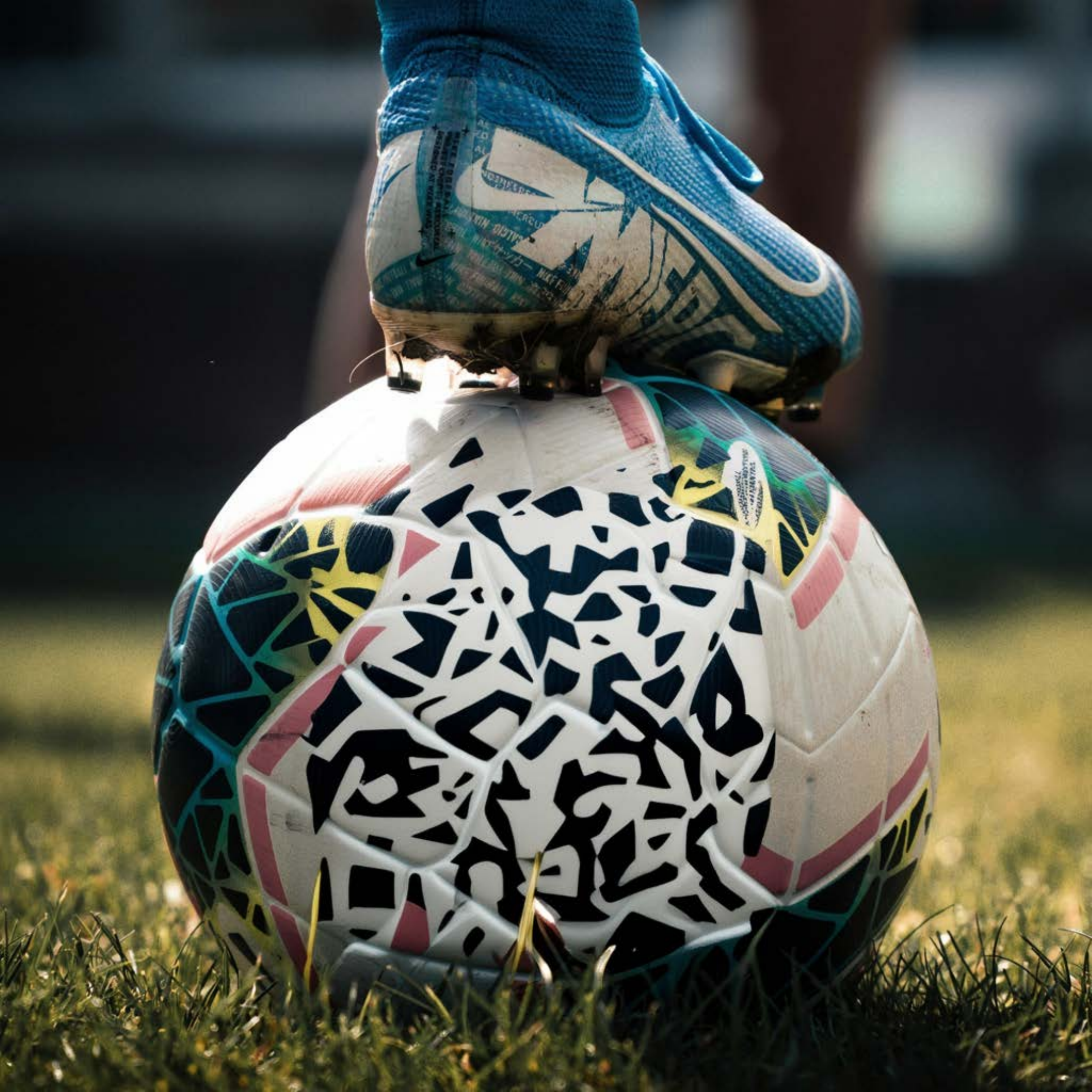} &
    \includegraphics[width=\linewidth]{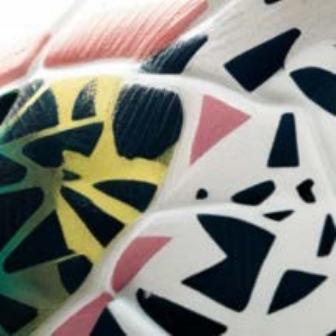} \\

    \bottomrule
  \end{tabularx}
  \caption{Additional ablation results on gated QR module loss.
    From left to right, we show the QR-overlaid input and results without QR loss, with ungated QR loss ($1.0\times$), and with gated QR loss.
    Each setting shows the fused output and a zoom-in of the QR region.}
  \label{fig:extra-qr-loss-ablation}
\end{figure*}

\paragraph{Impact of Gated QR Module Loss.}
Additional qualitative results are shown in Figure~\ref{fig:extra-qr-loss-ablation}. 
Without QR loss, critical QR structures are often missing. 
Using an ungated QR loss tends to over-constrain the QR region and leaves more obvious QR artifacts. 
In contrast, our gated QR loss better balances scannability, content fidelity, and visual quality.

\section{Generalization Across QR Configurations}
\label{supp:generalization}

We test four QR configurations on the same 20 host images without retraining, scanning each output three times.
QRFusion was trained on Versions~3--5.
Table~\ref{tab:qr-generalization} shows that digital SSR stays above 90\% for the unseen Version~2 and for Version~3 with longer payloads, but drops to 66.67\% for the unseen Version~6.

\begin{table}[!ht]
  \centering
  \caption{Results by QR version and payload length.}
  \label{tab:qr-generalization}
  \footnotesize
  \renewcommand{\arraystretch}{1.12}
  \setlength{\tabcolsep}{2pt}
  \begin{tabular*}{\linewidth}{@{\extracolsep{\fill}}lcc@{}}
    \toprule
    QR configuration & Digital SSR$\uparrow$ & LPIPS$\downarrow$ \\
    \midrule
    Version 3 (reference) & 93.33\% & 0.194 \\
    Version 2 (unseen) & 91.67\% & 0.218 \\
    Version 6 (unseen) & 66.67\% & 0.201 \\
    Version 3 (long payload) & 91.67\% & 0.196 \\
    \bottomrule
  \end{tabular*}
\end{table}

\end{document}